%% file: main.tex
\pdfoutput=1

\documentclass[twocolumn,10pt,authoryear]{pnuarxiv}

\usepackage{microtype}
\usepackage{graphicx}
\usepackage{subcaption}
\usepackage{booktabs}
\usepackage{multirow}
\usepackage{pifont}
\usepackage{xcolor}
\usepackage[most]{tcolorbox}
\definecolor{buddhaNavy}{HTML}{1E3A5F}
\definecolor{buddhaBlueTitle}{HTML}{DBEAFE}
\definecolor{buddhaBlueBg}{HTML}{F7FAFF}
\definecolor{buddhaBlueBorder}{HTML}{93B4E2}
\definecolor{buddhaGold}{HTML}{B45309}
\definecolor{buddhaCream}{HTML}{FFFBEB}
\definecolor{buddhaGoldLight}{HTML}{FCD34D}

\newtcolorbox{paradoxbox}[1]{%
  enhanced,
  colback=black!3,
  colframe=black!3,
  boxrule=0pt,
  arc=1.5mm,
  left=4mm, right=4mm, top=3.2mm, bottom=3.2mm,
  before skip=8pt, after skip=8pt,
  before upper={\sffamily\bfseries\fontsize{8.5}{10}\selectfont\color{pnudark}\textls[70]{\MakeUppercase{#1}}\par\vskip 1.5mm\normalfont\small\color{pnudark}},
}
\usepackage{placeins}
\usepackage{stfloats}
\fnbelowfloat
\usepackage{enumitem}
\usepackage{hyperref}

\newcommand{\needlines}[1]{\par\ifdim\dimexpr\pagegoal-\pagetotal\relax>0pt\ifdim\dimexpr\pagegoal-\pagetotal\relax<#1\baselineskip\newpage\fi\fi}
\newcommand{\sectionbreak}{\needlines{5.5}}
\newcommand{\subsectionbreak}{\needlines{5}}

\newcommand{\theHalgorithm}{\arabic{algorithm}}

\usepackage{amsmath}
\usepackage{amssymb}
\usepackage{mathtools}
\usepackage{amsthm}
\usepackage{aliascnt}
\usepackage[capitalize,noabbrev]{cleveref}

\newcommand{\sunyata}{\textit{\color{pnugreen!72!black}\'S\=unyat\=a}}
\newcommand{\pratitya}{\textit{\color{pnugreen!72!black}Prat\=\i tyasamutp\=ada}}
\newcommand{\svabhava}{\textit{\color{pnugreen!72!black}svabh\=ava}}
\newcommand{\Lsigreg}{\mathcal{L}_{\textnormal{SIGReg}}}
\newcommand{\cmark}{\ding{51}}
\newcommand{\xmark}{\ding{55}}
\newcommand{\hd}[1]{\begin{tabular}[b]{@{}c@{}}#1\end{tabular}}

\newcommand{\appsupplement}[1]{%
  \par\vspace{-0.5ex}%
  {\noindent\sffamily\footnotesize\color{pnugrey}\textit{Supplements #1.}\par}%
  \vspace{0.9ex}\noindent\ignorespaces}

\theoremstyle{plain}

\newaliascnt{proposition}{theorem}
\newtheorem{proposition}[proposition]{Proposition}
\aliascntresetthe{proposition}
\newaliascnt{lemma}{theorem}

\aliascntresetthe{lemma}
\newaliascnt{corollary}{theorem}

\aliascntresetthe{corollary}
\theoremstyle{definition}
\newaliascnt{definition}{theorem}

\aliascntresetthe{definition}
\newaliascnt{assumption}{theorem}

\aliascntresetthe{assumption}
\theoremstyle{remark}
\newaliascnt{remark}{theorem}
\newtheorem{remark}[remark]{Remark}
\aliascntresetthe{remark}

\icmltitlerunning{SunyaWM: Dissolving Platonic Forms into Co-Arising State--Action Flow}
\pnugroup{\lablink{BAE Lab}{https://pnubaelab.github.io/} \textperiodcentered{} \lablink{WDSLab}{https://wdslab.github.io}}
\begin{document}

\twocolumn[
  \icmltitle{SunyaWM: Dissolving Platonic Forms into Co-Arising State--Action Flow}

  \icmlsetsymbol{corr}{$\dagger$}

  \begin{icmlauthorlist}
    \icmlauthor{Taekhyun Park}{ds}
    \icmlauthor{Minseop Kim}{ie}
    \icmlauthor{Sunghyun Sim}{cwnu}
    \icmlauthor{Hyerim Bae}{ie,corr}
  \end{icmlauthorlist}

  \icmlaffiliation{ds}{Department of Data Science, The Graduate School of Data Science, Pusan National University, Busan, Republic of Korea}
  \icmlaffiliation{ie}{Department of Industrial Engineering, Pusan National University, Busan, Republic of Korea}
  \icmlaffiliation{cwnu}{Department of Artificial Intelligence Engineering, Changwon National University, Changwon, Republic of Korea}
  \icmlcorrespondingauthor{Hyerim Bae}{hrbae@pusan.ac.kr}

  \icmlkeywords{World Models, JEPA, Diffusion, Rectified Flow, Visual Planning, RoPE, SIGReg, ICML}

  \linkdata{Project Page}{https://thrillcrazyer.github.io/BuddhaWM}
  \linkdata{\raisebox{-0.18ex}{\includegraphics[height=1.55ex]{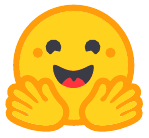}}\,Hugging Face}{https://huggingface.co/Thrillcrazyer/SunyaWM}
  \linkdata{\raisebox{-0.18ex}{\includegraphics[height=1.55ex]{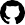}}\,GitHub}{https://github.com/Thrillcrazyer/BuddhaWM}
]

\printAffiliationsAndNotice{\textsuperscript{$\dagger$}Corresponding author.}

\input{sections/00_abstract}
\input{sections/01_introduction}
\input{sections/02_rank_control_paradox}
\input{sections/03_method}
\input{sections/04_experiments}
\input{sections/05_conclusion}


\let\sectionbreak\relax \let\subsectionbreak\relax 
\bibliography{references}
\bibliographystyle{icml2027}

\beginappendix
\raggedbottom
\input{sections/A0_preliminaries}
\input{sections/A_related_work}
\input{sections/06_appendix}

\end{document}

%% file: sections/00_abstract.tex
\begin{abstract}
Visual world models still believe in \emph{Platonic Forms}.
A latent state is treated as an Idea, an essence of its own (\svabhava{}), prior to and apart from the actions it serves.
Yet we uncover a \emph{Rank--Control Paradox}, where states with higher effective rank or linear probe $R^2$ can yield worse control, because control depends on how a state relates to action.
The paradox points to N\=ag\=arjuna, for whom nothing has an intrinsic nature (\sunyata{}) and things exist only in mutual dependence (\pratitya{}).
Taking both as design principles, we propose \textbf{SunyaWM}, an end-to-end World Action Model.
SIGReg imposes an isotropic prior with no privileged coordinate axes, 4-mode Masked Rectified Flow infers missing states and actions jointly, and Mutual Phase-Coupled Attention lets intervening actions modulate attention between states.
The same model plans by completing the trajectory between current and goal images and checks each plan by predicting its outcome.
Without knowing the remaining horizon, SunyaWM reaches $90.8\%$ mean success across seven settings in six environments, beating the strongest baseline ($85.1\%$) using a far more compact, lower-rank latent space.
\end{abstract}

%% file: sections/01_introduction.tex
\section{Introduction}
\label{sec:intro}

\textbf{Does a state have meaning on its own, or only through what changes it?}
A long tradition, from Plato's Forms onward, takes the first view: things have a fixed essence, and to know the world is to recover that essence.
N\=ag\=arjuna takes the second: emptiness (\sunyata{}) is the absence of intrinsic nature (\svabhava{})~\citep{nagarjuna1995mmk}.
\begin{figure}[t]
  \centering
  \includegraphics[width=\columnwidth]{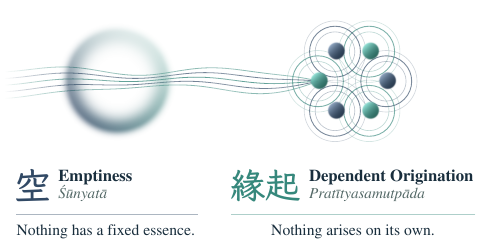}
  \caption{\textbf{Emptiness (\sunyata{}) and Dependent Origination (\pratitya{}) motivate an action-coupled world model.} The open sphere depicts the absence of intrinsic nature; the linked orbits depict state--action mutual dependence along a trajectory.}
  \label{fig:teaser}
\end{figure}
Things exist only by depending on one another, which he calls dependent origination (\pratitya{}; \cref{fig:teaser}).
Explicitly or not, every world model bets on one of these two views.

Most visual world models take Plato's side, echoing the Platonic Representation Hypothesis~\citep{huh2024platonic,balestriero2026provingimprovingplatonicrepresentation}.
Although pairing expressive encoders with learned dynamics and external planners has improved visual prediction and planning~\citep{zhou2024dinowm,maes2026lewm}, this pipeline builds and judges the state before, and apart from, the actions it is meant to serve.
A representation counts as good if it spreads over many dimensions (high effective rank~\citep{garrido2023rankme}) and if physical coordinates can be read from it linearly.
We call this the \emph{state-first premise}: better standalone state scores yield better control.

We test this premise and find it fails.
Across benchmarks and controlled interventions, higher state-only scores do not reliably predict control and can even accompany worse performance.
Instead, control tracks how accurately a model predicts action-conditioned transitions and how plans are inferred.
This disconnect between isolated state quality and control is the \textbf{Rank--Control Paradox}.

Because transitions, not static geometry, track control, this finding motivates a relational view of state representations inspired by N\=ag\=arjuna's philosophy.
For a world model, the dependence that matters is between states and actions: a state is what an action changes, and an action is what changes a state~\citep{varela1991embodied}.
A similar dependence appears in Large Language Models (LLMs): \emph{every generated token immediately becomes part of the next context}, so one sequence unifies both prediction and action under a single completion objective.
Physical control breaks this symmetry at the interface: images arrive from sensors while motor commands drive actuators, leading standard architectures to treat states and actions separately.
Yielding to this interface split leads back to the state-first premise. Restoring that symmetry turns N\=ag\=arjuna's view into a concrete architecture.

We take \sunyata{} and \pratitya{} as design principles, not as metaphysical claims.
\sunyata{} means that the state has no structure fixed in advance; it carries only what its dependence on action gives it.
\pratitya{} means that states and actions can each be inferred from the other, in every direction.
We implement both by training encoder, dynamics, and planner jointly as one \emph{end-to-end} network.

Recent trajectory and world--action models move toward this completion view, yet each retains a split.
Diffuser~\citep{janner2022diffuser} plans over low-dimensional states, and UWM~\citep{zhu2025uwm} operates on frozen latents.
Fu's LeWAM~\citep{fu2026lewam} separates world and action modules with horizon hints and backpropagation through time (BPTT); Hegde's LeWAM~\citep{hegde2026lewam} pairs 1-step MSE regression with noise-space model predictive control (MPC).
\textbf{SunyaWM} removes these restrictions by placing image latents and actions in one sequence and training the encoder jointly with a single bidirectional Transformer via Rectified Flow~\citep{liu2023rectified,lipman2023flow}.
SunyaWM realizes these two principles through three components.
First, \textbf{SIGReg as \sunyata{}}~\citep{balestriero2025lejepa} keeps visual latents in an isotropic Gaussian space with no privileged axes, leaving the action-coupled training loss---not a hand-crafted prior---to decide what structure the state retains.
Second, \textbf{\pratitya{} via 4-mode Masked Rectified Flow} trains a single model to fill in missing states and actions under four masks (forward, inverse, goal-bridging, and random), sending gradients straight back into the vision encoder.
Third, \textbf{Mutual Phase-Coupled Attention} refines long-horizon dynamics by extending rotary embeddings~\citep{su2024rope} so that the actions taken between two frames, not just elapsed time, rotate how they attend to each other.
At test time, the same network plans without external search: it fills in candidate trajectories between the current and goal images, then checks each candidate by predicting its forward outcome.

We make three contributions:
\begin{enumerate}[leftmargin=1.35em, topsep=3pt, itemsep=2pt, parsep=0pt]
  \item \textbf{The Rank--Control Paradox.} Across benchmarks and encoder interventions, effective rank and linear probing do not reliably predict control; instead, forward retrieval tracks success closely, and changing the planner on fixed weights shifts control sharply.
  \item \textbf{Unified end-to-end architecture.} Guided by \sunyata{} and \pratitya{}, SunyaWM trains encoder, dynamics, and planner jointly as one completion network. The state itself is learned through the actions that~shape~it.
  \item \textbf{Zero-hint, backprop-free planning.} Without a step countdown (\emph{zero-hint}) or test-time gradients, self-verifying joint completion beats matched and \emph{oracle-hint} baselines, runs faster than search, and generalizes past its training horizon.
\end{enumerate}

%% file: sections/02_rank_control_paradox.tex
\section{The Rank--Control Paradox}
\label{sec:paradox}

\begin{figure}[t]
  \centering
  \includegraphics[width=\columnwidth]{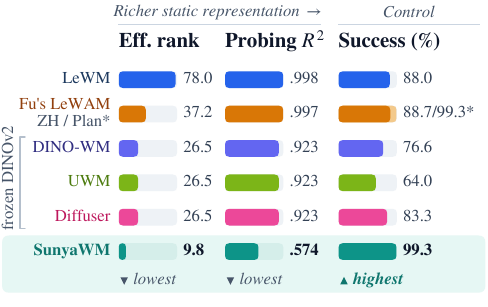}
  \caption{\textbf{Higher effective rank and linear probe $R^2$ can accompany weaker control.} Effective rank, physical-state linear probing ($R^2$), and Reacher success across six models. UWM and Diffuser share DINO-WM's frozen DINOv2 states; the starred score for Fu's LeWAM uses an oracle-hint countdown.}
  \label{fig:plato_vs_buddha}
\end{figure}

The state-first premise is rarely stated explicitly, yet it underlies most standard practice, where encoders are routinely judged by state properties alone.
We examine this premise through two complementary questions.
\textbf{(E1)}~Do higher state-only scores reliably predict better control?
\textbf{(E2)}~When the learned representation is held fixed, how much does control depend on how plans are inferred?

We study \emph{image-goal visual control}: given current and goal RGB frames, an agent chooses actions to reach the goal without physical states at test time.
Before evaluating six benchmarks in \cref{sec:experiments}, we diagnose this premise on two planar tasks from \texttt{stable-worldmodel}~\citep{maes2026lewm}: \textbf{Reacher}, a two-link arm reaching a target, and \textbf{PushT}, pushing a T-shaped block to a goal pose with six physical coordinates for agent position, block position, and orientation.
An encoder maps each frame $o_t$ to $W_t=E_\theta(o_t)$, judged by two action-free metrics: \emph{effective rank}~\citep{roy2007effective,garrido2023rankme}, $\exp(-\sum_k p_k\log p_k)$ with singular-value variance shares $p_k=s_k^2/\sum_j s_j^2$, and \emph{linear probing}, the held-out $R^2$ for recovering physical coordinates from $W_t$.
Control is measured by \emph{success rate} (SR), the fraction of episodes reaching the goal.

\begin{paradoxbox}{The Rank--Control Paradox}
  \small
  Higher rank or linear $R^2$ can accompany lower success, and success varies even with the representation held fixed.
\end{paradoxbox}

\begin{figure}[t!]
  \centering
  \includegraphics[width=\columnwidth]{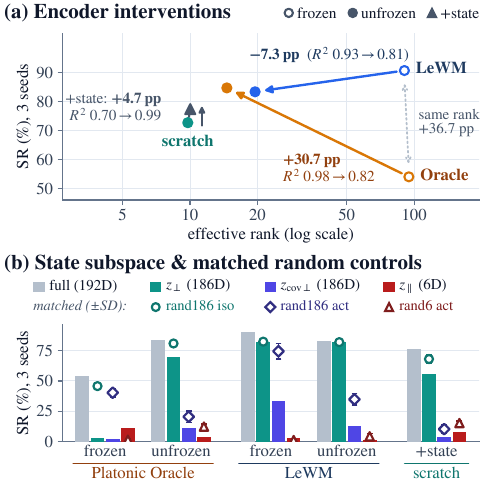}
  \caption{\textbf{Unfreezing a state-supervised Oracle lowers rank and $R^2$ while lifting control by $31$ pp; the $6$-D probed subspace $z_\parallel$ alone does not suffice.} (a)~Effective rank vs.\ $3$-seed PushT SR. (b)~$3$-seed SR for full state, $z_\perp$, linear erasure $z_{\mathrm{cov}\perp}$, and $z_\parallel$, and random controls (\texttt{rand186 iso/act}, \texttt{rand6 act}; $\pm$SD).}
  \label{fig:paradox_causal}
\end{figure}

\begin{figure}[t!]
  \centering
  \includegraphics[width=\columnwidth]{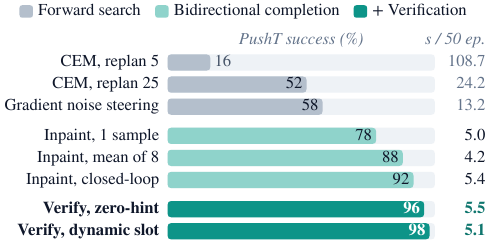}
  \caption{\textbf{On identical frozen weights, how a plan is inferred shifts PushT success from $16\%$ to $98\%$.} Eight planners on one frozen checkpoint: forward search lags and runs up to $20\times$ slower; joint completion with self-verification reaches $96\%$ in the zero-hint regime ($5.5$\,s; \cref{sec:loops,app:extended_results}).}
  \label{fig:same_weights}
\end{figure}

\begin{figure*}[t!]
  \centering
  \includegraphics[width=\textwidth]{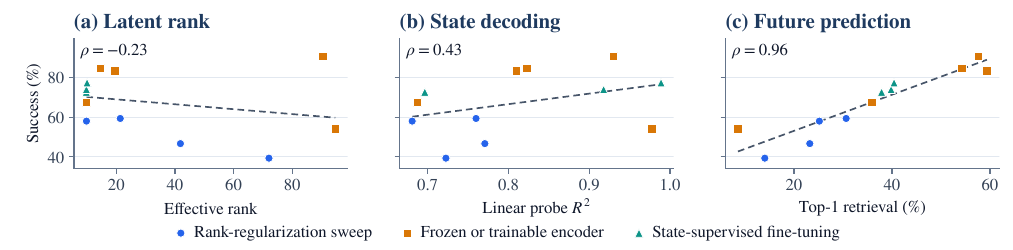}
  \caption{\textbf{Forward retrieval ($\rho{=}+0.96$) tracks control success far better than effective rank ($\rho{=}-0.23$) or linear probing ($\rho{=}+0.43$).} Twelve PushT checkpoints from rank-penalty sweeps (blue), frozen/unfrozen encoders (orange), and added state supervision (green); (c)~measures five-step forward Top-1 retrieval.}
  \label{fig:checkpoint_probes}
\end{figure*}

High effective rank and high linear $R^2$ are not inherently harmful, and lower scores are not automatically better.
Both metrics evaluate states in isolation, apart from the actions required for control.

\textbf{(E1)~Higher static representation metrics do not reliably predict better control.}
On Reacher (\cref{fig:plato_vs_buddha}), three existing visual encoders reach near-perfect linear probing ($R^2 \geq 0.92$) and high effective rank.
SunyaWM scores far lower ($R^2 = 0.57$ and $2.7$--$8\times$ lower rank), and still achieves the highest zero-hint success (\cref{app:ablations}).
Overall, SunyaWM has the lowest linear probe $R^2$ on five of six benchmarks.
Because cross-family comparisons confound the state with architecture, budget, and planner, we fix all three on PushT and intervene on the encoder alone (\cref{app:paradox_causal}).

To test the premise's best case, we pretrain a \emph{Platonic Oracle} directly on ground-truth physical states for high rank and linear $R^2$, and compare it against LeWM's transition-pretrained encoder, each either \emph{frozen} or \emph{unfrozen} during control training.
In \cref{fig:paradox_causal}a, the frozen Platonic Oracle and frozen LeWM have nearly matched rank ($94.7$ vs.\ $90.5$) and high linear $R^2$ ($0.98$ vs.\ $0.93$).
Still, the frozen Oracle scores worst ($54.0\%$ over $3$ seeds), while frozen LeWM reaches $90.7\%$.
This gap tracks the pretraining objective---transitions in LeWM vs.\ static coordinates in the Oracle---more than static geometry.
Unfreezing the Oracle cuts its effective rank $6.5\times$ and lowers $R^2$ to $0.82$, and lifts control by $+30.7$ pp to $84.7\%$.
Because LeWM is already transition-aligned, unfreezing it cuts rank $4.6\times$ and lowers replanning success to $83.3\%$.
In the reverse test, adding physical-coordinate supervision raises linear $R^2$ from $0.70$ to $0.99$ while changing success by less than $5$ pp.

Where does control-relevant information reside?
In \cref{fig:paradox_causal}b, success drops near zero when using only the six probed coordinate directions ($z_\parallel$), matching six random directions.
Removing those six directions ($z_\perp$) leaves control largely intact on LeWM (matching a random subspace control), though it hurts other checkpoints.
A refitted linear probe can still recover physical coordinates from $z_\perp$ via correlated axes.
Erasing all linear correlation via the cross-covariance nullspace ($z_{\mathrm{cov}\perp}$) drops control well below random.
Physical coordinates are therefore necessary for control, and must work alongside broader action-coupled context (\cref{app:paradox_causal}).

\textbf{(E2)~The same state supports very different control depending on inference.}
\emph{Forward search} proposes many action sequences, predicts where each leads, and keeps those ending nearest the goal.
\emph{Joint completion} fixes current and goal states and infers intermediate states and actions together; optional self-verification ranks candidates by forward prediction.
Because SunyaWM trains on both forward prediction and goal-bridging (\cref{sec:flow}), we compare both planners on one frozen PushT checkpoint.
In \cref{fig:same_weights}, forward search via the Cross-Entropy Method (CEM) or gradient steering reaches only $16\%$--$58\%$ and runs up to $20\times$ slower.
On the same weights, joint completion reaches $78\%$--$92\%$, and adding self-verification lifts success to $96\%$--$98\%$.
Across all twelve PushT checkpoints, joint completion beats horizon-matched CEM by $30$--$56$ pp.
The same advantage holds against forward-trained LeWM with CEM and Fu's LeWAM with BPTT, detailed in \cref{tab:multi_env}.

\begin{figure*}[t!]
  \centering
  \includegraphics[width=\textwidth]{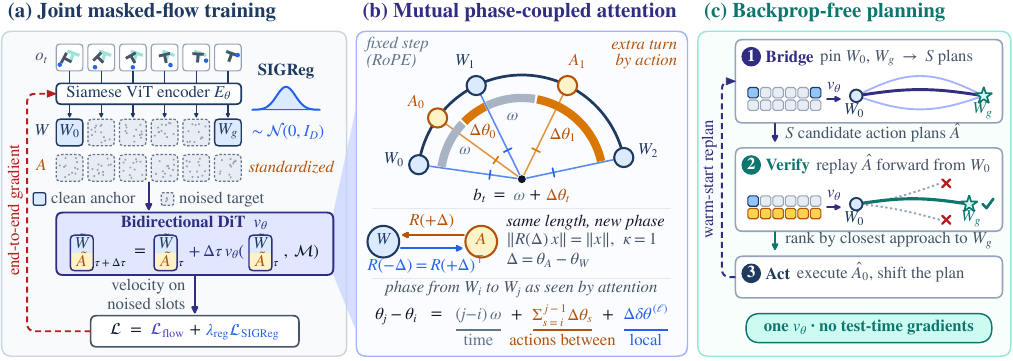}
  \caption{\textbf{SunyaWM couples states and actions in one end-to-end flow network for training and planning.} (a)~The visual encoder and bidirectional Transformer denoise partially observed trajectories jointly. (b)~Intervening actions modulate relative attention phase. (c)~At test time, the same model bridges endpoints, verifies candidates forward, and replans.}
  \label{fig:framework}
\end{figure*}

With the planner held fixed, which offline metric actually tracks control?
In \cref{fig:checkpoint_probes}, across twelve PushT checkpoints from our eight encoder interventions and four rank-penalty runs, neither effective rank ($\rho=-0.23$) nor linear $R^2$ ($\rho=+0.43$) correlates reliably with $3$-seed control.
\emph{Forward retrieval} (Retr@1), which tests whether a five-step action-conditioned rollout identifies the true future state among candidates, tracks control tightly at $\rho=+0.96$.
Inverse-dynamics mean absolute error correlates just as strongly ($\rho=-0.94$).
Offline evaluation should therefore measure action-conditioned transitions~\citep{hu2026vpflow}.

\textbf{Takeaway.} Control depends on action-coupled transitions and plan inference, far more than on static state geometry.
Guided by this finding, SunyaWM learns latent structure, inference, and attention end-to-end with actions.

%% file: sections/03_method.tex
\section{Method: SunyaWM}
\label{sec:method}

\Cref{sec:paradox} shows that a state's control value cannot be judged in isolation.
\textbf{SunyaWM} (\cref{fig:framework}) learns latent states and actions in one end-to-end network: a Siamese encoder maps each frame to a visual token, and a bidirectional Transformer fills in missing states and actions.
A single objective trains both components jointly.
At inference, the same network plans without iterative search or backpropagation.

\subsection{Shared Grid and SIGReg Gauge (\sunyata{})}
\label{sec:sigreg}

We arrange visual observations and actions in one sequence.
From each trajectory, we sample $T$ frames spaced by $f_s$ steps and encode each with a shared Siamese encoder $E_\theta$~\citep{bromley1993siamese} into a visual token $W_t = E_\theta(o_{t f_s}) \in \mathbb{R}^{D}$.
Between consecutive frames, we group the $f_s$ standardized motor commands into an action token $A_t \in \mathbb{R}^{D_A}$ ($D_A = f_s d_a$), keeping $A_{T-1}$ so both rows have length $T$.
Together they form a $2 \times T$ \emph{shared grid} $\mathbf{X} \triangleq (\mathbf{W}, \mathbf{A})$.
Linear projections map all $2T$ tokens into one bidirectional Transformer, with no frozen encoder~\citep{zhu2025uwm} or split streams~\citep{fu2026lewam}.

\begin{figure}[t]
  \centering
  \includegraphics[width=\columnwidth]{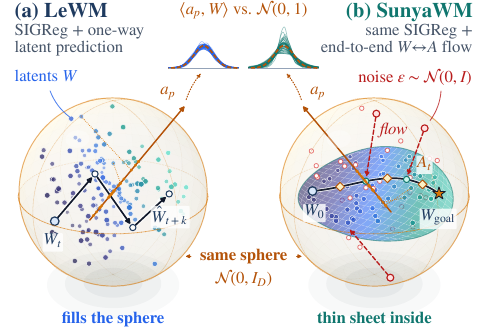}
  \caption{\textbf{Under the same SIGReg penalty, SunyaWM concentrates latents into a thin sheet; LeWM fills the Gaussian sphere.} Top: geometry inside $\mathcal{N}(0,I_D)$. Bottom: $48$ random PushT projections $\langle a_p, W\rangle$ vs.\ $\mathcal{N}(0,1)$ (dashed). (a)~LeWM (rank $92.5$) stays nearly isotropic; (b)~SunyaWM (rank $10.8$) concentrates variance in a thin subspace while SIGReg preserves scale.}
  \label{fig:sigreg_3d}
\end{figure}

To prevent collapse under end-to-end training, SIGReg~\citep{balestriero2025lejepa,maes2026lewm} pulls visual latents toward an isotropic Gaussian $\mathcal{N}(0, I_D)$.
We treat this prior as a coordinate-free \emph{SIGReg gauge}: it fixes scale without privileging any axis, letting structure emerge from actions (\sunyata{}).

\textbf{Same penalty, different latent geometry.}
In \cref{fig:sigreg_3d}, the same SIGReg penalty yields very different variance profiles: LeWM fills the sphere nearly uniformly (rank $92.5$), whereas SunyaWM packs $99\%$ of its variance into $11$ directions (rank $10.8$) and focuses ViT-Tiny on controllable objects (as visualized in \cref{app:encoder_focus}).

\textbf{Why flow compresses the SIGReg gauge.}
In a JEPA like LeWM, latent regression penalizes unpredictable variation quadratically, so its pull fades as off-axis spread shrinks and SIGReg keeps the sphere filled.
In SunyaWM, the same Gaussian supplies source noise for Rectified Flow (\cref{sec:flow}), whose velocity loss updates $E_\theta$.
Because the model predicts velocity along the noise-to-latent path, even small unpredictable variation still incurs non-vanishing error near the latent endpoint.
Its compressive pressure therefore persists as variance shrinks, flattening noise axes while SIGReg sets scale on predictable ones (as analyzed in a toy model in \cref{app:sigreg_legacy}).

\subsection{4-Mode Masked Flow (\pratitya{})}
\label{sec:flow}

\pratitya{} calls for mutual inference across states and actions under arbitrary masking.
SunyaWM learns \textbf{joint completion}, extending inpainting~\citep{janner2022diffuser}.
For mask $\mathcal{M} = (\mathbf{m}_W, \mathbf{m}_A) \in \{0, 1\}^{2 \times T}$ ($\bar{\mathcal{M}} = \mathbf{1} - \mathcal{M}$):
\begin{equation}
  \label{eq:joint_completion}
  \begin{aligned}
    &P_\theta\!\left(\mathbf{X}_{\mathcal{M}} \;\middle|\; \mathbf{X}_{\bar{\mathcal{M}}}\right),
    \quad \text{specializing to} \\[1pt]
    &\begin{cases}
      P_\theta(\mathbf W_{\setminus\{0,k\}},\, \mathbf A \mid W_0,W_k) & \text{\footnotesize(goal-bridging)}, \\
      P_\theta(W_{c+1:T-1} \mid W_{0:c},\, \mathbf{A}) & \text{\footnotesize(forward)}, \\
      P_\theta(\mathbf{A} \mid \mathbf{W}) & \text{\footnotesize(inverse)},
    \end{cases}
  \end{aligned}
\end{equation}
where $W_k{=}W_{\textnormal{goal}}$ ($1{\le}k{<}T$) and $c$ is the last visible frame; a fourth mask randomly noises entries in either row.

\begin{figure}[t]
  \centering
  \includegraphics[width=\columnwidth]{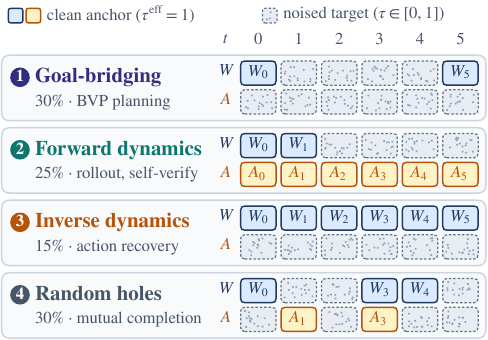}
  \caption{\textbf{Four masking modes train one velocity field for forward, inverse, and goal-bridging inference.} Sampled masks for $T{=}6$: labeled slots stay clean, shaded slots receive noise at the shared flow time; percentages give mixture weights.}
  \label{fig:four_modes}
\end{figure}

Like masked diffusion~\citep{devlin2019bert,austin2021d3pm,sahoo2024mdlm}, 4-mode Masked Rectified Flow~\citep{liu2023rectified,lipman2023flow} trains $v_\theta=(v_\theta^W,v_\theta^A)$ across the four masking patterns in \cref{fig:four_modes}.
For $\tau \in [0, 1]$ and $\epsilon \sim \mathcal{N}(0, I)$, masked slots interpolate linearly:
\begin{equation}
  \label{eq:interp}
  \tilde{\mathbf{X}}(\tau) = \mathcal{M} \odot \bigl(\tau \mathbf{X} + (1 - \tau)\,\epsilon\bigr) + (1 - \mathcal{M}) \odot \mathbf{X},
\end{equation}
with per-token time $\tau^{\textnormal{eff}} = \mathcal{M}\tau + (1 - \mathcal{M})$, trained via
\begin{equation}
  \label{eq:total_loss}
  \begin{aligned}
    \mathcal{L}(\theta) = \mathbb{E}\Bigl[&\bigl\|v_\theta(\tilde{\mathbf{X}}(\tau), \tau^{\textnormal{eff}}, \mathcal{M}) - (\mathbf{X} - \epsilon)\bigr\|_{\mathcal{M}}^2 \\
    &+ \lambda_{\textnormal{reg}}\,\Lsigreg(\mathbf{W})\Bigr],
  \end{aligned}
\end{equation}
where $\|\cdot\|_{\mathcal{M}}^2 = \lambda_W \|\cdot\|_{\mathbf{m}_W}^2 + \lambda_A \|\cdot\|_{\mathbf{m}_A}^2$ averages over masked slots and features per row, backpropagating all four modes into $E_\theta$.
At inference, $N$ Euler steps integrate masked slots from noise to $\tau{=}1$ ($\Delta\tau{=}1/N$) with visible slots fixed.
Integrating from noise samples multimodal paths and avoids mode averaging (as proved in \cref{app:theory}).

\begin{figure*}[t!]
  \centering
  \includegraphics[width=\textwidth]{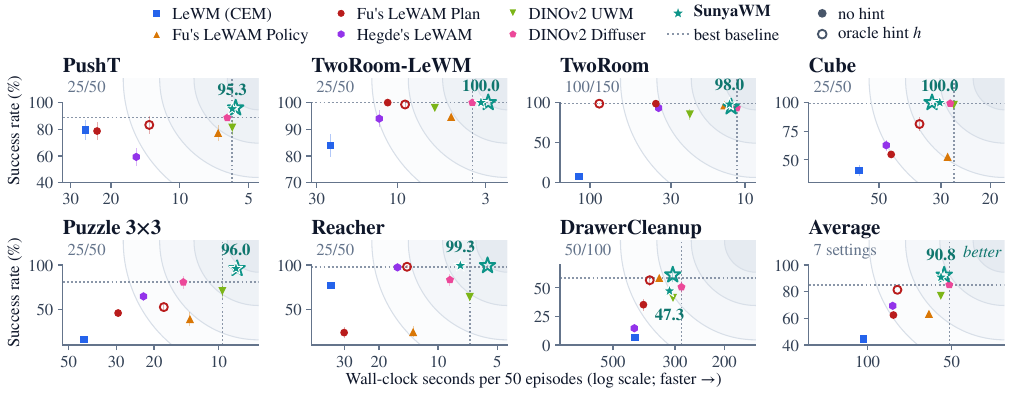}
  \caption{\textbf{Zero-hint SunyaWM leads at $90.8\%$ mean success, taking roughly half the runtime of LeWM and running faster than BPTT.} Success rate (SR) vs.\ runtime across seven settings (s/50 ep., log scale; upper right is better). Filled: zero-hint; hollow: oracle $h$; dotted: best baseline; bars: $1$ SD ($3$ seeds), matched budgets (\cref{tab:multi_env}).}
  \label{fig:multi_env}
\end{figure*}

\subsection{Mutual Phase-Coupled Attention}
\label{sec:phase}

Two frame pairs can span the same time interval under completely different intervening actions.
Standard RoPE~\citep{su2024rope} encodes only elapsed time.
As shown in \cref{fig:framework}b, inside an AdaLN-Zero DiT~\citep{peebles2023dit} we couple relative phase to \emph{actions and state transitions}~\citep{lahoti2026mamba3}.
We introduce a zero-initialized, flow-time-gated increment per action token, $\Delta\theta_t = \tau^{\textnormal{eff}}_{A,t}\,\psi(\tilde{A}_t)$, which vanishes under pure noise so corrupted actions never distort attention.
Accumulating $C_t = \sum_{s<t}\Delta\theta_s$ ($C_0{=}0$) on top of the time phase $t\omega$ gives
\begin{equation}
  \label{eq:cumphase}
  \Phi^W_t = t\omega + C_t, \qquad \Phi^A_t = (t+\tfrac12)\omega + C_t + \tfrac12\Delta\theta_t,
\end{equation}
placing each action at the exact phase midpoint of $W_t \xrightarrow{A_t} W_{t+1}$.
Each layer $\ell$ adds a zero-initialized local state phase $\delta\theta^{(\ell)}_l = \phi_\ell(h^{(\ell)}_l)$, decomposing the relative phase between two states ($i < j$) into elapsed time ($\theta^{\textnormal{static}}_{j-i}=(j-i)\omega$), accumulated action, and net state change:
\begin{equation}
  \label{eq:rel_decomp}
  \begin{aligned}
    \theta^{(\ell)}_{W_j} - \theta^{(\ell)}_{W_i} ={}& \theta^{\textnormal{static}}_{j-i} + \sum_{s=i}^{j-1}\Delta\theta_s \\
    &+ \delta\theta^{(\ell)}(W_j) - \delta\theta^{(\ell)}(W_i).
  \end{aligned}
\end{equation}
Thus the action sum composes step-wise motor commands along the trajectory, while the local difference isolates the net behavioral shift between the endpoints, canceling intermediate steps (as formalized in \cref{app:theory,app:geodesic}).

\subsection{Backprop-Free Test-Time Planning}
\label{sec:loops}

Each planning cycle calls $v_\theta$ twice (\cref{fig:framework}c), with \textbf{no CEM}~\citep{maes2026lewm}, \textbf{no BPTT}~\citep{fu2026lewam}, and \textbf{no critic}.
\textbf{Bridge:} we fix $W_0$ and $W_{k_{\textnormal{goal}}}$ and sample $S{=}32$ candidates in parallel without per-task tuning.
We set $k_{\textnormal{goal}}{=}T{-}1$ in zero-hint mode and to the remaining-horizon slot under an oracle hint.
\textbf{Verify:} we replay each plan's actions forward (fixing $W_0, \mathbf{A}$) to obtain $\hat{W}^{(s)}_{\textnormal{fwd},k}$ and score by \emph{self-verification}:
\begin{equation}
  \label{eq:verify_score}
  J^{(s)}_{\min} = \min_{1 \le k < T}\, \frac{1}{D}\,\bigl\|\hat{W}^{(s)}_{\textnormal{fwd},k} - W_{\textnormal{goal}}\bigr\|_2^2.
\end{equation}
This \emph{any-slot} score credits reaching the goal at any step, whereas an oracle hint scores only $k{=}k_{\textnormal{goal}}$.
\textbf{Act:} we average elite actions, execute the first block, and replan from the next frame (\cref{app:algorithm}).

%% file: sections/04_experiments.tex
\section{Experiments}
\label{sec:experiments}

\begin{figure*}[t!]
  \centering
  \includegraphics[width=\textwidth]{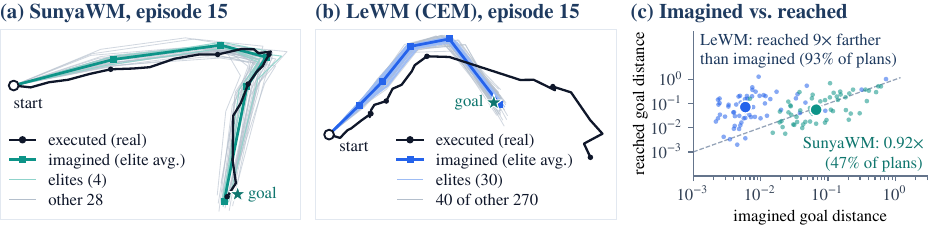}
  \caption{\textbf{Joint completion reaches the goals it imagines, while forward CEM ends $9.3$ times farther than imagined.} Open-loop PushT plans over $50$ episodes up to $25$ steps. \textbf{(a,b)}~2-D PCA of the first latent plan: SunyaWM's executed path (black) tracks its imagined elite average (teal) to the goal, whereas LeWM's CEM candidates (blue) hallucinate reaching it as execution diverges. \textbf{(c)}~Imagined vs.\ reached goal distance with median markers and exact-match diagonal: LeWM sits far above ($9.3$), while SunyaWM stays aligned ($0.92$).}
  \label{fig:latent_plan}
\end{figure*}

\begin{figure*}[b!]
  \centering
  \includegraphics[width=\textwidth]{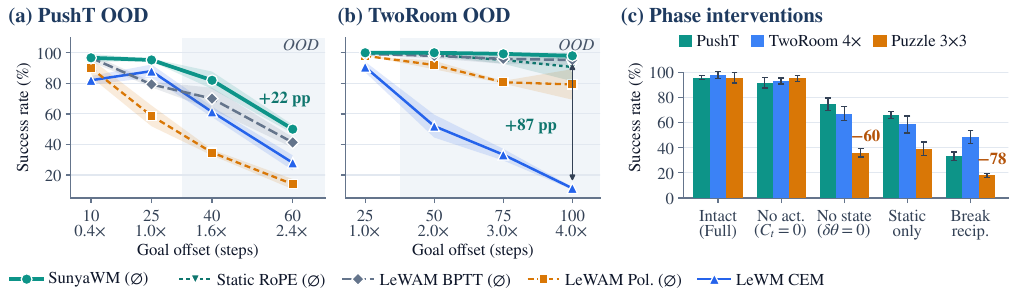}
  \caption{\textbf{SunyaWM generalizes up to four times the training horizon without hints, and local phase and $Q/K$ reciprocity are essential once learned.} \textbf{(a,b)}~PushT and TwoRoom goal-offset sweeps, with shading past the $25$-step training horizon and $\varnothing$ denoting zero-hint evaluation. \textbf{(c)}~Frozen-weight phase interventions on PushT, $100$-step TwoRoom, and Puzzle~$3{\times}3$: zeroing action phase ($C_t{=}0$), zeroing local phase ($\delta\theta{=}0$), static RoPE only, or negating key phase at fixed norm to break $Q/K$ reciprocity. Bands and bars show $1$ SD over $3$ seeds.}
  \label{fig:exp_ablation_ood}
\end{figure*}

\textbf{Setup.}
We evaluate image-goal control across seven settings in six environments ($2$--$22$ DoF), training one model per environment: \textbf{PushT}, \textbf{TwoRoom} ($25$- and $100$-step offsets), and \textbf{Reacher} from \texttt{stable-worldmodel}~\citep{maes2026lewm}; \textbf{Cube} and \textbf{Puzzle~$3{\times}3$} from OGBench~\citep{park2025ogbench}; and bimanual \textbf{DrawerCleanup} from DexMimicGen~\citep{jiang2025dexmimicgen}.
We compare six baselines under identical data, splits, and budgets: LeWM with CEM, Fu's LeWAM as a policy and with BPTT, Hegde's LeWAM~\citep{hegde2026lewam}, and UWM and Diffuser on frozen DINOv2 states (\cref{app:hparams}).

\textbf{Protocol.}
We retrain each method at matched budgets over $3$ seeds ($150$ episodes per setting; \cref{tab:multi_env}).
In the \emph{zero-hint} regime (unknown horizon), SunyaWM uses any-slot verification (\cref{eq:verify_score}) and Fu's LeWAM omits its countdown; in the \emph{oracle-hint} regime, remaining steps are given.
We ask whether joint completion beats forward search in success and speed (Q1), whether it generalizes past the training horizon (Q2), and which choices drive these gains (Q3).

\subsection{Control across Environments}
\label{sec:multi_env}

\paragraph{Higher zero-hint success, faster than search and BPTT (Q1).}
In \cref{fig:multi_env}, zero-hint SunyaWM leads at $90.8\%$ mean success across seven settings and six-environment averaging, ahead of DINOv2 Diffuser ($85.1\%$) and oracle-hint Fu's LeWAM ($81.4\%$).
SunyaWM matches or beats the strongest zero-hint baseline on five settings and nearly ties Fu's LeWAM on $100$-step TwoRoom ($98.0\%$ vs.\ $98.7\%$) at three times the speed.
Its main deficit is $22$-DoF DrawerCleanup ($47.3\%$ vs.\ $58.7\%$), where five visual tokens restore the oracle-hint lead over BPTT ($61.3\%$ vs.\ $56.7\%$; \cref{tab:multi_env}).
Without iterative search or test-time gradients, SunyaWM takes roughly half the runtime of LeWM, runs faster than BPTT, and matches single-pass diffusion.

\paragraph{Imagined trajectories remain physically grounded.}
A plan is useful only if execution ends near the predicted state.
On PushT (\cref{fig:latent_plan}), the median ratio of actual to predicted goal distance is $9.3$ for LeWM with CEM and $0.92$ for SunyaWM.
CEM searches thousands of rollouts for minimal predicted distance, readily exploiting model errors to select optimistic paths.
SunyaWM pins both endpoints and scores $32$ candidates, keeping plans aligned with execution.

\subsection{Out-of-Distribution Horizon Generalization}
\label{sec:ood}

\paragraph{Zero-hint generalization past the training horizon (Q2).}
Because bridging pins two endpoints and verification accepts any slot, replanning extends SunyaWM well past its $25$-step training grid.
In \cref{fig:exp_ablation_ood}a,b, zero-hint SunyaWM holds $98.0\%$ on $100$-step TwoRoom (four times the horizon), vs.\ $8.0\%$--$11.3\%$ for LeWM.
On PushT, chaining plans lowers success at larger offsets.
Even at $40$ and $60$ steps (up to $2.4$ times longer), SunyaWM leads every zero-hint baseline and trails only oracle-hint Fu's LeWAM.

\begin{figure*}[t!]
  \centering
  \includegraphics[width=\textwidth]{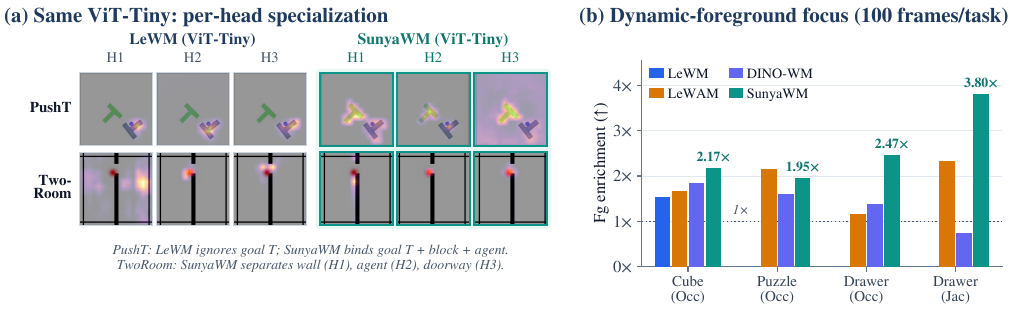}
  \caption{\textbf{On the same ViT-Tiny backbone, SunyaWM factorizes controllable objects across heads and achieves the strongest 3-D foreground focus.} \textbf{(a)}~Last-layer \texttt{[CLS]} attention (heads H1--H3): LeWM focuses on PushT's block while ignoring the goal T and spreads over TwoRoom's floor, whereas SunyaWM links block, agent, and goal T and splits wall, agent, and doorway. \textbf{(b)}~Foreground enrichment ($100$ frames/task) via causal patch occlusion (Occ) and latent Jacobian norm (Jac), with $1\times$ marking chance (\cref{app:encoder_focus}).}
  \label{fig:encoder_heads_and_quant}
\end{figure*}

\subsection{Component, Representation, and Scaling Ablations}
\label{sec:ablations}

\paragraph{Compact latents focus on controllable objects (Q3).}
In \cref{tab:ablations}, replacing SIGReg with a DINO EMA teacher yields $6.8$ times higher effective rank and lowers PushT success by $14.0$ pp.
\Cref{fig:encoder_heads_and_quant} suggests why: on LeWM's ViT-Tiny backbone, end-to-end flow gradients suppress background clutter and specialize heads on controllable objects (\cref{app:encoder_focus}).
Without state supervision, visual capacity concentrates on task-relevant factors, explaining why compact latents outperform higher-rank ones.

\begin{table}[t!]
  \caption{\textbf{Compact SIGReg latents support PushT control and mutual phase refines OOD stability without high rank or linear $R^2$.} Three-seed PushT ablations: $25$-step success (Std SR, oracle-hint/best vs.\ $95.3\%$ zero-hint in \cref{tab:multi_env}), $40$/$60$-step OOD success, mean and block-rotation probe $R^2$, and effective rank. Top: $5$ tokens/frame ($20\text{k}$ steps). Bottom: $1$ token/frame ($40\text{k}$ steps), comparing full SunyaWM with additive positional embeddings and Diffusion Forcing (noise rate \texttt{df}, \cref{app:ablations}).}
  \label{tab:ablations}
  \centering
  \scriptsize
  \setlength{\tabcolsep}{3.0pt}
  \begin{tabular}{@{}lcccc@{}}
    \toprule
    PushT Variant & Std SR & OOD 40/60 & Mean/Rot $R^2$ & Rank \\
    \midrule
    DINO EMA (5-tok, w/o SIGReg) & 43.3\% & --- & .537 / .032 & 114.0 \\
    Joint SIGReg (5-tok) & 57.3\% & --- & .613 / .079 & 16.8 \\
    \midrule
    w/ Diffusion Forcing (\texttt{df}=0.3) & 91.3\% & 88 / \textbf{58}\% & .833 / .624 & 11.5 \\
    w/o Mutual Phase (add.\ pos.) & 93.3\% & 86 / 52\% & .876 / .714 & 10.7 \\
    \rowcolor{pnurow}\textbf{SunyaWM (Full)} & \textbf{96.0\%} & \textbf{90} / 54\% & .724 / .344 & 10.8 \\
    \bottomrule
  \end{tabular}
\end{table}

\paragraph{Mutual phase refines dynamics and OOD stability (Q3).}
In \cref{tab:ablations} and \cref{fig:exp_ablation_ood}a,b, mutual phase adds modest short-horizon gains over additive positions and static RoPE.
Its clearer gain is out of distribution, stabilizing PushT and TwoRoom at four times the horizon despite lower linear $R^2$.
Once learned, it is critical: on frozen weights (\cref{fig:exp_ablation_ood}c), ablating local phase or breaking $Q/K$ reciprocity drops success by $21$--$78$ pp.
Zeroing $C_t$ alone hurts less at test time since local phase absorbs action context, yet $C_t$ aids retrieval and OOD stability in training (\cref{app:phase_mechanistic}).

\begin{figure}[t!]
  \centering
  \includegraphics[width=\columnwidth]{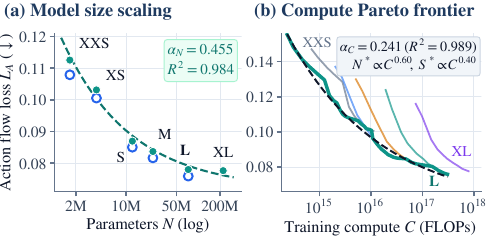}
  \caption{\textbf{Action flow loss follows power laws in model size and compute.} Held-out $L_A$ on Cube-Triple for \textbf{(a)}~size at $16\text{k}$ (filled) and $24\text{k}$ (open) steps and \textbf{(b)}~compute Pareto curves (dashed fits).}
  \label{fig:scaling_main}
\end{figure}

\paragraph{Predictable scaling, same paradox (Q3).}
\Cref{fig:scaling_main} shows that on Cube-Triple, action flow loss follows clean power laws in model size and compute, lifting success from $6.7\%$ to $56.0\%$.
Data scaling follows the same trend in \cref{app:scaling_laws}.
Scaling the encoder and DiT separately reproduces the paradox.
Enlarging only the encoder uses $3.6$ times the FLOPs and raises linear probe $R^2$ without improving control.
Enlarging only the DiT uses $1.6$ times the FLOPs and adds $13.3$ pp, while scaling both works best.
At test time, selecting from $256$ candidates lowers success by $23.3$ pp from peak as the shared verifier over-optimizes its own errors.
Compute thus pays off most in state--action capacity with calibrated selection.

%% file: sections/05_conclusion.tex
\section{Conclusion and Limitations}
\label{sec:conclusion}
\label{sec:limitations}

Our study challenges the state-first premise that higher effective rank or linear probing guarantees better visual control.
Across benchmarks and interventions, control tracks action-conditioned transitions and plan inference far more closely than static latent geometry.
Guided by \sunyata{} and \pratitya{}, \textbf{SunyaWM} unifies visual encoding, dynamics, and planning in one end-to-end network via SIGReg, 4-mode Masked Rectified Flow, and Mutual Phase-Coupled Attention.
Without search, hints, or test-time gradients, it leads zero-hint control across six environments, plans grounded paths, generalizes up to four times its training horizon, and scales with state--action capacity.

\textbf{Limitations.}
(1)~\emph{Long horizons:} chaining short plans degrades far past the training window.
(2)~\emph{Actuation capacity:} single-token latents bottleneck high-DoF DrawerCleanup (\cref{app:action_rank}), where multi-token states restore oracle-hint control while any-slot matching limits zero-hint success.
(3)~\emph{Self-verification:} shared proposer--verifier weights let aggressive selection over-optimize latent error.

Together, our findings and scaling laws point to a broader shift in how visual world models should be built and evaluated.
Rather than maximizing standalone visual richness and handing frozen features to an external planner, reliable control emerges when perception, dynamics, and planning co-adapt inside one action-coupled model.
A state earns its meaning for control not from what it mirrors in isolation, but from how faithfully it mediates action toward a goal.

%% file: sections/A0_preliminaries.tex
\section{Preliminaries: Energy-Based JEPAs, LeJEPA, and the Platonic Premise}
\label{app:preliminaries}
\appsupplement{\cref{sec:intro,sec:paradox} (mathematical background on EBMs, JEPAs, SIGReg, and the state-first premise)}

The state-first premise tested by the Rank--Control Paradox (\cref{sec:paradox}) builds on energy-based Joint-Embedding Predictive Architectures (JEPAs), SIGReg in LeJEPA, and the Platonic Representation Hypothesis; we review the three formulations below.

\paragraph{Energy-Based Models and JEPA.}
In the energy-based model (EBM) framework of~\citet{lecun2022path}, a world model assigns a scalar energy $\mathcal{E}_{\theta,\phi}(x, y, a) \ge 0$ to a tuple of context observation $x$, target observation $y$, and action $a$, with low energy for physically compatible transitions and high energy for incompatible ones.
A JEPA~\citep{lecun2022path,assran2023ijepa} evaluates this compatibility in an abstract latent space rather than in pixels, so that unpredictable sensory nuisance need not be reconstructed.
Although the general formulation allows an auxiliary latent variable $z$ with a capacity regularizer $R(z)$ to absorb uncertainty via $\inf_z [\mathcal{E}_{\theta,\phi}(x, y, a, z) + R(z)]$, practical world-model JEPAs such as LeWM~\citep{maes2026lewm} omit $z$ and reduce the energy to deterministic latent regression between encoded states $s_x = E_\theta(x)$ and $s_y = \bar{E}(y)$:
\begin{equation}
  \label{eq:jepa_energy}
  \mathcal{E}_{\theta,\phi}(x, y, a)
  = \bigl\|\bar{E}(y) - P_\phi\bigl(E_\theta(x),\, a\bigr)\bigr\|_2^2,
\end{equation}
where $P_\phi$ is a forward latent predictor and $\bar{E}$ is either a target/EMA encoder or $E_\theta$ itself (as in LeWM).
To avoid costly contrastive negative sampling, \emph{regularized} JEPAs minimize this regression energy together with an anti-collapse penalty $\mathcal{R}$ over a minibatch $\mathbf{x}$:
\begin{equation}
  \label{eq:jepa_reg_obj}
  \mathcal{L}_{\textnormal{JEPA}}(\theta, \phi)
  = \mathbb{E}_{(x, y, a)}\!\bigl[\mathcal{E}_{\theta,\phi}(x, y, a)\bigr]
  + \lambda_{\textnormal{reg}}\,\mathcal{R}\bigl(E_\theta(\mathbf{x})\bigr),
\end{equation}
where $\mathcal{R}$ prevents \emph{representation collapse} ($E_\theta(x) \equiv \text{const}$), which would otherwise flatten the energy surface to zero everywhere.

\paragraph{EBM Objective versus Flow-Matching Objective.}
Although SunyaWM shares latent-space prediction and the SIGReg anti-collapse penalty (\cref{eq:epps_pulley_cont}) with regularized JEPAs, its training objective is \emph{not} an energy function.
An EBM objective (\cref{eq:jepa_energy,eq:jepa_reg_obj}) defines a scalar compatibility potential $\mathcal{E}_{\theta,\phi}(x, y, a) \ge 0$ directly over endpoints: minimizing it pulls the predictor toward a point estimate, namely the conditional mean $\mathbb{E}[s_y \mid s_x, a]$, with residual loss equal to the undetermined conditional variance $\sigma_\perp^2$.
By contrast, SunyaWM's Masked Rectified Flow objective (\cref{eq:total_loss}) learns a time-indexed velocity field $v_\theta(\tilde{\mathbf{X}}(\tau), \tau^{\textnormal{eff}}, \mathcal{M})$ that transports Gaussian noise $\epsilon \sim \mathcal{N}(0, I)$ to the conditional distribution $P_\theta(\mathbf{X}_{\mathcal{M}} \mid \mathbf{X}_{\bar{\mathcal{M}}})$.
At each flow time $\tau \in [0, 1]$, its Bayes-optimal target is the conditional transport direction $\mathbb{E}[(\mathbf{X} - \epsilon)_{\mathcal{M}} \mid \tilde{\mathbf{X}}(\tau), \mathcal{M}]$, which parameterizes the full conditional distribution rather than a scalar energy surface (and need not be the gradient $-\nabla \mathcal{E}$ of any scalar energy).
Because this velocity error is integrated over $\tau$, its minimum residual loss on an undetermined direction scales linearly ($\tfrac{\pi}{2}\sigma_\perp$) rather than quadratically ($\sigma_\perp^2$), producing the qualitatively different occupancy inside the SIGReg gauge analyzed in \cref{app:sigreg_legacy} (\cref{fig:jepa_flow_pressure}).

\paragraph{LeJEPA and Sketched Isotropic Gaussian Regularization (SIGReg).}
\textbf{LeJEPA}~\citep{balestriero2025lejepa} sets $\mathcal{R}$ to a goodness-of-fit penalty toward the standard isotropic Gaussian $\mathcal{N}(0, I_D)$, the SIGReg gauge of the main body.
It needs no architectural heuristic against collapse (EMA teachers, stop-gradients, or asymmetric predictors).
The Cram\'er--Wold theorem reduces the fit to one dimension: the distribution of $W \in \mathbb{R}^D$ equals $\mathcal{N}(0, I_D)$ if and only if every 1D linear projection $y = \langle a, W \rangle$ along a unit direction $a \in \mathbb{S}^{D-1}$ follows $\mathcal{N}(0, 1)$.
Given a minibatch of $T$-step trajectories $\{W_{b,t}\}_{b=1}^B$ ($t{=}0,\dots,T{-}1$), SIGReg draws $P$ random unit sketch directions $a_p \sim \mathrm{Unif}(\mathbb{S}^{D-1})$ and forms the projections $y_{b,t,p} = \langle a_p, W_{b,t} \rangle$.
Along each direction, the 1D Epps--Pulley test~\citep{epps1983test} compares the empirical characteristic function $\hat{\phi}_{t,p}(\omega) = \frac{1}{B}\sum_{b=1}^B e^{i \omega y_{b,t,p}}$ with the standard normal characteristic function $\phi_0(\omega) = e^{-\omega^2/2}$:
\begin{equation}
  \label{eq:epps_pulley_cont}
  \mathcal{L}_{\textnormal{EP}}(y_{\cdot,t,p})
  = B \int_{-\infty}^{\infty} \bigl|\hat{\phi}_{t,p}(\omega) - \phi_0(\omega)\bigr|^2\, e^{-\omega^2/2}\,d\omega,
  \qquad
  \Lsigreg(\mathbf{W})
  = \frac{1}{T P} \sum_{t=0}^{T-1} \sum_{p=1}^{P} \mathcal{L}_{\textnormal{EP}}(y_{\cdot,t,p}),
\end{equation}
which is evaluated numerically at symmetric quadrature knots $\omega_n \in [0, 3]$ (\cref{eq:sigreg} in \cref{app:sigreg_legacy}).
In the population limit ($B \to \infty$), the integral $\int |\phi_{t,p}(\omega) - \phi_0(\omega)|^2 e^{-\omega^2/2}\,d\omega$ vanishes if and only if $\phi_{t,p} \equiv \phi_0$; minimizing $\Lsigreg$ therefore drives zero mean, unit variance, decorrelated coordinates ($\Sigma = \mathrm{Cov}(W) = I_D$), and Gaussian higher-order moments jointly.

\citet{balestriero2025lejepa} also motivate this isotropic target by the worst-case risk of a downstream linear probe.
Consider a ridge readout $\hat{w} = (\Sigma + \alpha I_D)^{-1}\mathbb{E}[W u]$ that predicts an arbitrary target $u$ from centered features with covariance $\Sigma$.
Subject to a fixed total variance $\mathrm{tr}(\Sigma) = D$, its minimax risk over unknown readout directions is smallest when all covariance eigenvalues are equal ($\lambda_1(\Sigma) = \dots = \lambda_D(\Sigma) = 1$).
The entropy-based effective rank then takes its maximal value $D$.
Visual world models such as \textbf{LeWM}~\citep{maes2026lewm} apply the same objective to action-conditioned latent dynamics.
They plan at test time with the Cross-Entropy Method (CEM), a forward search over sampled action sequences.

\paragraph{The Platonic Representation Hypothesis and Its Control Assumption.}
\citet{huh2024platonic} propose the \emph{Platonic Representation Hypothesis}: as models scale across architectures and modalities, their learned representations converge toward a shared statistical model of an observer-independent reality.
The name mirrors Plato's allegory of the cave, in which sensory observations are shadows of an ideal underlying state.
\citet{balestriero2026provingimprovingplatonicrepresentation} formalize this convergence within JEPAs.
They show how non-collapsed joint-embedding objectives recover invariant, high-rank latent factors of the underlying state of the world.

\citet{huh2024platonic} address convergence across models, not embodied control.
Carrying an analogous state-first premise into world models adds an implicit philosophical assumption: a visual latent $W_t = E_\theta(o_t)$ should recover a standalone Platonic Form (\emph{eidos}), a state with an intrinsic nature (\svabhava{}) that does not depend on action.
A latent state with high effective rank and high linear probing $R^2$, judged in isolation, would then be optimal for planning.
Our \textbf{Rank--Control Paradox} (\cref{sec:paradox}) tests this premise and finds that effective rank and linear probing do not reliably predict control.
An isotropic, full-rank covariance ($\Sigma = I_D$) is minimax-optimal for \emph{passive, unknown} linear readouts~\citep{balestriero2025lejepa}.
Embodied control, however, does not query $W_t$ as a static Form in isolation.
It queries how latent states change under actions and how a planner extracts trajectories from those transitions.
SunyaWM therefore does not treat SIGReg as a proxy for an action-independent Platonic ideal.
It keeps the SIGReg gauge as a coordinate-free, rotation-invariant reference rather than an isolated optimality target.
End-to-end 4-mode Masked Rectified Flow then lets action-conditioned gradients concentrate the latent geometry along controllable state--action transitions.

%% file: sections/A_related_work.tex
\section{Extended Related Work}
\label{app:related}
\appsupplement{\cref{sec:intro,sec:paradox} (literature positioning and detailed comparison across world--action models)}

Below we situate SunyaWM across representation learning, latent world models, masked trajectory modeling, diffusion planners, and offline goal-conditioned reinforcement learning, and provide a five-axis comparison with the concurrent LeWAM of~\citet{hegde2026lewam} (hereafter Hegde's LeWAM).

\paragraph{Representation quality and control.}
\citet{huh2024platonic} hypothesize that representations converge across models and modalities.
Our use of \emph{Platonic} concerns a narrower question: how well does a representation's ability to recover physical state predict its value for control?
Effective rank~\citep{roy2007effective,garrido2023rankme} measures how broadly variance is distributed.
Linear probing measures how accurately a linear readout recovers a target from a frozen representation.
On PushT, neither measure consistently orders controllers by success (\cref{tab:probing}).
Those checkpoints differ in architecture, width, and training budget.
The encoder interventions in \cref{fig:paradox_causal} and the matched attention ablation in \cref{tab:rope_matched_full} give more controlled comparisons.
These results concern readout and planning within models and leave cross-model alignment open.
Related work also finds that goal-reaching performance can remain strong despite imperfect next-state predictions~\citep{hu2026vpflow}.

\paragraph{Latent world models.}
Dreamer~\citep{hafner2023dreamerv3} learns behavior from imagined trajectories in a latent space trained by reconstruction.
TD-MPC2~\citep{hansen2024tdmpc2} learns an implicit world model and optimizes trajectories in latent space.
JEPAs~\citep{lecun2022path,assran2023ijepa} learn by predicting representations.
DINO-WM~\citep{zhou2024dinowm} plans over frozen DINOv2~\citep{oquab2024dinov2} features.
V-JEPA~2-AC~\citep{assran2025vjepa2} learns action-conditioned dynamics on a pretrained video representation, and PLDM~\citep{sobal2025pldm} learns latent dynamics from reward-free offline data.
LeWM~\citep{maes2026lewm} trains its encoder from scratch with SIGReg~\citep{balestriero2025lejepa}.
GC-IDM~\citep{nguyen2026gcidm} builds on LeWM by providing a route to amortized planning through a goal-conditioned inverse model trained on frozen LeWM features.
In SunyaWM, the encoder receives gradients from both future-state prediction and goal-conditioned action generation.

\paragraph{Sequence models and masked trajectories.}
Decision Transformer~\citep{chen2021decisiontransformer} predicts actions from trajectory history and a desired return.
Trajectory Transformer~\citep{janner2021trajectorytransformer} models trajectories autoregressively and plans with beam search.
Bidirectional masked prediction, familiar from BERT~\citep{devlin2019bert}, lets a later waypoint condition an earlier action.
UniMASK~\citep{carroll2022unimask} uses trajectory masks to specify tasks such as inverse dynamics and waypoint conditioning.
MaskDP~\citep{liu2022maskdp} uses masked autoencoding for single- and multi-goal reaching.
MTM~\citep{wu2023mtm} switches between forward and inverse prediction by changing the visible tokens.
From this line of work, SunyaWM inherits the use of masks to select the role of each slot.
Its flow loss allows repeated draws of the masked continuous latent states and actions given the same endpoints, which gives the planner its candidate trajectories (\cref{tab:novelty_compare}).

\paragraph{Trajectory diffusion and plan evaluation.}
Diffuser~\citep{janner2022diffuser} established joint state--action denoising, goal inpainting, and warm-started replanning.
Decision Diffuser~\citep{ajay2023decisiondiffuser} generates state trajectories and uses a separate inverse dynamics model to recover actions.
SunyaWM learns the latent state from pixels and trains with visible slots in both rows of the shared grid as conditions.
Its planner also builds on forward search (shooting methods), which scores sampled action sequences with a forward model.
Here a goal-bridging mask produces the proposals and a forward mask evaluates them with the same weights, which is self-verification.
The predicted goal distance can inherit errors shared by both passes.
The fixed-checkpoint comparison in \cref{tab:same_weights} measures how much the choice of planner matters for one learned model.

\paragraph{Action policies and joint world--action models.}
Diffusion Policy~\citep{chi2023diffusionpolicy} generates action chunks conditioned on observations.
Vision--language--action models such as OpenVLA~\citep{kim2024openvla} also condition actions on instructions.
PAD~\citep{guo2024pad} jointly denoises video latents and actions.
UVA~\citep{li2025uva} uses separate diffusion heads for video and actions, while UWM~\citep{zhu2025uwm} assigns a diffusion time to each modality.
PAD and UWM use the latents of a pretrained visual autoencoder.
Fu's LeWAM~\citep{fu2026lewam} learns the visual representation end-to-end.
It couples one-step JEPA dynamics to an action flow through separate parameter streams and asymmetric attention.
SunyaWM uses one bidirectional Transformer with a projection per row, and any world or action slot can serve as a condition, including a goal frame at an interior time step.

\paragraph{Detailed comparison with the concurrent LeWAM of Hegde et al.}
The concurrent LeWAM of~\citet{hegde2026lewam} (Hegde's LeWAM) shares several high-level ingredients with SunyaWM.
Both train a decoder-free ViT encoder with one token per frame from scratch with SIGReg (no EMA target encoder or stop-gradient) and a single bidirectional Transformer across four masked modes.
The two frameworks differ along five axes (\cref{tab:novelty_compare}).
\textbf{(1)~Generative formulation:} Hegde's LeWAM regresses future and past frame latents deterministically with a 1-step MSE loss.
It applies rectified flow only to a single target action chunk on a 4-frame window.
SunyaWM trains a single \emph{joint state--action} velocity field $v_\theta=(v_\theta^W,v_\theta^A)$ with Masked Rectified Flow over the full $2{\times}T$ shared grid.
\textbf{(2)~Masking modes:} Hegde's LeWAM runs four fixed local modes on every batch: 1-step forward, 1-step backward, 1-step inverse, and policy with masked past actions.
SunyaWM trains multi-step goal-bridging, multi-step forward, trajectory-wide inverse, and random masks over both rows.
Half of its goal-bridging masks use goal clamping, a training rule that stops the trajectory at its goal after a variable number of steps.
\textbf{(3)~Attention geometry:} Hegde's LeWAM uses standard bidirectional self-attention with modality, frame, and noise-level embeddings.
SunyaWM couples latent states and actions through Mutual Phase-Coupled Attention, with an action phase gated by each action's effective flow time $\tau^{\textnormal{eff}}_{A,t}$ and exact midpoint symmetry (\cref{sec:phase}).
\textbf{(4)~Planning strategy:} Hegde's LeWAM runs autoregressive multi-step rollouts inside a gradient-free \emph{Diffusion-Steering MPC}.
This planner searches the policy noise $\epsilon_{1:H}$ with DS-CEM, MPPI, or CMA-ES, using a typical-set spherical projection toward a retrieved goal latent.
SunyaWM plans by joint completion between the fixed endpoints $(W_0,W_{\textnormal{goal}})$ and ranks the proposals by self-verification ($J_{\min}$), which removes the dependence on a fixed goal-slot (remaining-horizon) hint.
On a fixed SunyaWM PushT checkpoint, joint completion with self-verification also outperforms gradient-based noise-space steering (\cref{tab:same_weights}), and in matched-budget multi-environment evaluations it outperforms Hegde's LeWAM with DS-MPC (\cref{tab:multi_env}).
\textbf{(5)~Representation perspective:} Hegde's LeWAM evaluates its latents with linear probes against visual distractors, without spectral rank analysis.
SunyaWM reports the Rank--Control Paradox and shows how end-to-end joint flow gradients compress the latent states under SIGReg into a compact actuated subspace (\cref{sec:paradox,sec:sigreg}).

\paragraph{Flow objectives and denoising schedules.}
Flow matching and rectified flow~\citep{liu2023rectified,lipman2023flow} train a velocity field along paths between noise and data.
Diffusion Forcing~\citep{chen2024diffusionforcing} assigns noise levels to individual tokens in a causal sequence model.
Its pyramid schedule motivates our near-term-first sampler.
In our default bidirectional model, visible slots stay clean and all masked slots share one flow time per training example.
The variant with independent flow times is evaluated in \cref{tab:ablations}.

\paragraph{Data-dependent relative position.}
RoPE~\citep{su2024rope} makes the query--key rotation depend on relative position.
CoPE~\citep{golovneva2024cope} accumulates learned contextual increments, and GTA~\citep{miyato2024gta} transforms attention features according to relative camera geometry.
Mamba-3~\citep{lahoti2026mamba3} extends the state-space approach of Mamba-2~\citep{dao2024mamba2} with data-dependent complex rotations.
In SunyaWM, the actions between two tokens determine the action phase, the cumulative part of the relative phase.
Because these rotations are diagonal in complex form and so commute, their product alone cannot distinguish permutations of a fixed set of increments.
Token content, intermediate prefix sums, and the local phases of each layer can still distinguish trajectories (\cref{sec:phase}).

\paragraph{Offline goal-conditioned reinforcement learning.}
OGBench~\citep{park2025ogbench} benchmarks goal-conditioned behavioral cloning (GCBC) and value-based offline RL methods such as GCIVL, GCIQL, QRL~\citep{wang2023qrl}, CRL~\citep{eysenbach2022crl}, and HIQL~\citep{park2023hiql}.
On visual control benchmarks including PushT, Cube, and Puzzle~$3{\times}3$, we follow the image-goal offset protocol of Fu's LeWAM~\citep{fu2026lewam} and add a local GCBC baseline on PushT (\cref{tab:main_pusht}).

\begin{table*}[t!]
  \caption{\textbf{Trajectory completion and planning across world--action models.} Comparison of Diffuser, masked trajectory models (MTMs), UWM, Fu's LeWAM~\citep{fu2026lewam}, Hegde's LeWAM~\citep{hegde2026lewam}, and SunyaWM. The verification row asks whether the reported planner reuses its proposal model to score the consequences of sampled actions.}
  \label{tab:novelty_compare}
  \centering
  \small
  \setlength{\tabcolsep}{3.5pt}
  \resizebox{\textwidth}{!}{%
  \begin{tabular}{@{}lcccccc@{}}
    \toprule
    Component & Diffuser & MTMs & UWM & Fu's LeWAM & Hegde's LeWAM & \textbf{SunyaWM} \\
    \midrule
    Joint state--action trajectory denoising/flow & \cmark & masked regression & \cmark & partial (1-step MSE + sep.\ action flow) & partial (1-step MSE + action flow) & \cmark \\
    End-to-end visual latent learning & \xmark (low-dim.\ states) & \xmark (state vectors) & \xmark (frozen VAE) & \cmark (SIGReg) & \cmark (SIGReg) & \cmark (SIGReg) \\
    Bidirectional completion & \cmark & \cmark & \cmark & limited (asym.\ masks) & 4 local modes & \cmark (multi-step bridge) \\
    Arbitrary slot masking & state inpainting & \cmark & per modality & limited & \xmark (fixed 4 modes) & \cmark \\
    Action-conditioned cumulative phase & \xmark & \xmark & \xmark & \xmark & \xmark & \cmark \\
    Same-model forward verification & \xmark & \xmark & \xmark & \xmark (BPTT via world stream) & DS-MPC (noise search) & \cmark (direct bridge + $J_{\min}$) \\
    \bottomrule
  \end{tabular}%
  }
\end{table*}

\FloatBarrier

%% file: sections/06_appendix.tex
\section{SIGReg Quadrature, Complex Extension, and 4-Mode Masking Details}
\label{app:sigreg_legacy}
\appsupplement{\cref{sec:sigreg,sec:flow} (shared grid conventions, SIGReg quadrature and measurements, sampling rules of the four masks, and complex SIGReg)}

\begin{figure}[!htb]
  \centering
  \includegraphics[width=\textwidth]{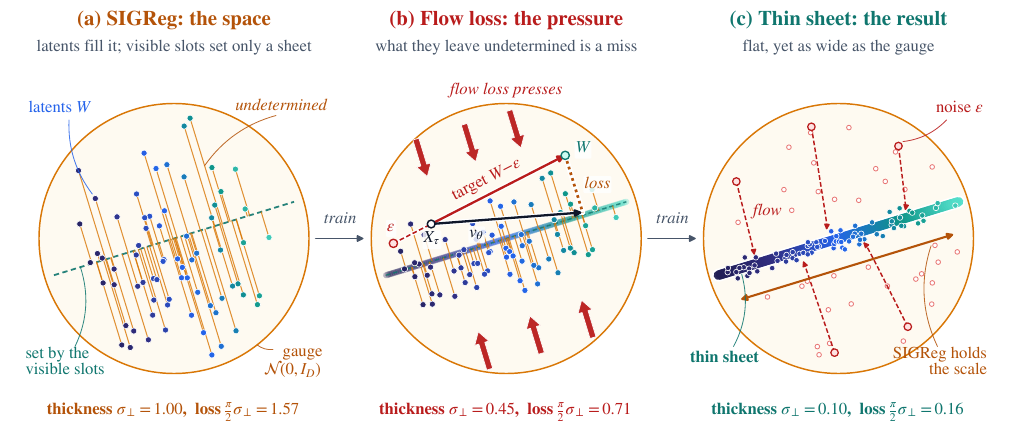}
  \caption{\textbf{How the flow loss presses the latents into a thin sheet inside the SIGReg gauge.} The three circles show the gauge $\mathcal{N}(0,I_D)$ of \cref{fig:sigreg_3d} in a two-dimensional slice, where the sheet is a line, and each dot keeps its place on the sheet across the panels. A gold stem joins each latent to the place on the sheet that the visible slots set, so its length is what they leave undetermined. (a)~SIGReg supplies the space, and with SIGReg alone the latents fill it. (b)~From $X_\tau$, on the line from noise $\epsilon$ to a latent $W$, $v_\theta$ can aim only at the sheet, so its deviation from the target $W-\epsilon$ is the stem of $W$. The flow loss therefore presses on every stem from both sides of the sheet, with a force that does not fade as the stems shorten. (c)~The latents settle into a thin sheet, onto which noise from anywhere in the gauge flows, and SIGReg holds its scale within the sheet. The example is a two-dimensional toy model, exact at the optimal $v_\theta$: the visible slots set one coordinate and leave the other undetermined with standard deviation $\sigma_\perp$, for which the smallest flow loss is $\tfrac{\pi}{2}\sigma_\perp$. The arrows from $X_\tau$ are drawn over the remaining flow time, the compression arrows are schematic, and the circle marks two standard deviations.}
  \label{fig:sigreg_flow_landscape}
\end{figure}

\begin{figure}[!htb]
  \centering
  \includegraphics[width=\textwidth]{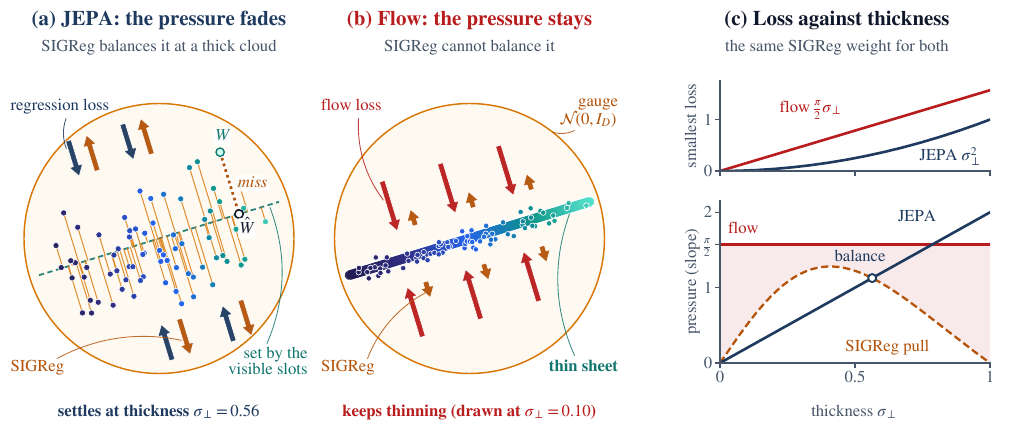}
  \caption{\textbf{JEPA regression loss versus flow loss at the same SIGReg weight.} The toy model and dots are the same as in \cref{fig:sigreg_flow_landscape}. (a)~A JEPA predictor regresses the latent itself: its best prediction $\hat{W}$ is the place that the visible slots set, and the smallest loss is the mean squared error, $\sigma_\perp^2$. Its pressure on the thickness, $2\sigma_\perp$, fades as the cloud thins, and SIGReg balances it, leaving a thick cloud. (b)~The smallest flow loss is $\tfrac{\pi}{2}\sigma_\perp$, so its pressure stays at $\tfrac{\pi}{2}$, above the pull of SIGReg at every thickness, and the cloud keeps thinning. (c)~The smallest loss (top) and its slope, the pressure on the thickness (bottom), with the pull of SIGReg toward the full gauge (dashed); the shaded band is the excess of the flow pressure over that pull. In (a) and (b) the arrow lengths are proportional to the pressure of the loss and to the pull of SIGReg. The SIGReg weight is $8$ in the toy model's units, and panel (b) is drawn at $\sigma_\perp = 0.10$.}
  \label{fig:jepa_flow_pressure}
\end{figure}

Below we specify the shared-grid conventions, the discrete quadrature for SIGReg (\cref{app:preliminaries}) and its occupancy measurements (\cref{fig:sigreg_3d}), how the thin sheet arises inside the gauge and why a regression loss does not produce it (\cref{fig:sigreg_flow_landscape,fig:jepa_flow_pressure}), the sampling rules for all four training masks, and an optional complex SIGReg extension.

\paragraph{Shared Grid: Motivation and Conventions.}

In visual control, raw observations $o_t$ and continuous motor commands $a_t \in \mathbb{R}^{d_a}$ have distinct physical interfaces, and the shared $2 \times T$ grid of \cref{sec:sigreg} prevents this difference from dividing the model architecture.
Within the grid, only $A_0,\ldots,A_{T-2}$ bridge adjacent observed frames.
The last block $A_{T-1}$ begins at the final frame $W_{T-1}$.
SIGReg acts on the world row only, so the action distribution can retain cross-coordinate correlations and temporal dependence after standardization.

\paragraph{Numerical Quadrature for Real SIGReg.}
Following~\citet{balestriero2025lejepa} and~\citet{maes2026lewm}, we discretize the continuous Epps--Pulley integral in \cref{eq:epps_pulley_cont} by quadrature, a weighted sum over $N_q{=}17$ uniform knots $\omega_n \in [0, 3]$.
The trapezoid weights $w_n$ are scaled by $2 e^{-\omega_n^2/2}$ (symmetrized over $[-3,3]$), and each batch uses $P{=}1024$ random unit directions:
\begin{equation}
  \label{eq:sigreg}
  \Lsigreg(\mathbf{W})
  = \frac{B}{T P} \sum_{t, p, n} w_n\,
    \bigl|\hat{\phi}_{t,p}(\omega_n) - \phi_0(\omega_n)\bigr|^2.
\end{equation}

\paragraph{Same Penalty, Different Occupancy: Measurements.}
SIGReg leaves room for the flow loss to decide where the variance goes (\cref{sec:sigreg}, \cref{fig:sigreg_3d}).
For a uniformly random unit direction $a$, $\mathbb{E}_a[\mathrm{Var}\langle a, W\rangle] = \mathrm{tr}(\Sigma)/D$ with $\Sigma = \mathrm{Cov}(W)$, so the mean projected variance measures average scale.
Individual projections can also show anisotropy and departures from Gaussianity.
We test this on $4{,}000$ held-out PushT frames with $P{=}1024$ directions shared by both encoders.
The 5th--95th percentile range of the projection standard deviations is $0.90$--$1.10$ for LeWM and $0.74$--$1.49$ for SunyaWM (median $1.09$).
SunyaWM concentrates $99\%$ of its variance in $11$ principal directions.
On batches of $256$ frames, the statistic in \cref{eq:sigreg} is $1.9$ for LeWM and $6.5$ for SunyaWM, against $1.0$ for exact samples from the SIGReg gauge $\mathcal{N}(0,I_D)$.
Doubling the weight in a separate run also yields low rank: we use $\lambda_{\textnormal{reg}}{=}0.045$ versus $0.09$ in LeWM, and a $20\text{k}$-step SunyaWM run at $0.09$ still has effective rank $10.3$.
A Gaussian marginal comparison and its implications for flow matching are given in \cref{prop:w2_geodesic}.

\paragraph{From the Gauge to the Thin Sheet.}
\Cref{fig:sigreg_flow_landscape} illustrates on a two-dimensional toy model how the thin sheet of \cref{fig:sigreg_3d}(b) arises.
SIGReg supplies the space: the gauge $\mathcal{N}(0,I_D)$ has no preferred direction, so the world may be encoded anywhere in it, and SIGReg alone leaves the latents filling it.
Flow matching then searches this space.
A training step draws noise $\epsilon$ from the gauge, pairs it with a visual latent $W$, and regresses $v_\theta(X_\tau)$ toward the target velocity $W-\epsilon$ at a point $X_\tau = \tau W + (1-\tau)\epsilon$ along the straight line between them (\cref{eq:interp,eq:total_loss}).
The visible slots set part of $W$, and $v_\theta$ can aim at that part exactly; it can only average what they leave undetermined, and the resulting residual incurs the loss.
In the toy model, the latent has two coordinates, of which the visible slots set one (the sheet, a line in the figure) and leave the other undetermined and Gaussian with standard deviation $\sigma_\perp$.
For the undetermined coordinate, $\mathrm{Var}(W-\epsilon \mid X_\tau) = \sigma_\perp^2 / \bigl(\tau^2\sigma_\perp^2 + (1-\tau)^2\bigr)$, whose mean over $\tau \sim \mathcal{U}(0,1)$ is $\tfrac{\pi}{2}\sigma_\perp$ (a boundary mass $p_0$ at $\tau{=}0$ modifies this to $(1-p_0)\tfrac{\pi}{2}\sigma_\perp + p_0\sigma_\perp^2$, preserving the nonzero slope at $\sigma_\perp{=}0$).
The smallest flow loss that any $v_\theta$ can reach thus grows in proportion to the thickness of the latents off the sheet, and the coordinate that the visible slots set adds nothing to it.
Only the encoder can lower this term by shrinking variance along the undetermined direction, and the pressure to do so does not weaken as the sheet thins.
The pressure acts only off the sheet: the coordinate that the visible slots set carries none and SIGReg holds its scale, so the latents flatten into a sheet and do not shrink to a point.
In the toy model, SIGReg depends on $\sigma_\perp$ only through $\sigma_\perp^2$, so its pull back toward the full gauge vanishes for a thin sheet, while it still sets the scale within the sheet ($1.22$ and $1.33$ times that of the gauge in panels (b) and (c)).
The space thus comes from SIGReg and the sheet from the flow loss, which is consistent with the persistently low effective rank observed above when the SIGReg weight is doubled.

\paragraph{Regression Loss versus Flow Loss.}
\Cref{fig:jepa_flow_pressure} repeats the toy analysis with the regression loss of a JEPA (\cref{eq:jepa_energy}) in place of the flow loss.
A JEPA predictor regresses the latent itself, so its smallest loss is the variance of what the visible slots leave undetermined, $\sigma_\perp^2$.
The flow loss regresses a velocity, and its smallest value is $\tfrac{\pi}{2}\sigma_\perp$: within about $\sigma_\perp$ of $\tau = 1$, little flow time remains, and even a small offset incurs a velocity error of order one.
The pressure on the thickness is the slope of the smallest loss, which is $2\sigma_\perp$ for the regression loss and $\tfrac{\pi}{2}$ for the flow loss.
The first fades as the latents thin, and the second does not.
The pull of SIGReg toward the full gauge also fades in proportion to $\sigma_\perp$.
Against the regression loss, SIGReg therefore prevails near the sheet once its weight passes a threshold, and the latents settle at the thickness where the two balance.
Against the flow loss, SIGReg yields near the sheet at every weight, so the thin sheet remains a stable equilibrium.
In the toy model, for every SIGReg weight between $3.0$ and $9.8$ (in the toy model's units), the latents settle into a thick cloud under the regression loss, whereas the thin sheet is the only stable equilibrium of the flow loss; at weight $8$ (\cref{fig:jepa_flow_pressure}), the regression equilibrium lies at $\sigma_\perp = 0.56$.
This is consistent with the measurements of \cref{sec:sigreg}: LeWM, which combines a regression loss with SIGReg, keeps an effective rank of $92.5$, whereas SunyaWM has an effective rank of $10.8$ and remains low at $10.3$ under LeWM's SIGReg weight.

\paragraph{Sampling Rules of the Four Mask Modes.}
Per training trajectory $(W_{0:T-1}, A_{0:T-1})$, we sample one of the four mask modes:
\textbf{(i)~Goal-bridging ($30\%$):} $W_0$ and the goal $W_k$ are visible, and all other world slots ($\mathbf{W}_{\setminus\{0,k\}}$) and all $\mathbf{A}$ are masked.
Half of these samples use variable-horizon \emph{goal clamping}, which stops the trajectory at its goal.
We sample an integer $G \in \{1, \dots, (T-1)f_s\}$, assign each frame $t \in \{0,\dots,T-1\}$ to raw step $\min(t f_s, G)$, and fix the goal slot at $k = T{-}1$ (keeping $W_0$ and $W_{T-1}$ visible).
Raw actions from step $G$ onward are set to zero before standardization.
The other half keep unclamped physics with random $k \in \{1, \dots, T-1\}$.
\textbf{(ii)~Forward ($25\%$):} $W_{0:c}$ ($c \in \{0,\dots,T-2\}$) and all $\mathbf{A}$ are visible, and $W_{c+1:T-1}$ are masked.
\textbf{(iii)~Inverse ($15\%$):} All $\mathbf{W}$ are visible, and all $\mathbf{A}$ are masked.
\textbf{(iv)~Random ($30\%$):} Each slot is masked independently, with $p_W \sim \mathcal{U}(0.25, 0.75)$ and $p_A \sim \mathcal{U}(0.25, 0.85)$ for the world and action rows, respectively (guaranteeing $\ge 1$ visible world slot and $\ge 1$ masked slot per row).
During training, flow time $\tau \sim \mathcal{U}(0, 1)$ receives extra boundary mass $p(\tau{=}0){=}0.15$ for a sharp initial velocity.

\paragraph{Complex SIGReg ($\mathcal{CN}(0, 2I)$) Extension.}
\label{app:complex_sigreg}

To pair the complex form $U(\theta)$ of our rotations (\cref{sec:phase}) with a latent state of matching symmetry, our framework supports \textbf{Complex SIGReg}.
It regularizes $W \in \mathbb{R}^{2d}$ viewed as $z = u + i v \in \mathbb{C}^d$ toward the proper circularly symmetric complex normal distribution $\mathcal{CN}(0, 2 I_d)$, whose law is unchanged when $z$ is multiplied by a unit phase factor $e^{i\alpha}$.
Equivalently, $u, v \sim \mathcal{N}(0, I_d)$ are independent with zero pseudo-covariance $\mathbb{E}[z z^\top] = 0$ (the second moment without conjugation).

For $P_c$ random complex unit directions $a_p = a_{p,r} + i a_{p,i} \in \mathbb{C}^d$ with $\|a_p\|_2 = 1$, we compute Hermitian inner products
\begin{equation}
  y_{b,t,p} = a_p^\dagger z_{b,t} = (u_{b,t}^\top a_{p,r} + v_{b,t}^\top a_{p,i}) + i(v_{b,t}^\top a_{p,r} - u_{b,t}^\top a_{p,i}) \in \mathbb{C}.
\end{equation}
We evaluate two coupled statistics:
\begin{enumerate}
  \item \textbf{2D Polar Complex Epps--Pulley Statistic:} Over radial knots $r_n \in [0, 3]$ and $M$ coupled phase angles $\varphi_m \in [0, \pi)$, we test the rotated projections $\mathrm{Re}(e^{-i\varphi_m} y_{b,t,p}) = \cos(\varphi_m) y_r + \sin(\varphi_m) y_i$ against $\phi_0(r) = e^{-r^2/2}$.
  The 2D polar Jacobian weight $w^{\textnormal{cplx}}_n \propto r_n e^{-r_n^2 / 2}$ is calibrated so the null-hypothesis expectation $\mathbb{E}_{H_0}[\mathcal{L}_{\textnormal{cf}}]$ matches real SIGReg.
  \item \textbf{Explicit Circularity / Zero Pseudo-Covariance Penalty:} Writing $\mathbb{E}_b[\cdot] \triangleq \frac{1}{B}\sum_{b=1}^B [\cdot]$ for the minibatch mean, to drive $\mathbb{E}[z z^\top] \to 0$ (a second-moment condition for circular symmetry), we add
  \begin{equation}
    \mathcal{L}_{\textnormal{circ}} = \frac{B}{T P_c}\sum_{t,p} \bigl|\mathbb{E}_b\bigl[y_{b,t,p}^2\bigr]\bigr|^2
    = \frac{B}{T P_c}\sum_{t,p} \Bigl[\bigl(\mathbb{E}_b[y_r^2 - y_i^2]\bigr)^2 + 4\,\bigl(\mathbb{E}_b[y_r y_i]\bigr)^2\Bigr],
  \end{equation}
  yielding $\mathcal{L}_{\textnormal{SIGReg}}^{\mathbb{C}} = \mathcal{L}_{\textnormal{cf}} + \lambda_{\textnormal{circ}} \mathcal{L}_{\textnormal{circ}}$ (default $\lambda_{\textnormal{circ}} = 0.02$).
\end{enumerate}

\textbf{Rationale and compatibility with rotary attention.}
By the complex Cram\'er--Wold theorem (one-dimensional projections determine a distribution), $z \sim \mathcal{CN}(0, 2I_d)$ if and only if every unit projection $y = a^\dagger z$ satisfies $\mathrm{Re}(e^{-i\phi} y) \sim \mathcal{N}(0, 1)$ for all $\phi \in [0, \pi)$.
Writing the 2D frequency variable in polar form $\omega = r e^{i\phi}$ ($d^2\omega = r\,dr\,d\phi$) yields the radial Jacobian weight $r e^{-r^2/2}$ in $\mathcal{L}_{\textnormal{cf}}$.
An improper complex Gaussian ($\Gamma \triangleq \mathbb{E}[z z^\top] \neq 0$) breaks phase invariance ($e^{i\alpha} z \overset{d}{\neq} z$) and satisfies $\mathbb{E}[y^2] = a^\dagger \Gamma \bar{a}$.
Penalizing $|\mathbb{E}_b[y_{b,t,p}^2]|^2$ across random complex directions therefore drives $\Gamma \to 0$ and enforces equal variance and zero cross-correlation between paired real and imaginary channels.
This matches rotary and Mutual Phase-Coupled Attention (\cref{sec:phase}): each head applies a diagonal unitary rotation $U(\theta) \in U(1)^r \subset U(r)$, under which $\mathcal{CN}(0, 2I_r)$ on each head subspace is distributionally invariant for any fixed phase (\cref{prop:unitary_closure}).
The same penalty can therefore be applied to the visual latents $W_t$, or to the projected queries and keys $(q_i, k_j) \in \mathbb{C}^r$ before the rotation, to enforce circular symmetry inside the attention subspace.
In our main experiments we regularize $W_t$ with real SIGReg, whose exact optimum $\mathcal{N}(0, I_{2d})$ is already equivalent to $\mathcal{CN}(0, 2I_d)$.

\section{Theoretical Properties of the SIGReg Gauge and the Phase Rotations}
\label{app:theory}
\appsupplement{\cref{sec:sigreg,sec:flow,sec:phase} (proofs of rotational closure, path additivity, attention duality, and multimodal flow transport)}

We formalize the properties behind three components of \textbf{SunyaWM}, in this order: the SIGReg gauge (\cref{sec:sigreg}), Mutual Phase-Coupled Attention (\cref{sec:phase}), and joint completion with Masked Rectified Flow (\cref{sec:flow}).

\subsection{The SIGReg Gauge and Closure under Rotation}

SIGReg regularizes the visual latents toward the SIGReg gauge $\mathcal{N}(0, I_{2d})$, which has no preferred coordinate axis.
\Cref{prop:unitary_closure} shows that the rotations of \cref{sec:phase}, which take the form of diagonal unitaries in complex notation, leave this gauge unchanged.

\begin{proposition}[Unitary Rotational Closure and Norm Preservation under SIGReg]
\label{prop:unitary_closure}
Let $W \in \mathbb{R}^{2d}$ follow the SIGReg gauge $\mathcal{N}(0, I_{2d})$ targeted by \cref{eq:sigreg}.
Identify $W = (u_1, v_1, \dots, u_d, v_d)^\top$ with the complex vector $z = u + i v \in \mathbb{C}^d$ ($u, v \in \mathbb{R}^d$), so that $z \sim \mathcal{CN}(0, 2 I_d)$, the circularly symmetric complex normal, with zero pseudo-covariance $\mathbb{E}[z z^\top] = 0$.
For any diagonal unitary $U(\theta) = \mathrm{diag}(e^{i\theta_1}, \dots, e^{i\theta_d})$ with fixed phase angles $\theta \in \mathbb{R}^d$, the following hold:
\begin{enumerate}
  \item \textbf{Norm Preservation:} $\|U(\theta) z\|_2 = \|z\|_2$ deterministically.
  Moreover, for any sequence of $L$ composed action increments $\Phi_L = \sum_{s=0}^{L-1} \Delta\theta_s$, the composed rotation $\prod_{s=0}^{L-1} U(\Delta\theta_s) = U(\Phi_L)$ has unit spectral norm ($\|U(\Phi_L)\|_2 = 1$).
  \item \textbf{Distributional Invariance:} $U(\theta) z \overset{d}{=} z \sim \mathcal{CN}(0, 2 I_d)$, or equivalently $R(\theta) W \overset{d}{=} W \sim \mathcal{N}(0, I_{2d})$ under the real block-diagonal rotation $R(\theta) = \mathrm{blockdiag}(R_2(\theta_1), \dots, R_2(\theta_d))$, where $R_2(\theta_j) \in SO(2)$ is the $2{\times}2$ planar rotation (\cref{eq:mat_exp}).
\end{enumerate}
\end{proposition}

In words, rotations preserve vector length, and a fixed rotation maps the SIGReg gauge onto itself.

\begin{proof}
Each diagonal entry satisfies $|e^{i\theta_j}| = 1$, so $U(\theta)$ is unitary ($U(\theta)^\dagger U(\theta) = I_d$), which gives $\|U(\theta) z\|_2^2 = z^\dagger U(\theta)^\dagger U(\theta) z = \|z\|_2^2$.
Because diagonal matrices commute,
\begin{equation*}
  \prod_{s=0}^{L-1} U(\Delta\theta_s)
  = \mathrm{diag}\!\left(e^{i\sum_{s=0}^{L-1} \Delta\theta_{s,1}}, \dots, e^{i\sum_{s=0}^{L-1} \Delta\theta_{s,d}}\right)
  = U(\Phi_L),
\end{equation*}
whose singular values are identically $1$ for every horizon length $L \ge 1$.
For distributional invariance, each $2\times 2$ block $R_2(\theta_j) \in SO(2)$ is orthogonal, so $R(\theta)^\top R(\theta) = I_{2d}$.
Since $W \sim \mathcal{N}(0, I_{2d})$ is centered Gaussian, $R(\theta) W$ is centered Gaussian with covariance $R(\theta) I_{2d} R(\theta)^\top = I_{2d}$, establishing $R(\theta) W \overset{d}{=} W$.
\end{proof}

\begin{remark}[Scope of Distributional Invariance]
Pointwise norm preservation holds even when phase angles depend on the input.
By contrast, distributional invariance applies to fixed rotations (and, by conditioning, to rotations independent of $W$).
A data-dependent phase can alter the marginal law (e.g., rotating a complex scalar $z$ by $-\arg z$ maps it to $|z|$).
For a general centered Gaussian $\mathcal{N}(0, \Sigma)$, a fixed rotation preserves the law if and only if $R\Sigma R^\top = \Sigma$.
In SunyaWM, SIGReg regularizes the visual latents $W_t$, whereas the rotations act on projected attention queries and keys.
\end{remark}

\subsection{Path Additivity, Midpoint Symmetry, and Attention Duality}

Two algebraic identities govern the action phase and the local phase in Mutual Phase-Coupled Attention (\cref{eq:cumphase,eq:rel_decomp}).
For completeness, with rotation $R(\theta) \in SO(2)^r$ applied to queries and keys at block $\ell$, the mutual attention logits are
\begin{equation}
  \label{eq:unitary_attn}
  S^{(\ell)}_{i \leftarrow j} = d_h^{-1/2}\, q_i^{\top} R\bigl(\theta^{(\ell)}_j - \theta^{(\ell)}_i\bigr)\, k_j,
  \qquad
  S^{(\ell)}_{j \leftarrow i} = d_h^{-1/2}\, q_j^{\top} R\bigl(\theta^{(\ell)}_i - \theta^{(\ell)}_j\bigr)\, k_i.
\end{equation}

\begin{proposition}[Telescoping Equivalence of State-Difference Integration and Local Phases]
\label{prop:telescope}
Let $\delta\theta^{(\ell)}(W_t) \in \mathbb{R}^{H \times r}$ denote the layer-$\ell$ data-dependent local phase emitted by the latent state $W_t$, and define the per-step state-difference increment $\Delta\theta^W_s \triangleq \delta\theta^{(\ell)}(W_{s+1}) - \delta\theta^{(\ell)}(W_s)$.
Then for any pair of time indices $0 \le i < j < T$, the cumulative path sum telescopes to the endpoint difference:
\begin{equation}
  \label{eq:telescope}
  \sum_{s=i}^{j-1} \Delta\theta^W_s
  = \sum_{s=i}^{j-1} \bigl(\delta\theta^{(\ell)}(W_{s+1}) - \delta\theta^{(\ell)}(W_s)\bigr)
  = \delta\theta^{(\ell)}(W_j) - \delta\theta^{(\ell)}(W_i).
\end{equation}
\end{proposition}

In words, the changes in the local phase along a path sum to the difference between its two endpoints.

\begin{proof}
Expanding the finite sum cancels every interior term $\delta\theta^{(\ell)}(W_s)$ for $i < s < j$, leaving $\delta\theta^{(\ell)}(W_j) - \delta\theta^{(\ell)}(W_i)$.
Combining \cref{eq:telescope} with the exclusive prefix sum $C_j - C_i = \sum_{s=i}^{j-1}\Delta\theta_s$ recovers the relative phase decomposition in \cref{eq:rel_decomp}.
\end{proof}

\begin{remark}[Interpretation of the Local Phase]
Each action increment $\Delta\theta_s$ is a phase shift per action block, whereas the local phase $\delta\theta^{(\ell)}_l = \phi_\ell(h^{(\ell)}_l)$ is computed from layer-$\ell$ hidden states that already aggregate bidirectional context.
\Cref{prop:telescope} holds verbatim for these local phases, so no path integration over intermediate state differences is needed.
\end{remark}

\begin{proposition}[Midpoint Symmetry and Forward--Inverse Attention Duality]
\label{prop:midpoint}
Under the base phases in \cref{eq:cumphase} and the attention logits in \cref{eq:unitary_attn}, the following hold for every transition $W_t \xrightarrow{A_t} W_{t+1}$ ($0 \le t < T{-}1$) and every token pair $(W_i, A_j)$:
\begin{enumerate}
  \item \textbf{Midpoint Symmetry:} The base phase of $A_t$ bisects the unwrapped phase interval between $W_t$ and $W_{t+1}$:
  \begin{equation}
    \label{eq:midpoint_sym}
    \Phi^A_t - \Phi^W_t = \Phi^W_{t+1} - \Phi^A_t = \tfrac{1}{2}\bigl(\theta^{\textnormal{static}}_{1} + \Delta\theta_t\bigr),
    \qquad
    (\Phi^A_t - \Phi^W_t) + (\Phi^W_{t+1} - \Phi^A_t) = \Phi^W_{t+1} - \Phi^W_t.
  \end{equation}
  \item \textbf{Inverse-Rotation Duality:} In full bidirectional attention, the rotation governing $W_i \leftarrow A_j$ is, in complex form, the exact Hermitian adjoint (conjugate transpose) and inverse of the one governing $A_j \leftarrow W_i$:
  \begin{equation}
    \label{eq:inv_duality}
    U\bigl(\theta^{(\ell)}_{A_j} - \theta^{(\ell)}_{W_i}\bigr)^{\dagger}
    = U\bigl(\theta^{(\ell)}_{A_j} - \theta^{(\ell)}_{W_i}\bigr)^{-1}
    = U\bigl(\theta^{(\ell)}_{W_i} - \theta^{(\ell)}_{A_j}\bigr),
  \end{equation}
  equivalently $R\bigl(\theta^{(\ell)}_{A_j} - \theta^{(\ell)}_{W_i}\bigr)^{\top} = R\bigl(\theta^{(\ell)}_{W_i} - \theta^{(\ell)}_{A_j}\bigr)$ in the real representation.
\end{enumerate}
\end{proposition}

In words, each action sits halfway in phase between its two latent states, and swapping two tokens inverts the rotation.

\begin{proof}
For (1), recall $\theta^{\textnormal{static}}_1 = \omega$ and $C_{t+1} = C_t + \Delta\theta_t$.
Substituting \cref{eq:cumphase} gives
\begin{align*}
  \Phi^A_t - \Phi^W_t
  &= \bigl((t+\tfrac{1}{2})\omega + C_t + \tfrac{1}{2}\Delta\theta_t\bigr) - (t\omega + C_t)
   = \tfrac{1}{2}(\omega + \Delta\theta_t), \\
  \Phi^W_{t+1} - \Phi^A_t
  &= \bigl((t+1)\omega + C_t + \Delta\theta_t\bigr) - \bigl((t+\tfrac{1}{2})\omega + C_t + \tfrac{1}{2}\Delta\theta_t\bigr)
   = \tfrac{1}{2}(\omega + \Delta\theta_t),
\end{align*}
and summing the two equalities yields $\Phi^W_{t+1} - \Phi^W_t = \omega + \Delta\theta_t$.
For (2), for a fixed head, $U(\phi) = \mathrm{diag}(e^{i\phi_1}, \dots, e^{i\phi_r})$ is diagonal unitary, so its Hermitian adjoint coincides with its inverse and conjugates each entry: $U(\phi)^\dagger = U(\phi)^{-1} = \mathrm{diag}(e^{-i\phi_1}, \dots, e^{-i\phi_r}) = U(-\phi)$.
Setting $\phi = \theta^{(\ell)}_{A_j} - \theta^{(\ell)}_{W_i}$ gives \cref{eq:inv_duality}, and the real-block identity follows from $R_2(\phi_k)^\top = R_2(-\phi_k)$.
\end{proof}

\subsection{Multimodal Joint Completion: MSE Collapse vs.\ Conditional Flow Transport}

Joint completion toward a goal requires a generative transport objective, not deterministic mean-squared-error (MSE) regression.

\begin{proposition}[Mode Averaging under MSE vs.\ Marginal Recovery under Conditional Rectified Flow]
\label{prop:multimodal_flow}
Consider joint completion $P(X \mid c)$ with finite second moment $\mathbb{E}[\|X\|_2^2 \mid c] < \infty$, where $X = (\mathbf{W}_{\setminus\{0,k\}}, \mathbf{A})$ are the masked slots and $c = (W_0, W_k)$ ($1 \le k < T$) the visible endpoints, for a fixed encoder $E_\theta$.
\begin{enumerate}
  \item \textbf{Deterministic MSE Mode Averaging:} If $P(X \mid c) = \sum_{m=1}^{M} \pi_m(c)\, P_m(X \mid c)$ is a mixture of trajectory families with weights $\pi_m(c) > 0$, $\sum_{m=1}^{M}\pi_m(c) = 1$, and means $\mu_m(c) = \mathbb{E}_{P_m}[X \mid c]$, the unique $L_2$-optimal point predictor is the mixture mean
  \begin{equation}
    \hat{X}_{\textnormal{MSE}}(c)
    = \arg\min_{\hat{X}} \mathbb{E}\bigl[\|X - \hat{X}\|_2^2 \mid c\bigr]
    = \sum_{m=1}^{M} \pi_m(c)\,\mu_m(c),
  \end{equation}
  which need not lie in the high-density support of any individual mode $P_m(\cdot \mid c)$ when modes are separated.
  \item \textbf{Conditional Rectified Flow Marginal Recovery:} Under the linear interpolant $X_\tau = \tau X + (1-\tau)\epsilon$ ($\tau \in [0,1]$, $\epsilon \sim \mathcal{N}(0, I)$ independent of $(X, c)$), the population minimizer of the conditional velocity loss in \cref{eq:total_loss} (for fixed $E_\theta$ and positive row weights $\lambda_W, \lambda_A > 0$) is
  \begin{equation}
    v^*(x, \tau \mid c)
    = \mathbb{E}\bigl[X - \epsilon \;\big|\; X_\tau = x,\, c\bigr].
  \end{equation}
  The marginal laws $p_\tau(\cdot \mid c)$ of $X_\tau$ (smooth densities on $\tau \in [0,1)$ with weak limit $P(\cdot \mid c)$ as $\tau \to 1^-$) satisfy the continuity equation $\partial_\tau p_\tau + \nabla_x \cdot (p_\tau v^*) = 0$ in the weak sense.
  Consequently, whenever the ODE $\frac{dx}{d\tau} = v^*(x, \tau \mid c)$ admits a unique flow map, integrating from $x_0 \sim \mathcal{N}(0, I)$ to $\tau = 1$ recovers the full multimodal conditional distribution $P(X \mid c)$.
\end{enumerate}
\end{proposition}

In words, when several trajectories reach the goal, MSE regression returns their average, whereas a model trained with the flow loss can sample each of them.

\begin{proof}
Part (1) follows from the orthogonal projection property of conditional expectation in $L_2$: $\mathbb{E}[\|X - \hat{X}\|_2^2 \mid c] = \mathbb{E}[\|X - \mathbb{E}[X \mid c]\|_2^2 \mid c] + \|\mathbb{E}[X \mid c] - \hat{X}\|_2^2$, minimized uniquely at $\hat{X} = \mathbb{E}[X \mid c] = \sum_m \pi_m(c)\mu_m(c)$.
For Part (2), applying the same $L_2$ optimality to the masked velocity target $X - \epsilon$ conditioned on $(X_\tau = x, c)$ yields $v^*(x, \tau \mid c) = \mathbb{E}[X - \epsilon \mid X_\tau = x, c]$.
Since $\frac{d}{d\tau} X_\tau = X - \epsilon$, differentiating $\mathbb{E}[\varphi(X_\tau) \mid c]$ for any smooth compactly supported test function $\varphi$ gives
\begin{equation*}
  \frac{d}{d\tau} \int \varphi(x)\, p_\tau(x \mid c)\, dx
  = \mathbb{E}\bigl[\nabla \varphi(X_\tau)^\top (X - \epsilon) \mid c\bigr]
  = \int \nabla \varphi(x)^\top v^*(x, \tau \mid c)\, p_\tau(x \mid c)\, dx,
\end{equation*}
which is the weak form of $\partial_\tau p_\tau + \nabla_x \cdot (p_\tau v^*) = 0$~\citep{liu2023rectified,lipman2023flow}.
Under uniqueness of the induced ODE flow, pushing $p_0 = \mathcal{N}(0, I)$ forward to $\tau = 1$ matches $p_1(\cdot \mid c) = P(X \mid c)$.
\end{proof}

\begin{remark}[Finite-Capacity Approximation]
In practice, the trained velocity field $v_\theta$ of the Transformer approximates $v^*$ over finite data, and $N$-step Euler integration discretizes the ODE flow.
Drawing distinct noise seeds $\epsilon^{(s)}$ nonetheless generates diverse candidate trajectories, not their collapsed average.
\end{remark}

\section{Matrix Structure of the Rotations and Geodesic Geometry}
\label{app:geodesic}
\appsupplement{\cref{sec:phase} (Lie-algebraic BCH path composition, unit condition number, and phase midpoints)}

We relate the rotations of \cref{sec:phase} to matrix exponentials on Lie groups, show that each action lies at a phase midpoint, and relate the SIGReg gauge to the geometry of the training interpolant.

\subsection{Block-Diagonal Orthogonal Matrices, Lie Algebra $\mathfrak{so}(2)^r$, and BCH Commutativity}

Identify each real coordinate pair $(x_{2j-1},x_{2j})$ for $1\le j\le r=d_h/2$ with a 2D real subspace.
The diagonal unitary $U(\theta) = \mathrm{diag}(e^{i\theta_1}, \dots, e^{i\theta_r}) \in U(1)^r$, the complex form of the rotation, is then isomorphic to the real block-diagonal special orthogonal matrix
\begin{equation}
  \label{eq:mat_exp}
  R(\theta) = \bigoplus_{j=1}^r R_2(\theta_j) = \exp\bigl(\Omega(\theta)\bigr) \in SO(2)^{d_h/2} \subset SO(d_h),
\end{equation}
where each $2\times 2$ block is the exact matrix exponential of a skew-symmetric generator ($\Omega^\top = -\Omega$) in the maximal abelian subalgebra (Cartan subalgebra) $\mathfrak{so}(2)^{d_h/2} \subset \mathfrak{so}(d_h)$:
\begin{equation}
  R_2(\theta_j) =
  \begin{pmatrix}
    \cos\theta_j & -\sin\theta_j \\
    \sin\theta_j & \cos\theta_j
  \end{pmatrix}
  = \exp\!\begin{pmatrix}
    0 & -\theta_j \\
    \theta_j & 0
  \end{pmatrix}.
\end{equation}

\begin{proposition}[Exact BCH Path Composition and Unit Condition Number]
\label{prop:bch}
Consider a sequence of action-induced generators $\{\Omega(\Delta\theta_s)\}_{s=i}^{j-1} \subset \mathfrak{so}(2)^r$.
Every pair of block-diagonal $2\times 2$ skew-symmetric matrices commutes ($[\Omega(\Delta\theta_s), \Omega(\Delta\theta_{s'})] = 0$).
The Baker--Campbell--Hausdorff (BCH) series, which writes a product of matrix exponentials as one exponential, therefore truncates at first order, yielding exact path composition:
\begin{equation}
  \label{eq:bch_comp}
  \prod_{s=i}^{j-1} R(\Delta\theta_s)
  = \prod_{s=i}^{j-1} \exp\bigl(\Omega(\Delta\theta_s)\bigr)
  = \exp\!\left(\sum_{s=i}^{j-1} \Omega(\Delta\theta_s)\right)
  = R\!\left(\sum_{s=i}^{j-1} \Delta\theta_s\right).
\end{equation}
Moreover, the composed rotation $P_{i \to j} = R\bigl(\sum_{s=i}^{j-1}\Delta\theta_s\bigr)$ has exact spectral condition number
\begin{equation*}
  \kappa(P_{i \to j}) = \frac{\sigma_{\max}(P_{i \to j})}{\sigma_{\min}(P_{i \to j})} = 1
\end{equation*}
for any horizon length $L = j - i$.
It can be evaluated across all $T$ slots with $O(T d_h)$ work per head via parallel prefix sum (\texttt{cumsum}) rather than $O(T d_h^3)$ work for prefix products of dense $d_h \times d_h$ matrices.
\end{proposition}

In words, action increments compose into one rotation by their sum, which does not stretch queries or keys along any direction, regardless of path length.

\begin{remark}[Attention blocks]
With one token per slot there are $2T$ tokens per head.
Grouping them by row partitions the logit matrix into four $T\times T$ blocks.
For a world--action pair, the two relative rotations are transposes of each other.
The two logits in \cref{eq:unitary_attn} need not coincide.
The condition number in \cref{prop:bch} concerns the rotation alone.
\end{remark}

\subsection{Phase Midpoints and Latent Interpolation}

The action phase places each action at a geodesic midpoint, and SIGReg alone does not imply optimal transport.

\begin{proposition}[Midpoint of the temporal base phases]
\label{prop:geodesic_midpoint}
Consider one head and an adjacent frame pair $(t, t+1)$ with $0\le t<T-1$.
Equip $SO(2)^r$ with the flat product metric in which angular velocity $b$ has speed $\|b\|_2$.
With $b_t=\omega+\Delta\theta_t$, the curve $\gamma_t(s)=R(\Phi^W_t+s b_t)$ for $0\le s\le1$ connects the rotations of the two world base phases and passes through $R(\Phi^A_t)$ at $s=1/2$.
It is the unique minimizing geodesic (globally shortest curve) when $|(b_t)_j|<\pi$ for every component $j$.
\end{proposition}

In words, the action sits halfway along the shortest turn between its two latent states, unless a coordinate pair makes a half turn or more.

\begin{proof}
By \cref{eq:cumphase}, $\Phi^W_{t+1}=\Phi^W_t+b_t$ and $\Phi^A_t=\Phi^W_t+b_t/2$.
On the flat torus (a product of circles), the straight lifted segment projects to a constant-speed geodesic~\citep{milnor1976curvatures}.
Its endpoint distance is $\min_{n\in\mathbb Z^r}\|b_t+2\pi n\|_2$, uniquely attained at $n=0$ under the stated condition.
A component of magnitude $\pi$ admits a tie when the other components lie on their shortest branches.
\end{proof}
In practice, learned increments can wrap, and layer-specific local phases can shift the action away from the base midpoint.

\begin{proposition}[Gaussian marginal distance and the training coupling]
\label{prop:w2_geodesic}
For a Gaussian marginal $\mathcal N(m,\Sigma)$ of the visual latents, the squared Wasserstein distance to the noise prior (the least mean squared displacement) is
\begin{equation}
 W_2^2\bigl(\mathcal N(0,I_D),\, \mathcal N(m,\Sigma)\bigr)
 = \|m\|_2^2 + \sum_{j=1}^D \bigl(\sqrt{\lambda_j(\Sigma)} - 1\bigr)^2,
\end{equation}
where $\lambda_j(\Sigma)$ are the covariance eigenvalues.
This vanishes exactly at $m=0$, $\Sigma=I_D$.
\end{proposition}

In words, the distance is zero only when the visual latents have zero mean and identity covariance, that is, when they fill the SIGReg gauge.

\begin{proof}
From a standard normal draw $Z$, the affine coupling $m+\Sigma^{1/2}Z$ attains the displayed cost.
In a covariance eigenbasis, Cauchy--Schwarz bounds each coupled coordinate covariance by $\sqrt{\lambda_j(\Sigma)}$, so no coupling has lower cost.
\end{proof}
The straight training interpolant in \cref{eq:interp} pairs independent noise and data.
Even for independent standard Gaussian endpoints, its covariance at time $\tau$ is $[\tau^2+(1-\tau)^2]I_D$, which reaches $I_D/2$ at the midpoint.
SIGReg thus aligns marginal scales without by itself implying optimal conditional transport.

\section{Test-Time Planning Algorithm}
\label{app:algorithm}
\appsupplement{\cref{sec:loops} (planning pseudocode, planning modes and settings, and visual walkthrough)}

\Cref{alg:buddhawm} formalizes the backprop-free planning loop of \cref{sec:loops}; we then detail the warm-start, refinement, and pyramid variants and their complete hyperparameter settings (\cref{tab:plan_modes,tab:hparams}).

The multi-environment zero-hint benchmark (\cref{tab:multi_env}) uses one mode throughout, \texttt{verify\_min}.
It fixes the goal at the final slot, generates $32$ candidates in $10$ Euler steps, and scores each with a $6$-step forward pass using \cref{eq:verify_score}.
It averages the four lowest-cost action sequences, executes the first five environment steps, and replans from the new observation.

\Cref{alg:buddhawm} gives one receding-horizon planning step of \textbf{SunyaWM} (\cref{sec:loops}) in the three stages of \cref{fig:framework}(c): \emph{Bridge}, \emph{Verify}, and \emph{Act}.
The encoder supplies the anchors, the frozen velocity field generates and verifies plans, and the \emph{Act} stage averages the selected actions.
We abbreviate $W_g \equiv W_{\textnormal{goal}}$ and $k_g \equiv k_{\textnormal{goal}}$, and every grid carries a leading batch axis over $S$ candidate plans.
\Cref{app:walkthrough} then illustrates each operation in its own figure.

\paragraph{Anchored Euler sampler.}
All uniform-time planning modes use one sampler, \textsc{Solve} (\texttt{ar\_pyramid} replaces its scalar schedule with the per-slot ramp of \cref{app:extensions}).
Let the mask $\mathcal{M}$ mark generated slots ($1$) and fixed slots ($0$), and let $\mathbf{X}_{\textnormal{anc}}$ hold the fixed values.
$\textsc{Solve}(\mathbf{X}_{\textnormal{init}}, \mathbf{X}_{\textnormal{anc}}, \mathcal{M}, \tau_0, N)$ starts from $\mathbf{X}^{(0)} = \mathcal{M} \odot \mathbf{X}_{\textnormal{init}} + (1 - \mathcal{M}) \odot \mathbf{X}_{\textnormal{anc}}$, takes $N$ Euler steps of size $\Delta\tau = (1 - \tau_0)/N$,
\begin{equation}
  \label{eq:anchored_euler}
  \mathbf{X}^{(i+1)} = \mathcal{M} \odot \Big(\mathbf{X}^{(i)} + \Delta\tau\, v_\theta\big(\mathbf{X}^{(i)}, \tau^{\textnormal{eff}}_i, \mathcal{M}\big)\Big) + (1 - \mathcal{M}) \odot \mathbf{X}_{\textnormal{anc}},
  \qquad
  \tau^{\textnormal{eff}}_i = \mathcal{M}\,(\tau_0 + i\,\Delta\tau) + (1 - \mathcal{M}),
\end{equation}
for $i = 0, \dots, N-1$, and returns $\mathbf{X}^{(N)}$.
Fixed slots thus stay exactly at their anchor values with $\tau^{\textnormal{eff}}{=}1$, as visible slots do during training (\cref{eq:interp}).
Setting $\tau_0{=}0$ generates from pure noise, and $\tau_0{>}0$ resumes from a partially re-noised guess.

\paragraph{Two conditioning patterns and one score.}
The planner calls \textsc{Solve} in only two ways, where $[\,\cdot\,]_{\mathbf{W}}$ keeps the world row:
\begin{align}
  \textsc{Bridge}(\mathbf{X}_{\textnormal{init}}, \tau_0, N) &= \textsc{Solve}\big(\mathbf{X}_{\textnormal{init}},\; \mathbf{X}_{\textnormal{bvp}},\; \mathcal{M}_{\textnormal{bvp}},\; \tau_0,\; N\big), \label{eq:bridge_op} \\
  \textsc{Forward}(\hat{\mathbf{A}}) &= \big[\textsc{Solve}\big((G, \mathbf{0}),\; (W_0, \hat{\mathbf{A}}),\; \mathcal{M}_{\textnormal{fwd}},\; 0,\; N_{\textnormal{fwd}}\big)\big]_{\mathbf{W}}. \label{eq:forward_op}
\end{align}
\textsc{Bridge} is the goal-bridging pattern: $\mathcal{M}_{\textnormal{bvp}}$ fixes $W_0$ at slot $0$ and $W_g$ at slot $k_g$ (stored in $\mathbf{X}_{\textnormal{bvp}}$) and generates every other world slot together with all $T$ action blocks.
\textsc{Forward} is the forward pattern: $\mathcal{M}_{\textnormal{fwd}}$ fixes $W_0$ and all $T$ action blocks $\hat{\mathbf{A}}$ and generates $W_{1:T-1}$, with the goal left free.
Its world noise $G \in \mathbb{R}^{T \times D}$ is a single fixed-seed Gaussian draw reused for every candidate and every planning step, so candidates are ranked under identical noise.
Each candidate $s$ receives the latent goal error $J^{(s)}$ of its forward rollout.
In zero-hint control (\texttt{verify\_min}) this is \cref{eq:verify_score}, and when the goal slot is known (\texttt{dynslot}) it is only the $k{=}k_g$ term.
Zero-hint control sets $k_g = T-1$, whereas \texttt{dynslot} sets $k_g = \max(1, \min(T-1, \lceil h_{\textnormal{rem}}/f_s \rceil))$, where $h_{\textnormal{rem}}$ is the goal offset minus the number of environment steps already executed.

\begin{algorithm}[!tb]
  \caption{\textbf{SunyaWM backprop-free planning step} (Bridge $\to$ Verify $\to$ Act), repeated after every executed action block. \textsc{Bridge} and \textsc{Forward} are defined in \cref{eq:bridge_op,eq:forward_op}, and the score $J$ in \cref{eq:verify_score}.}
  \label{alg:buddhawm}
  \renewcommand{\algorithmicrequire}{\textbf{Input:}}
  \renewcommand{\algorithmicensure}{\textbf{Output:}}
  \newcommand{\STAGE}[2]{\item[\textbf{#1}] \textit{#2}}
  \begin{algorithmic}[1]
    \REQUIRE observation $o_{\textnormal{cur}}$, goal image $o_{\textnormal{goal}}$, goal slot $k_g$, previous plan $\bar{\mathbf{X}}^{\textnormal{prev}} = (\bar{\mathbf{W}}^{\textnormal{prev}}, \bar{\mathbf{A}}^{\textnormal{prev}})$ or $\emptyset$, mode settings of \cref{tab:plan_modes}
    \ENSURE action block $\mathbf{a}_{\textnormal{exec}} \in \mathbb{R}^{f_s \times d_a}$ to execute, and the plan $\bar{\mathbf{X}}$ carried to the next step
    \STATE $W_0 \leftarrow E_\theta(o_{\textnormal{cur}})$,\quad $W_g \leftarrow E_\theta(o_{\textnormal{goal}})$ \COMMENT{encode the two anchors}
    \STAGE{Bridge:}{draw $S$ joint world--action plans between the pinned anchors $(W_0, W_g)$}
    \STATE Sample $\epsilon \sim \mathcal{N}(0, I)$ for all $S$ candidates
    \IF{warm start is enabled \textbf{and} $\bar{\mathbf{X}}^{\textnormal{prev}} \neq \emptyset$}
      \STATE $\mathbf{X}_{\textnormal{shift}} \leftarrow \big([\bar{W}^{\textnormal{prev}}_1, \dots, \bar{W}^{\textnormal{prev}}_{T-1}, W_g],\; [\bar{A}^{\textnormal{prev}}_1, \dots, \bar{A}^{\textnormal{prev}}_{T-1}, \mathbf{0}]\big)$ \COMMENT{drop the executed block, pad the tail}
      \STATE $(\hat{\mathbf{W}}, \hat{\mathbf{A}}) \leftarrow \textsc{Bridge}\big(\tau_{\textnormal{ws}}\, \mathbf{X}_{\textnormal{shift}} + (1 - \tau_{\textnormal{ws}})\, \epsilon,\; \tau_{\textnormal{ws}},\; N_{\textnormal{ws}}\big)$ \COMMENT{resume from partial noise}
    \ELSE
      \STATE $(\hat{\mathbf{W}}, \hat{\mathbf{A}}) \leftarrow \textsc{Bridge}(\epsilon,\; 0,\; N_{\textnormal{cold}})$ \COMMENT{start from pure noise}
    \ENDIF
    \STAGE{Verify:}{replay every action plan through the same $v_\theta$ and score its rollout against $W_g$}
    \STATE $\hat{\mathbf{W}}_{\textnormal{fwd}} \leftarrow \textsc{Forward}(\hat{\mathbf{A}})$;\quad compute $J^{(s)}$ for $s = 1, \dots, S$ \COMMENT{goal unpinned}
    \FOR[\texttt{ar\_refine} only]{$r = 1, \dots, R$}
      \STATE $\mathbf{X}_e \leftarrow$ the $S/2$ lowest-$J$ candidates of $(\hat{\mathbf{W}}_{\textnormal{fwd}}, \hat{\mathbf{A}})$, tiled back to $S$ candidates
      \STATE $(\hat{\mathbf{W}}, \hat{\mathbf{A}}) \leftarrow \textsc{Bridge}\big(\tau_{\textnormal{ref}}\, \mathbf{X}_e + (1 - \tau_{\textnormal{ref}})\, \epsilon_r,\; \tau_{\textnormal{ref}},\; N_{\textnormal{ref}}\big)$ with fresh $\epsilon_r \sim \mathcal{N}(0, I)$ \COMMENT{re-noise elites, bridge again}
      \STATE $\hat{\mathbf{W}}_{\textnormal{fwd}} \leftarrow \textsc{Forward}(\hat{\mathbf{A}})$;\quad recompute $J^{(s)}$ \COMMENT{re-verify}
    \ENDFOR
    \STAGE{Act:}{average the elites, execute one block, and keep the plan for the next step}
    \STATE $\bar{\mathbf{X}} = (\bar{\mathbf{W}}, \bar{\mathbf{A}}) \leftarrow$ mean of the $k_{\textnormal{el}}$ lowest-$J$ candidates of $(\hat{\mathbf{W}}_{\textnormal{fwd}}, \hat{\mathbf{A}})$
    \STATE $\mathbf{a}_{\textnormal{exec}} \leftarrow \sigma_A \odot \bar{A}_0 + \mu_A$, reshaped to $f_s \times d_a$;\quad execute its $f_s$ motor commands \COMMENT{first block; action stats in \cref{app:hparams}}
    \STATE $\bar{\mathbf{X}}^{\textnormal{prev}} \leftarrow \bar{\mathbf{X}}$ \COMMENT{seeds the next warm start}
  \end{algorithmic}
\end{algorithm}

\paragraph{Planning modes.}
\Cref{tab:plan_modes} lists the evaluated modes as settings of \cref{alg:buddhawm}.
A \emph{cold} start bridges from pure noise in $N_{\textnormal{cold}}$ steps.
A \emph{warm} start (\texttt{ar\_warmstart}) shifts the previous plan left by one block, pads the tail with $(W_g, \mathbf{0})$, re-noises it to $\tau_{\textnormal{ws}}$, and bridges in only $N_{\textnormal{ws}}$ steps.
\textsc{Bridge} overwrites slots $0$ and $k_g$ with the newly encoded anchors.
\texttt{ar\_refine} instead starts cold at every step and adds $R$ rounds that re-noise the better half of the verified candidates to $\tau_{\textnormal{ref}}$ and bridge them again.
Warm starts and refinement rounds are thus never combined in the reported runs.
\texttt{ar\_pyramid} starts cold and uses the pyramid schedule of \cref{app:extensions}.
\texttt{inpaint} skips Verify.
Its open-loop variant plans once, executes all $T-1$ bridging blocks, and then emits zero motor commands for the remaining budget.

\begin{table}[!htb]
  \caption{\textbf{Planning modes as settings of \cref{alg:buddhawm}} ($T{=}6$, $f_s{=}5$; or $T{=}11$ on $50/100$ tasks). Closed-loop modes replan after every executed block, and Verify always uses $N_{\textnormal{fwd}}{=}6$ steps and $k_{\textnormal{el}}{=}4$ elites. $^\dagger$The separate PushT ablation evaluator used for \cref{tab:extended_repr_ablation,tab:rope_matched_full} uses $\tau_{\textnormal{ref}}{=}0.55$.}
  \label{tab:plan_modes}
  \centering
  \small
  \setlength{\tabcolsep}{4pt}
  \resizebox{\textwidth}{!}{%
  \begin{tabular}{@{}llccl@{}}
    \toprule
    Mode & Bridge initialization & $S$ & Rounds $R$ & Plans averaged in Act \\
    \midrule
    \texttt{inpaint} & cold, $N_{\textnormal{cold}}{=}10$ & $1$ or $8$ & --- & all $S$ (no Verify) \\
    \texttt{verify} / \texttt{verify\_min} & cold, $N_{\textnormal{cold}}{=}10$ & $32$ & $0$ & top $k_{\textnormal{el}}$ \\
    \texttt{ar\_warmstart} & warm, $\tau_{\textnormal{ws}}{=}0.45$, $N_{\textnormal{ws}}{=}5$ (cold at the first step) & $32$ & $0$ & top $k_{\textnormal{el}}$ \\
    \texttt{ar\_refine} & cold, $N_{\textnormal{cold}}{=}10$ & $32$ & $2$ ($\tau_{\textnormal{ref}}{=}0.50^\dagger$, $N_{\textnormal{ref}}{=}5$) & top $k_{\textnormal{el}}$ \\
    \texttt{ar\_pyramid} & cold, $12$-step pyramid schedule (\cref{app:extensions}) & $32$ & $0$ & top $k_{\textnormal{el}}$ \\
    \bottomrule
  \end{tabular}%
  }
\end{table}
\FloatBarrier

\subsection{Planning Walkthrough}
\label{app:walkthrough}

\begin{figure}[!htb]
  \centering
  \includegraphics[width=0.95\textwidth]{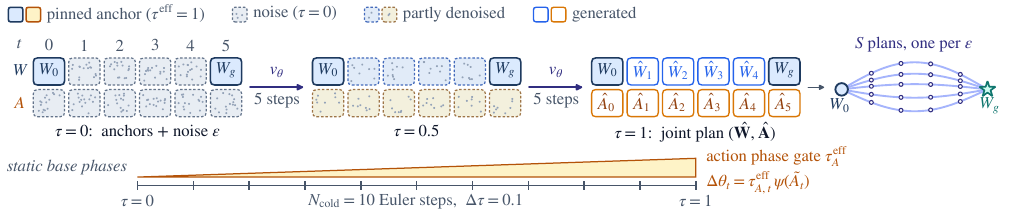}
  \caption{\textbf{Bridge.} With the start and goal fixed, ten Euler steps generate the missing latent states and actions. Different noise draws give different plans for the same endpoints.}
  \label{fig:plan_bridge}
\end{figure}

\begin{figure}[!htb]
  \centering
  \includegraphics[width=0.95\textwidth]{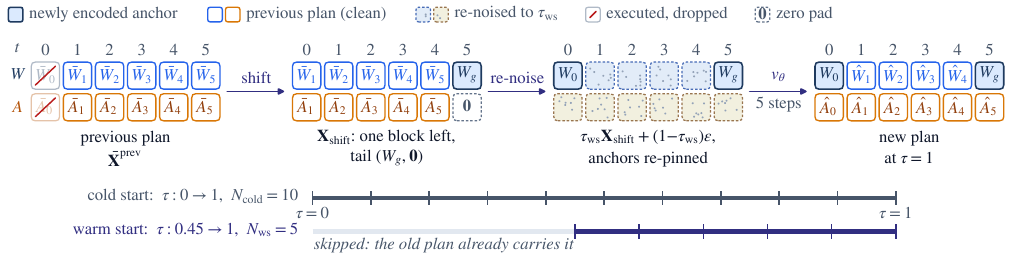}
  \caption{\textbf{Warm start.} The previous plan is shifted by one action block, padded at the tail, and mixed with fresh noise at flow time $0.45$. Five Euler steps complete the trajectory from the new observation.}
  \label{fig:plan_warmstart}
  \par\vspace{4mm}
  \includegraphics[width=0.95\textwidth]{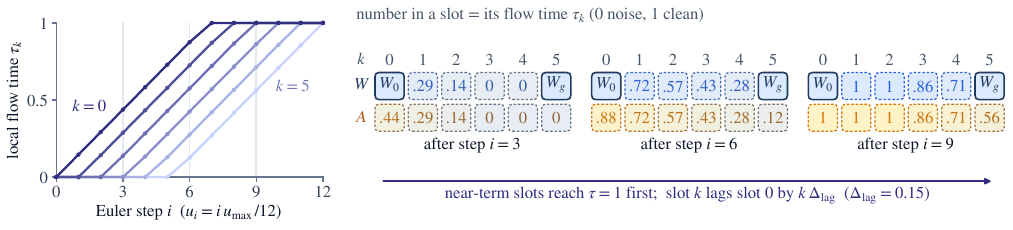}
  \caption{\textbf{Pyramid schedule.} The diagram gives the local flow time of each slot during the twelve integration steps. Early action blocks become clean first. Both world anchors remain visible throughout.}
  \label{fig:plan_pyramid}
  \par\vspace{4mm}
  \includegraphics[width=0.95\textwidth]{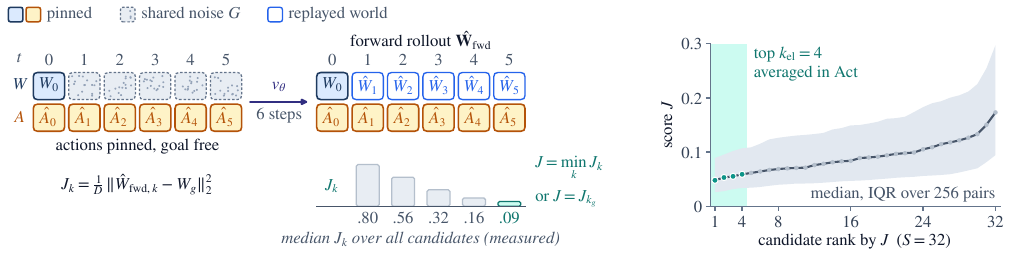}
  \caption{\textbf{Self-verification.} The forward pass receives the start and proposed actions. The center panel shows the median predicted goal error by slot. The right panel ranks candidate plans and marks the four retained for execution.}
  \label{fig:plan_verify}
\end{figure}

\begin{figure}[!htb]
  \centering
  \includegraphics[width=0.95\textwidth]{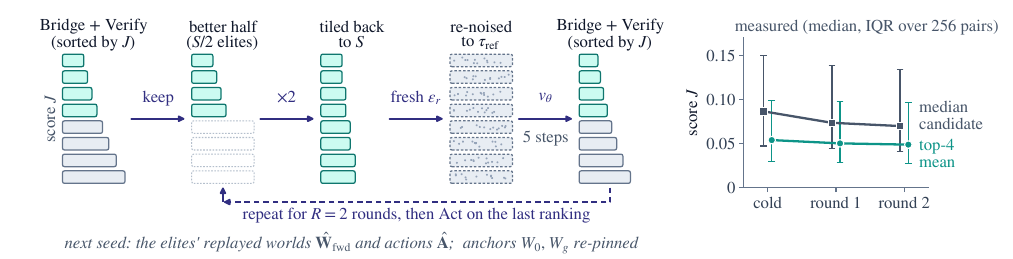}
  \caption{\textbf{Elite refinement.} Each round duplicates the better half of the candidates, adds fresh noise to their replayed latent states and proposed actions, and repeats bridging and verification. The right panel reports how this changes the model score across the offline pairs.}
  \label{fig:plan_refine}
  \par\vspace{4mm}
  \includegraphics[width=0.95\textwidth]{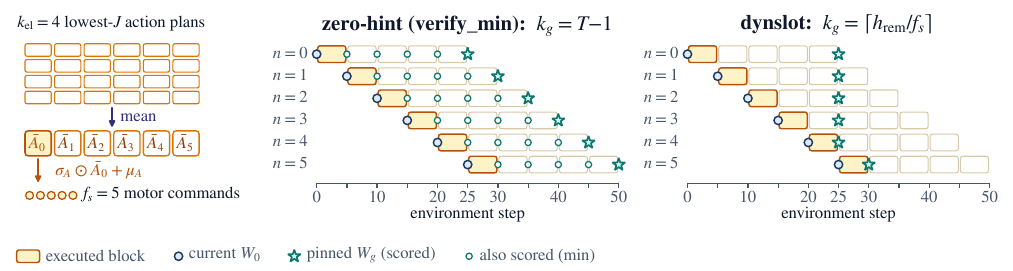}
  \caption{\textbf{Execution.} The planner averages the selected action sequences and executes their first block. Successive replans either keep the goal in the final slot or use the remaining offset to select its slot.}
  \label{fig:plan_act}
\end{figure}

The six panels below (\cref{fig:plan_bridge,fig:plan_warmstart,fig:plan_pyramid,fig:plan_verify,fig:plan_refine,fig:plan_act}) illustrate the operations in \cref{alg:buddhawm}.
A planning mode selects a subset of these operations (\cref{tab:plan_modes}).
Measurements use the PushT checkpoint on 256 validation start--goal pairs separated by 25 environment steps, with 32 candidates per pair and a fixed final goal slot.
The measured quantity is the model's predicted distance to the goal.
These offline traces do not measure environment success.

A cold bridge updates $(T-2)D+TD_A=828$ unknown coordinates per PushT candidate.
Direct inpainting returns the mean of the sampled action plans after ten batched velocity evaluations.
Self-verification adds six forward evaluations, using common world noise across candidates.
For two refinement rounds, the total is $10+6+2(5+6)=38$ evaluations.
At execution, the first action block expands to five motor commands.
A warm start uses the newly observed frame in place of the latent state predicted for that block.
\Cref{app:extensions} specifies the staggered (pyramid) integration schedule.

\FloatBarrier

\section{Diffusion-Forcing Pyramid Schedule}
\label{app:extensions}
\appsupplement{\cref{sec:loops} (staggered pyramid sampling used by \texttt{ar\_pyramid})}

\paragraph{Diffusion-Forcing AR Pyramid Sampling (\texttt{ar\_pyramid}).}
The pyramid schedule denoises near-term latent states and actions ahead of distant slots, while preserving full bidirectional conditioning.
This autoregressive (AR) schedule was introduced for variants trained with sorted per-token flow times (nonzero Diffusion Forcing probability, abbreviated \texttt{df} in \cref{tab:ablations}).
The primary checkpoints are trained with one flow time per sample, and we apply the same schedule to them at inference time (\cref{tab:main_pusht}).
Given lag $\Delta_{\textnormal{lag}} = 0.15$ and global progress $u \in [0, 1 + (T - 1)\Delta_{\textnormal{lag}}]$ discretized into $N_{\textnormal{ode}} = 12$ steps, slot $k \in \{0, \dots, T-1\}$ evolves along local flow time
\begin{equation}
  \tau_k(u) = \operatorname{clip}\bigl(u - k \cdot \Delta_{\textnormal{lag}},\; 0,\; 1\bigr),
\end{equation}
with Euler step size $\tau_k(u_{i+1})-\tau_k(u_i)$ for masked slot $k$.
Each slot thus starts $\Delta_{\textnormal{lag}}$ after the preceding slot.

\section{Architecture, Training Hyperparameters, and Episode Splits}
\label{app:hparams}
\appsupplement{\cref{sec:method,sec:experiments} (hardware/software implementation, architecture dimensions, action standardization, training hyperparameters, and leakage-free episode splits)}

To make the results reproducible, this section details the implementation, the per-benchmark schedules and seeds, the leakage-free PushT split, and the hyperparameters (\cref{tab:hparams}).

\paragraph{Implementation.}
All experiments use Python~3.11.13 and PyTorch~2.15.0 with CUDA~13.2 and cuDNN~9.26.0.
They run on a workstation with $2{\times}$ NVIDIA L40S GPUs ($46{,}068$\,MiB each), an Intel Xeon Gold 6426Y CPU ($64$ threads), and $512$\,GB RAM.
Wall-clock timings in \cref{tab:multi_env} are all measured on a single isolated L40S GPU.

\cref{tab:hparams} gives the settings for the primary PushT run, where each optimization step processes $256\times 6$ input frames across two devices.
Across benchmarks, we train for $40\text{k}$ steps at global batch size $256$ on PushT, Cube, Reacher, and Puzzle~$3{\times}3$.
We train for $20\text{k}$ steps at batch size $256$ on TwoRoom, and for $25\text{k}$ steps at batch size $128$ with $T{=}11$ on DrawerCleanup.
The primary multi-environment and out-of-distribution evaluations average over the official evaluation seeds $42, 0, 1$ ($50$ episodes per seed, $150$ total); all reported $\pm$ spreads across the paper are $3$-seed population standard deviations.
Single-seed diagnostics and qualitative rollouts use seed $42$.

\paragraph{Standard PushT episode split.}
The PushT splits are leakage-free.
For the standard goal offset, we reproduce the exact episode IDs selected by the official LeWM evaluation protocol at a $25$-step goal offset for each of the five split-construction seeds ($42, 0, 1, 43, 44$, totaling $246$ distinct episodes).
We exclude all of them, along with $254$ additional validation episodes, from the primary training split, so $18{,}185$ of $18{,}685$ episodes remain for training.
The action standardization statistics $(\mu_A, \sigma_A)$ are computed on the training episodes only.
Before evaluation or checkpoint saving, the BatchNorm running statistics of the EMA projector are recalibrated with exact cumulative moving averages over $15$ training batches.

\begin{table}[!htb]
  \caption{\textbf{Primary architecture and training hyperparameters for SunyaWM on PushT.}}
  \label{tab:hparams}
  \centering
  \small
  \begin{tabular}{ll}
    \toprule
    \textbf{Component / Hyperparameter} & \textbf{Value} \\
    \midrule
    Vision Encoder & ViT-Tiny (scratch, patch 14, $224^2$) \\
    Projector MLP & $192 \to 2048$ (BN+GELU) $\to 192$ \\
    Temporal Horizon / Frameskip & $T=6$, $f_s=5$ ($25$ env steps) \\
    Action Block Dim & $f_s \cdot d_a = 10$ \\
    Joint DiT Depth / Width / Heads & $6$ layers, $d=384$, $6$ heads \\
    DiT MLP Dim / Dropout & $1536$ / $0.05$ \\
    SIGReg Knots / Projections & $N_q=17$, $P=1024$ \\
    Training mask probabilities & Goal $30\%$, Fwd $25\%$, Inv $15\%$, Holes $30\%$ \\
    RoPE Base Frequency & $100.0$ (zero-init $\psi, \phi_\ell$) \\
    \midrule
    Global Batch Size & $256$ ($128 \times 2$ GPUs) \\
    Optimizer & AdamW ($\text{wd}=10^{-3}$) \\
    Learning Rate Schedule & $1.4\times 10^{-4} \to 10^{-5}$ (cosine, $1\text{k}$ warmup) \\
    Precision / Grad Clip & \texttt{bf16} / $1.0$ \\
    EMA Decay & $0.995$ (+ BN calibration) \\
    Loss Weights ($\lambda_W, \lambda_A, \lambda_{\textnormal{reg}}$) & $1.0,\; 1.0,\; 0.045$ \\
    Flow Boundary Mass $p(\tau=0)$ & $0.15$ \\
    Goal Clamping Ratio & $50\%$ of Goal mode \\
    Training input frames & $61.44\text{M}$ ($40\text{k}$ steps) \\
    \bottomrule
  \end{tabular}
\end{table}
\FloatBarrier

\section{Extended Results: Masking Robustness, Same-Weights Inference, and Per-Benchmark Breakdowns}
\label{app:extended_results}
\appsupplement{\cref{sec:multi_env,sec:ood,sec:ablations} (full benchmark tables, masking robustness, same-weights planner comparisons, goal-offset sweeps beyond the training horizon, and extended environments)}

\Cref{tab:multi_env} reports the complete seven-setting numbers behind \cref{fig:multi_env} (Q1), alongside the extended variants in \cref{tab:matched_suite_full}; we then present multi-pattern masking reconstruction and fixed-checkpoint planner comparisons on PushT (Q3), followed by the per-benchmark, per-mode, and extended-horizon breakdowns behind \cref{fig:exp_ablation_ood}(a,b) (Q1, Q2).

\begin{table*}[!htb]
  \caption{\textbf{Multi-environment control accuracy and wall-clock runtime.} Success (\%, 3-seed mean $\pm$ population SD; \cref{app:hparams}) and wall-clock seconds per 50 episodes on an isolated L40S GPU (in parentheses). Bold marks the highest zero-hint mean per row (and the best mean in each hint regime in the bottom rows). \textbf{6-Env Mean} averages one canonical setting per environment ($100$-step TwoRoom); \textbf{7-Setting Mean} includes both TwoRoom horizons. LeWM and Fu's LeWAM (retrained w/o \texttt{h\_norm} at fixed $K{=}5$ for zero hint, w/ \texttt{h\_norm} for the oracle hint) match SunyaWM's datasets, leakage-free splits, and encoder frame budgets (additional variants in \cref{tab:matched_suite_full}). DINOv2 UWM~\citep{zhu2025uwm} and Diffuser~\citep{janner2022diffuser} use all $256$ frozen DINOv2-S patches; Hegde's LeWAM~\citep{hegde2026lewam} uses noise-space steering. On DrawerCleanup, SunyaWM uses a five-token visual latent (single-token variant: $46.7\%$ zero-hint / $50.7\%$ oracle-hint).}
  \label{tab:multi_env}
  \centering
  \small
  \setlength{\tabcolsep}{2.6pt}
  \resizebox{\textwidth}{!}{%
  \begin{tabular}{@{}lccccccccc@{}}
    \toprule
    & \multicolumn{7}{c}{\textbf{Zero-Hint (\xmark, No Countdown)}} & \multicolumn{2}{c}{\textbf{Oracle-Hint (\cmark)}} \\
    \cmidrule(lr){2-8} \cmidrule(lr){9-10}
    \hd{Benchmark\\(offset/budget)} & \hd{LeWM\\(CEM)} & \hd{Fu's LeWAM\\(Pol., w/o $h$)} & \hd{Fu's LeWAM\\(Plan, w/o $h$)} & \hd{Hegde's LeWAM\\(Steer)} & \hd{DINOv2 UWM\\(256p, Marg.)} & \hd{DINOv2 Diffuser\\(256p)} & \hd{\textbf{SunyaWM}\\\textbf{(\texttt{verify\_min})}} & \hd{Fu's LeWAM\\(Plan, w/ $h$)} & \hd{\textbf{SunyaWM}\\\textbf{(\texttt{verify})}} \\
    \midrule
    PushT (25/50) & $79.3 \pm 7.4$ (25.8s) & $77.3 \pm 6.2$ (6.8s) & $78.7 \pm 6.8$ (23.0s) & $59.3 \pm 6.8$ (15.5s) & $81.3 \pm 5.7$ (5.9s) & $88.7 \pm 0.9$ (6.2s) & $\mathbf{95.3 \pm 2.5}$ (5.9s) & $83.3 \pm 6.8$ (13.6s) & $96.0 \pm 1.6$ (5.7s) \\
    TwoRoom-LeWM (25/50) & $84.0 \pm 4.3$ (24.9s) & $94.7 \pm 0.9$ (4.8s) & $\mathbf{100.0 \pm 0.0}$ (11.4s) & $94.0 \pm 3.3$ (12.8s) & $98.0 \pm 0.0$ (6.0s) & $\mathbf{100.0 \pm 0.0}$ (3.6s) & $\mathbf{100.0 \pm 0.0}$ (3.2s) & $99.3 \pm 0.9$ (9.0s) & $100.0 \pm 0.0$ (2.9s) \\
    TwoRoom (100/150) & $8.0 \pm 1.6$ (117.8s) & $96.7 \pm 4.7$ (13.6s) & $\mathbf{98.7 \pm 1.9}$ (37.6s) & $93.3 \pm 2.5$ (36.1s) & $85.3 \pm 6.8$ (22.7s) & $93.3 \pm 2.5$ (11.3s) & $98.0 \pm 2.8$ (12.6s) & $98.7 \pm 0.9$ (87.1s) & $94.7 \pm 2.5$ (12.3s) \\
    Cube (25/50) & $40.7 \pm 4.7$ (58.8s) & $52.7 \pm 1.9$ (28.4s) & $54.7 \pm 2.5$ (45.2s) & $62.7 \pm 4.7$ (47.1s) & $98.0 \pm 1.6$ (27.0s) & $99.3 \pm 0.9$ (27.8s) & $\mathbf{100.0 \pm 0.0}$ (30.3s) & $81.3 \pm 6.2$ (35.8s) & $100.0 \pm 0.0$ (32.3s) \\
    Puzzle $3{\times}3$ (25/50) & $16.0 \pm 1.6$ (42.3s) & $39.3 \pm 7.4$ (13.6s) & $46.0 \pm 4.3$ (29.4s) & $64.7 \pm 5.0$ (22.4s) & $70.7 \pm 7.7$ (9.6s) & $80.7 \pm 7.4$ (14.6s) & $\mathbf{96.0 \pm 4.3}$ (8.3s) & $52.7 \pm 5.0$ (18.0s) & $96.0 \pm 4.3$ (8.2s) \\
    Reacher (25/50) & $76.7 \pm 0.9$ (35.1s) & $24.7 \pm 6.2$ (13.4s) & $24.0 \pm 6.5$ (30.1s) & $97.3 \pm 2.5$ (16.1s) & $64.0 \pm 4.9$ (6.9s) & $83.3 \pm 6.6$ (8.7s) & $\mathbf{99.3 \pm 0.9}$ (7.7s) & $98.0 \pm 1.6$ (14.4s) & $99.3 \pm 0.9$ (5.6s) \\
    DrawerCleanup (50/100) & $6.7 \pm 3.4$ (417.6s) & $\mathbf{58.7 \pm 0.9}$ (341.7s) & $35.3 \pm 5.2$ (389.1s) & $14.7 \pm 3.4$ (419.3s) & $41.3 \pm 1.9$ (304.9s) & $50.7 \pm 5.0$ (284.5s) & $47.3 \pm 0.9$ (313.9s) & $56.7 \pm 4.7$ (369.3s) & $61.3 \pm 6.6$ (305.6s) \\
    \midrule
    \textbf{6-Env Mean} & $37.9\%$ (116.2s) & $58.2\%$ (69.6s) & $56.2\%$ (92.4s) & $65.3\%$ (92.8s) & $73.4\%$ (62.8s) & $82.7\%$ (58.9s) & $\mathbf{89.3\%}$ (63.1s) & $78.5\%$ (89.7s) & $\mathbf{91.2\%}$ (61.6s) \\
    \textbf{7-Setting Mean} & $44.5\%$ (103.2s) & $63.4\%$ (60.3s) & $62.5\%$ (80.8s) & $69.4\%$ (81.3s) & $76.9\%$ (54.7s) & $85.1\%$ (51.0s) & $\mathbf{90.8\%}$ (54.6s) & $81.4\%$ (78.2s) & $\mathbf{92.5\%}$ (53.2s) \\
    \bottomrule
  \end{tabular}%
  }
\end{table*}

\paragraph{Multi-Pattern Masking Robustness.}
One checkpoint completes the shared grid under many masks.
\cref{tab:masking_robustness} evaluates the $40\text{k}$-step single-token checkpoint trained without Mutual Phase-Coupled Attention (the no-phase row of \cref{tab:ablations}) with a 10-step ODE under 8 masking patterns.
These include patterns that forward world models rarely use, such as \emph{Backwards} reconstruction of latent states and \emph{Checkerboard} completion.

\begin{table}[!htb]
  \caption{\textbf{Single-model 10-step ODE reconstruction across 8 masking patterns} on held-out PushT validation trajectories.}
  \label{tab:masking_robustness}
  \centering
  \small
  \begin{tabular}{lcc}
    \toprule
    Masking Pattern & World Latent MSE ($\downarrow$) & Action MAE ($\downarrow$) \\
    \midrule
    1-Hole World ($W_3$ masked) & 0.0136 & --- \\
    2-Hole World ($W_2, W_4$ masked) & 0.0137 & --- \\
    4 Interior World Holes ($W_1\dots W_4$ masked) & 0.0235 & --- \\
    5-Hole Forward ($W_1\dots W_5$ masked) & 0.0701 & --- \\
    Backwards ($W_0\dots W_3$ from $W_4, W_5$) & 0.1082 & --- \\
    Inverse Dynamics (All $\mathbf{A}$ from all $\mathbf{W}$) & --- & 0.0541 \\
    Checkerboard ($W_{1,3,5} + A_{0,2,4}$ masked) & 0.0219 & 0.0556 \\
    Goal-Inpainting ($W_0, W_5 \to$ rest) & 0.0626 & 0.0929 \\
    \bottomrule
  \end{tabular}
\end{table}

\paragraph{Same-Weights Inference Comparison.}
With weights fixed, the inference planner drives control performance (Q3).
\cref{tab:same_weights} evaluates the \emph{exact same frozen weights} of that no-phase checkpoint (50 held-out PushT trials) under eight selected inference settings.
Forward search with CEM, which uses the model only as a forward simulator, yields only $16\%$--$52\%$.
Joint completion (\texttt{inpaint}) attains $78\%$--$92\%$, and adding self-verification (\texttt{verify}) reaches $98.0\%$ in $5.12\text{s}$.

\begin{table}[!htb]
  \caption{\textbf{Same-weights inference comparison on PushT} (50 held-out trials, identical no-phase checkpoint).}
  \label{tab:same_weights}
  \centering
  \small
  \begin{tabular}{lcccc}
    \toprule
    Inference Mode (Same Frozen Weights) & Replan / Horizon & Samples $S$ & Success (\%) & Time (s) \\
    \midrule
    Forward CEM, replan 5 & every 5 steps & 300 ($\times 20$ iters) & 16.0 & 108.71 \\
    Forward CEM, replan 25 & every 25 steps & 300 ($\times 20$ iters) & 52.0 & 24.18 \\
    Gradient noise steering & every 5 steps & 16 ($\times 10$ iters) & 58.0 & 13.20 \\
    Inpaint, 1 sample (open-loop) & 1-shot & 1 & 78.0 & 5.03 \\
    Inpaint, mean of 8 (open-loop) & 1-shot & 8 & 88.0 & \textbf{4.17} \\
    Inpaint, closed-loop (dynamic slot) & every 5 steps & 8 & 92.0 & 5.35 \\
    Verify, zero-hint (\texttt{verify\_min}) & every 5 steps & 32 ($k_{\textnormal{el}}{=}4$) & 96.0 & 5.53 \\
    Verify, dynamic slot (\texttt{verify}) & every 5 steps & 32 ($k_{\textnormal{el}}{=}4$) & \textbf{98.0} & 5.12 \\
    \bottomrule
  \end{tabular}
\end{table}
\FloatBarrier

\paragraph{Detailed PushT benchmark and planning modes across environments.}
\Cref{tab:main_pusht} gives the full PushT baseline comparison for Q1, including GCBC (goal-conditioned behavioral cloning) and GC-IDM (goal-conditioned inverse dynamics model).
The PushT rows here use the official checkpoints for LeWM and Fu's LeWAM and the original mode sweeps, so their timings and success rates differ from those in the matched-budget, isolated-GPU evaluation of \cref{tab:multi_env}.
\Cref{tab:multi_env_modes} evaluates each mode on the same checkpoint within each task.
\texttt{inpaint} is joint completion without self-verification, which \texttt{verify\_min} adds with zero hint and \texttt{verify} with an oracle hint.
\texttt{ar\_warmstart}, \texttt{ar\_refine}, and \texttt{ar\_pyramid} are the warm-start, refinement, and pyramid variants of verified planning.

\begin{table}[!htb]
  \caption{\textbf{PushT benchmark comparison} (goal offset $25$, budget $50$, mean $\pm$ std success). \textbf{Hint} denotes the remaining-horizon hint, the ground-truth number of remaining steps (\xmark{} zero hint, \cmark{} \texttt{h\_norm} or \texttt{dynslot}). GCBC and GC-IDM are single-seed evaluations (50 trials). Time is wall-clock seconds per $50$ episodes. Rows for Fu's LeWAM evaluate the official checkpoint, not the matched-budget retraining of \cref{tab:multi_env}.}
  \label{tab:main_pusht}
  \centering
  \footnotesize
  \setlength{\tabcolsep}{4pt}
  \begin{tabular}{@{}lccc@{}}
    \toprule
    Method / Mode & Hint & Success (\%) & Time (s) \\
    \midrule
    GCBC (DINOv2-S) & \xmark & $50.0$ & 8.22 \\
    GC-IDM (LeWM enc.) & \xmark & $88.0$ & 8.10 \\
    Official LeWM (CEM) & \xmark & $88.7 \pm 3.4$ & 27.08 \\
    Fu's LeWAM (Policy, zero-hint) & \xmark & $58.0 \pm 7.5$ & 8.13 \\
    Fu's LeWAM (Plan, BPTT, zero-hint) & \xmark & $82.0 \pm 1.6$ & 46.55 \\
    Fu's LeWAM (Policy, oracle hint) & \cmark & $84.7 \pm 5.0$ & \textbf{5.05} \\
    Fu's LeWAM (Plan, BPTT, oracle hint) & \cmark & $\mathbf{98.7 \pm 0.9}$ & 11.97 \\
    \midrule
    \multicolumn{4}{l}{\emph{SunyaWM (Single Model, Backprop-Free)}} \\
    \quad \texttt{ar\_warmstart} ($\tau_{\textnormal{ws}}{=}0.45$) & \xmark & $95.3 \pm 0.9$ & 28.01 \\
    \quad \texttt{ar\_pyramid} & \xmark & $\mathbf{96.0 \pm 0.0}$ & 9.88 \\
    \quad \texttt{verify\_min} ($S{=}32$) & \xmark & $\mathbf{96.0 \pm 1.6}$ & 30.45 \\
    \quad \texttt{inpaint} (\texttt{dynslot}, $S{=}8$) & \cmark & $92.7 \pm 3.8$ & 6.20 \\
    \quad \texttt{verify} (\texttt{dynslot}, $S{=}32$) & \cmark & $95.3 \pm 1.9$ & 24.68 \\
    \bottomrule
  \end{tabular}
\end{table}

\begin{table*}[!htb]
  \centering
  \caption{\textbf{SunyaWM planning-mode sweep across all seven settings,} evaluated under an earlier unisolated, serial-rendering harness rather than the isolated-L40S vectorized harness of \cref{tab:multi_env} (wall-clock times are therefore not directly comparable across modes or to \cref{tab:multi_env}). Entries give mean success $\pm$ population SD (\%) across three evaluation seeds and wall-clock seconds per 50 episodes in parentheses. \cmark{} indicates a goal slot set using the remaining-horizon hint. All modes replan every five steps. The Drawer column evaluates the single-token checkpoint (matching the single-token note in the caption of \cref{tab:multi_env}, whose main row reports the five-token variant). Dashes mark modes not evaluated on Reacher.}
  \label{tab:multi_env_modes}
  \small
  \resizebox{\textwidth}{!}{%
  \begin{tabular}{@{}lcccccccc@{}}
    \toprule
    Mode & Hint & PushT (25/50) & TwoRoom (25/50) & TwoRoom (100/150) & Cube (25/50) & Puzzle $3{\times}3$ (25/50) & Reacher (25/50) & Drawer (50/100) \\
    \midrule
    \texttt{verify\_min} & \xmark & $96.0 \pm 1.6$ (30.5s) & $100.0 \pm 0.0$ (5.6s) & $98.0 \pm 2.8$ (32.1s) & $99.3 \pm 0.9$ (255.9s) & $94.0 \pm 5.7$ (548.2s) & $99.3 \pm 0.9$ (7.7s) & $46.7 \pm 6.6$ (360.7s) \\
    \texttt{ar\_warmstart} & \xmark & $95.3 \pm 0.9$ (28.0s) & $100.0 \pm 0.0$ (4.8s) & $72.0 \pm 9.9$ (27.9s) & $100.0 \pm 0.0$ (260.7s) & $94.0 \pm 2.8$ (551.3s) & --- & $49.3 \pm 11.8$ (454.0s) \\
    \texttt{ar\_refine} & \xmark & $96.0 \pm 0.0$ (16.9s) & $100.0 \pm 0.0$ (7.5s) & $97.3 \pm 3.8$ (31.0s) & $99.3 \pm 0.9$ (267.6s) & $95.3 \pm 4.1$ (569.9s) & --- & $36.0 \pm 4.3$ (419.0s) \\
    \texttt{ar\_pyramid} & \xmark & $96.0 \pm 0.0$ (9.9s) & $100.0 \pm 0.0$ (7.0s) & $95.3 \pm 5.2$ (22.2s) & $99.3 \pm 0.9$ (265.6s) & $94.0 \pm 4.3$ (543.1s) & --- & $39.3 \pm 1.9$ (358.8s) \\
    \midrule
    \texttt{inpaint} & \cmark & $92.7 \pm 3.8$ (6.2s) & $100.0 \pm 0.0$ (6.0s) & $92.0 \pm 1.6$ (24.3s) & $100.0 \pm 0.0$ (254.3s) & $88.0 \pm 2.8$ (612.3s) & --- & $51.3 \pm 5.7$ (401.4s) \\
    \texttt{verify} & \cmark & $95.3 \pm 1.9$ (24.7s) & $100.0 \pm 0.0$ (7.1s) & $94.7 \pm 2.5$ (29.1s) & $100.0 \pm 0.0$ (250.9s) & $94.0 \pm 3.3$ (570.4s) & $99.3 \pm 0.9$ (5.6s) & $50.7 \pm 8.2$ (361.5s) \\
    \texttt{ar\_pyramid} & \cmark & $96.0 \pm 1.6$ (10.7s) & $100.0 \pm 0.0$ (5.9s) & $91.3 \pm 4.1$ (27.7s) & $100.0 \pm 0.0$ (264.9s) & $93.3 \pm 4.1$ (572.9s) & --- & $54.0 \pm 2.8$ (372.3s) \\
    \bottomrule
  \end{tabular}}
\end{table*}
\FloatBarrier

\paragraph{Matched-Setting Baseline Suite (18 From-Scratch Models).}
Under matched data and compute budgets, zero-hint SunyaWM reaches a $90.8\%$ seven-setting mean in $54.6\text{s}$ per $50$ episodes, outperforming every from-scratch variant of LeWM and Fu's LeWAM by $+9.4$ to $+46.3$ pp (Q1).
To ensure a strictly fair comparison in \cref{tab:multi_env}, we retrain all $18$ baseline checkpoints from scratch across the six environments, covering LeWM, Fu's LeWAM trained without \texttt{h\_norm}, and Fu's LeWAM trained with \texttt{h\_norm}.
Every model uses the exact same HDF5 datasets, leakage-free episode splits excluding all evaluation seeds ($42, 0, 1, 43, 44$), train-only action normalization statistics, and matched encoder frame-pass budgets: $61.44\text{M}$ frames on PushT, Cube, Puzzle~$3{\times}3$, and Reacher; $30.72\text{M}$ frames on TwoRoom; and $35.20\text{M}$ frames on DrawerCleanup.

\Cref{tab:matched_suite_full} reports three additional baseline variants omitted from \cref{tab:multi_env} for space: evaluating the \texttt{w/\ h\_norm} checkpoints without a horizon hint at test time (which creates a train--test hint mismatch), running Fu's LeWAM policy with the oracle hint, and scaling the BPTT planning horizon with the goal offset ($K = \text{offset}/f_s$) rather than fixing $K{=}5$.
Retraining Fu's LeWAM without \texttt{h\_norm} substantially helps its zero-hint performance, lifting the seven-setting mean by $+17.6$ pp for the policy from $45.8\%$ to $63.4\%$ and by $+8.5$ pp for BPTT planning from $54.0\%$ to $62.5\%$.
Even after removing the hint mismatch, however, a wide margin remains in favor of SunyaWM.

\begin{table*}[!htb]
  \centering
  \caption{\textbf{Additional matched-setting variants of Fu's LeWAM} trained from scratch under SunyaWM's exact leakage-free splits and encoder frame budgets (3-seed mean $\pm$ population SD \%, isolated L40S wall-clock seconds per 50 episodes in parentheses; bold marks the highest mean per row). Complementing \cref{tab:multi_env}, this table reports zero-hint evaluation of \texttt{w/\ h\_norm} checkpoints (\texttt{ZH}), the oracle-hint policy (\texttt{Oracle Pol}), and offset-scaled horizon planning ($K{=}\text{offset}/f_s$).}
  \label{tab:matched_suite_full}
  \small
  \setlength{\tabcolsep}{3.2pt}
  \resizebox{\textwidth}{!}{%
  \begin{tabular}{@{}lccccc@{}}
    \toprule
    Benchmark (offset/budget, frames) & \hd{Fu's LeWAM w/ $h$\\(ZH Pol)} & \hd{Fu's LeWAM w/ $h$\\(ZH Plan)} & \hd{Fu's LeWAM w/o $h$\\(Plan, scaled $K$)} & \hd{Fu's LeWAM w/ $h$\\(Oracle Pol)} & \hd{\textbf{SunyaWM}\\\textbf{(\texttt{verify\_min})}} \\
    \midrule
    PushT (25/50, 61.44M) & $50.0 \pm 9.9$ (6.8s) & $58.0 \pm 10.2$ (23.3s) & $78.7 \pm 6.8$ (23.0s) & $75.3 \pm 4.1$ (6.6s) & $\mathbf{95.3 \pm 2.5}$ (5.9s) \\
    TwoRoom-LeWM (25/50, 30.72M) & $95.3 \pm 0.9$ (4.0s) & $99.3 \pm 0.9$ (11.3s) & $\mathbf{100.0 \pm 0.0}$ (11.4s) & $97.3 \pm 0.9$ (3.9s) & $\mathbf{100.0 \pm 0.0}$ (3.2s) \\
    TwoRoom (100/150, 30.72M) & $64.7 \pm 7.4$ (15.7s) & $84.7 \pm 9.3$ (90.5s) & $\mathbf{98.7 \pm 1.9}$ (87.0s) & $92.7 \pm 3.8$ (16.0s) & $98.0 \pm 2.8$ (12.6s) \\
    Cube (25/50, 61.44M) & $30.0 \pm 1.6$ (29.7s) & $40.7 \pm 4.1$ (50.8s) & $54.7 \pm 2.5$ (45.2s) & $60.7 \pm 8.4$ (30.7s) & $\mathbf{100.0 \pm 0.0}$ (30.3s) \\
    Puzzle $3{\times}3$ (25/50, 61.44M) & $38.7 \pm 6.6$ (10.2s) & $36.0 \pm 5.9$ (29.5s) & $46.0 \pm 4.3$ (29.4s) & $54.7 \pm 8.1$ (10.0s) & $\mathbf{96.0 \pm 4.3}$ (8.3s) \\
    Reacher (25/50, 61.44M) & $13.3 \pm 0.9$ (11.6s) & $35.3 \pm 3.8$ (29.1s) & $24.0 \pm 6.5$ (30.1s) & $38.7 \pm 0.9$ (8.9s) & $\mathbf{99.3 \pm 0.9}$ (7.7s) \\
    DrawerCleanup (50/100, 35.20M) & $28.7 \pm 2.5$ (360.0s) & $24.0 \pm 3.3$ (441.0s) & $34.0 \pm 1.6$ (433.1s) & $\mathbf{62.0 \pm 3.3}$ (336.0s) & $47.3 \pm 0.9$ (313.9s) \\
    \midrule
    \textbf{7-Setting Mean} & $45.8\%$ (62.6s) & $54.0\%$ (96.5s) & $62.3\%$ (94.2s) & $68.8\%$ (58.9s) & $\mathbf{90.8\%}$ (54.6s) \\
    \bottomrule
  \end{tabular}}
\end{table*}
\FloatBarrier

\paragraph{Goal Offsets beyond the Training Horizon (3-Seed PushT \& TwoRoom).}
To test out-of-distribution horizon generalization cleanly (Q2), SunyaWM uses the exact same zero-hint \texttt{verify\_min} planner across every goal offset in both environments, with no per-offset mode tuning.
\Cref{tab:ood_horizons} gives the full three-seed success rates and wall-clock runtimes behind \cref{fig:exp_ablation_ood}a,b, averaging $150$ episodes per goal offset across PushT ($0.4\times$ to $2.4\times$ the training horizon) and TwoRoom ($1.0\times$ to $4.0\times$).
We compare against the official checkpoints of LeWM and Fu's LeWAM on the exact same sampled start--goal pairs at each offset, evaluating Fu's LeWAM both as a policy and with BPTT under zero hint (\texttt{h\_none}) and an oracle hint (\texttt{h\_norm}).
Because these runs use the published checkpoints rather than our retrained suite, the standard-offset baseline numbers differ slightly from \cref{tab:multi_env}.
Note that for Fu's LeWAM with BPTT, the \texttt{h\_none} setting drops the remaining-horizon countdown while still retaining its default offset-scaled rollout length; \cref{tab:fixed_rollout_pareto} removes that remaining offset dependence as well.

\begin{table*}[!htb]
  \caption{\textbf{3-seed out-of-distribution goal-offset stress test on PushT and TwoRoom} (PushT $0.4\times$--$2.4\times$, TwoRoom $1.0\times$--$4.0\times$; three evaluation seeds, $150$ episodes per goal offset). Mean $\pm$ std success (\%) with wall-clock time (s) per $50$ episodes in parentheses (\xmark{} zero-hint, \cmark{} oracle \texttt{h\_norm} hint). Bold marks the best zero-hint method in each row. SunyaWM uses fixed zero-hint \texttt{verify\_min} across all goal offsets with no test-time BPTT. Rows for Fu's LeWAM evaluate the official checkpoint, not the matched-budget retraining of \cref{tab:multi_env}.}
  \label{tab:ood_horizons}
  \centering
  \small
  \setlength{\tabcolsep}{3pt}
  \resizebox{\textwidth}{!}{%
  \begin{tabular}{@{}lcccccc@{}}
    \toprule
    & \multicolumn{4}{c}{\textbf{Without a remaining-horizon input (\xmark)}} & \multicolumn{2}{c}{\textbf{Oracle-Hint (\cmark)}} \\
    \cmidrule(lr){2-5} \cmidrule(lr){6-7}
    \hd{Benchmark / Horizon\\(offset/budget, $\times$train)} & \hd{Official LeWM\\(CEM)} & \hd{Fu's LeWAM\\(Policy)} & \hd{Fu's LeWAM\\(Plan, BPTT)} & \hd{\textbf{SunyaWM}\\\textbf{(Zero-Hint)}} & \hd{Fu's LeWAM\\(Policy)} & \hd{Fu's LeWAM\\(Plan, BPTT)} \\
    \midrule
    \multicolumn{7}{l}{\emph{PushT ($25$-step training grid; SunyaWM fixed \texttt{verify\_min})}} \\
    \quad Short (10/25, $0.4\times$) & $82.0 \pm 2.8$ (20.0s) & $90.0 \pm 5.9$ (3.5s) & $\mathbf{96.7 \pm 2.5}$ (4.4s) & $\mathbf{96.7 \pm 2.5}$ (4.3s) & $94.0 \pm 1.6$ (2.4s) & $98.0 \pm 1.6$ (4.2s) \\
    \quad Std.\ (25/50, $1.0\times$) & $88.0 \pm 4.3$ (26.2s) & $58.7 \pm 6.8$ (5.9s) & $79.3 \pm 1.9$ (30.2s) & $\mathbf{95.3 \pm 0.9}$ (9.3s) & $84.7 \pm 5.0$ (5.6s) & $98.7 \pm 0.9$ (19.2s) \\
    \quad Long (40/80, $1.6\times$) & $61.3 \pm 3.4$ (50.4s) & $34.7 \pm 1.9$ (24.5s) & $70.0 \pm 7.1$ (43.6s) & $\mathbf{82.0 \pm 5.7}$ (15.2s) & $79.3 \pm 5.7$ (20.1s) & $92.7 \pm 0.9$ (26.9s) \\
    \quad V.Long (60/120, $2.4\times$) & $28.0 \pm 4.9$ (83.3s) & $14.0 \pm 3.3$ (17.6s) & $41.3 \pm 3.4$ (141.5s) & $\mathbf{50.0 \pm 2.8}$ (25.5s) & $58.0 \pm 3.3$ (23.2s) & $86.0 \pm 1.6$ (49.9s) \\
    \midrule
    \multicolumn{7}{l}{\emph{TwoRoom ($25$-step training grid; SunyaWM fixed \texttt{verify\_min})}} \\
    \quad Std.\ (25/50, $1.0\times$) & $90.7 \pm 3.4$ (23.4s) & $98.0 \pm 0.0$ (3.7s) & $99.3 \pm 0.9$ (27.5s) & $\mathbf{100.0 \pm 0.0}$ (3.4s) & $98.7 \pm 1.9$ (4.2s) & $100.0 \pm 0.0$ (16.2s) \\
    \quad Med.\ (50/80, $2.0\times$) & $52.0 \pm 7.5$ (54.9s) & $92.0 \pm 2.8$ (7.0s) & $98.0 \pm 1.6$ (34.5s) & $\mathbf{100.0 \pm 0.0}$ (5.7s) & $97.3 \pm 0.9$ (7.4s) & $100.0 \pm 0.0$ (28.4s) \\
    \quad Long (75/115, $3.0\times$) & $33.3 \pm 3.8$ (80.8s) & $80.7 \pm 0.9$ (9.6s) & $96.0 \pm 3.3$ (50.7s) & $\mathbf{99.3 \pm 0.9}$ (9.5s) & $96.7 \pm 3.4$ (11.1s) & $100.0 \pm 0.0$ (58.5s) \\
    \quad V.Long (100/150, $4.0\times$) & $11.3 \pm 0.9$ (121.8s) & $79.3 \pm 10.0$ (18.5s) & $95.3 \pm 3.4$ (63.3s) & $\mathbf{98.0 \pm 2.8}$ (12.4s) & $99.3 \pm 0.9$ (20.2s) & $100.0 \pm 0.0$ (108.2s) \\
    \bottomrule
  \end{tabular}%
  }
\end{table*}

\paragraph{Offset-Free Zero-Hint Rollout-Horizon Sweep for Fu's LeWAM.}
Under strict zero-hint evaluation, neither the remaining-horizon input \texttt{h\_norm} nor the planner's imagination horizon $K$ may depend on the ground-truth goal offset.
In \cref{tab:fixed_rollout_pareto}, we sweep Fu's LeWAM with BPTT (with both the remaining-horizon hint and goal-time planning disabled) across four fixed, offset-independent rollout lengths $K \in \{3, 5, 8, 10\}$.
Across every choice of $K$, SunyaWM achieves higher success at lower wall-clock cost on three-seed standard PushT (using \texttt{ar\_pyramid}) and three-seed long-horizon TwoRoom $100/150$ (using \texttt{verify\_min}).
The two longer PushT rows ($40/80$ and $60/120$) provide a single-seed exploratory reference showing the best zero-hint mode per offset alongside a diffusion-forcing checkpoint (DF), complementing the primary three-seed fixed-\texttt{verify\_min} sweep in \cref{tab:ood_horizons}.

\begin{table*}[!htb]
  \caption{\textbf{Offset-independent rollout-horizon sweep for Fu's LeWAM with BPTT} (remaining-horizon hint and goal-time planning disabled) across fixed $K \in \{3, 5, 8, 10\}$ vs.\ backprop-free zero-hint SunyaWM. Success (\%) with wall-clock time per 50 episodes in parentheses. Longer PushT offsets report a single-seed exploratory reference (best zero-hint mode per goal offset; see \cref{tab:ood_horizons} for the primary 3-seed fixed-mode sweep). Rows for Fu's LeWAM evaluate the official checkpoint, not the matched-budget retraining of \cref{tab:multi_env}.}
  \label{tab:fixed_rollout_pareto}
  \centering
  \small
  \setlength{\tabcolsep}{3.5pt}
  \resizebox{\textwidth}{!}{%
  \begin{tabular}{@{}lccccc@{}}
    \toprule
    Task (offset/budget) & \hd{Fu's LeWAM BPTT\\($K{=}3$, \xmark)} & \hd{Fu's LeWAM BPTT\\($K{=}5$, \xmark)} & \hd{Fu's LeWAM BPTT\\($K{=}8$, \xmark)} & \hd{Fu's LeWAM BPTT\\($K{=}10$, \xmark)} & \hd{\textbf{SunyaWM}\\\textbf{(Zero-Hint, No BPTT)}} \\
    \midrule
    PushT Std.\ (25/50, 3-seed) & $76.0 \pm 5.7$ (29.6s) & $82.0 \pm 1.6$ (46.6s) & $74.7 \pm 3.4$ (73.7s) & $76.7 \pm 2.5$ (90.3s) & $\mathbf{96.0 \pm 0.0}$ (\textbf{9.9s}) \\
    PushT OOD Long (40/80, s42) & $64.0$ (49.0s) & $82.0$ (69.1s) & $82.0$ (106.8s) & $72.0$ (145.8s) & Full $\mathbf{90.0}$ (17.5s) / DF $88.0$ (\textbf{7.1s}) \\
    PushT OOD V.Long (60/120, s42) & $26.0$ (98.1s) & $38.0$ (153.0s) & $36.0$ (228.3s) & $44.0$ (275.5s) & Full $54.0$ (34.7s) / DF $\mathbf{58.0}$ (\textbf{18.6s}) \\
    TwoRoom Long (100/150, 3-seed) & $92.0 \pm 2.8$ (64.3s) & $94.7 \pm 2.5$ (99.3s) & $96.0 \pm 2.8$ (136.5s) & $95.3 \pm 3.4$ (188.6s) & $\mathbf{98.0 \pm 2.8}$ (\textbf{32.1s}) \\
    \bottomrule
  \end{tabular}%
  }
\end{table*}
\FloatBarrier

\paragraph{OGBench Puzzle $3{\times}3$ Per-Mode Breakdown.}
\Cref{tab:puzzle_breakdown} provides a complete per-mode breakdown on \texttt{OGBPuzzle-v0}, a combinatorial 3D manipulation benchmark with $5$-D raw actions ($25$-D action blocks) and an end-effector distance threshold of $0.04$.
Here SunyaWM trains for $40\text{k}$ steps at batch size $256$ on a strictly leakage-free split of $9{,}524$ training and $500$ validation episodes, excluding all $244$ episodes touched by the five evaluation seeds.
We compare all seven backprop-free SunyaWM planning modes against the official checkpoint of Fu's LeWAM under both zero-hint (\texttt{h\_none}) and oracle-hint (\texttt{h\_norm}) evaluation.
Every verified or iterative zero-hint SunyaWM mode reaches $94.0\%$ to $95.3\%$ success while running $117$ to $144\text{s}$ faster per $50$ episodes than zero-hint Fu's LeWAM with BPTT.
Even without self-verification, oracle-hint $8$-sample \texttt{inpaint} reaches $88.0\%$, exceeding oracle-hint Fu's LeWAM with BPTT by $+9.3$ pp.

\begin{table}[!htb]
  \caption{\textbf{Full per-mode 3-seed breakdown on OGBench Puzzle $3{\times}3$} ($25/50$, EEF distance threshold $0.04$, three evaluation seeds; bold marks best zero-hint success and fastest time). Evaluated in the same earlier unisolated/serial-rendering sweep as \cref{tab:multi_env_modes}, so SunyaWM's timings and stochastic-ODE means differ from those in the isolated vectorized benchmark of \cref{tab:multi_env}. $^\dagger$10-seed LeWM (CEM) score from Fig.~6 of \citet{fu2026lewam}. Rows for Fu's LeWAM evaluate the official checkpoint, not the matched-budget retraining of \cref{tab:multi_env}.}
  \label{tab:puzzle_breakdown}
  \centering
  \small
  \begin{tabular}{lcccc}
    \toprule
    Method / Mode & Hint & Success (Mean $\pm$ Std \%) & Per-Seed ($42 / 0 / 1$) & Time (s) \\
    \midrule
    Official LeWM (CEM)$^\dagger$ & \xmark & $15.6$ & --- & --- \\
    Fu's LeWAM (Policy, \texttt{h\_none}) & \xmark & $65.3 \pm 7.7$ & $58.0 / 76.0 / 62.0$ & $675.5$ \\
    Fu's LeWAM (Plan, BPTT, \texttt{h\_none}) & \xmark & $64.7 \pm 8.2$ & $66.0 / 74.0 / 54.0$ & $687.3$ \\
    Fu's LeWAM (Policy, oracle \texttt{h\_norm}) & \cmark & $76.7 \pm 6.6$ & $78.0 / 84.0 / 68.0$ & $645.7$ \\
    Fu's LeWAM (Plan, BPTT, oracle \texttt{h\_norm}) & \cmark & $78.7 \pm 7.7$ & $82.0 / 86.0 / 68.0$ & $664.8$ \\
    \midrule
    \multicolumn{5}{l}{\emph{SunyaWM ($40\text{k}$ steps, batch size $256$, Zero Backprop)}} \\
    \quad \texttt{inpaint} (\texttt{dynslot}, $S{=}8$, no verify) & \cmark & $88.0 \pm 2.8$ & $86.0 / 92.0 / 86.0$ & $612.3$ \\
    \quad \texttt{ar\_pyramid} (\texttt{dynslot}) & \cmark & $93.3 \pm 4.1$ & $88.0 / 98.0 / 94.0$ & $572.9$ \\
    \quad \texttt{verify} (\texttt{dynslot}, $S{=}32$) & \cmark & $94.0 \pm 3.3$ & $90.0 / 98.0 / 94.0$ & $570.4$ \\
    \quad \texttt{verify\_min} ($S{=}32$) & \xmark & $94.0 \pm 5.7$ & $86.0 / 98.0 / 98.0$ & $548.2$ \\
    \quad \texttt{ar\_warmstart} ($\tau_{\textnormal{ws}}{=}0.45$) & \xmark & $94.0 \pm 2.8$ & $90.0 / 96.0 / 96.0$ & $551.3$ \\
    \quad \texttt{ar\_pyramid} (fixed) & \xmark & $94.0 \pm 4.3$ & $88.0 / 98.0 / 96.0$ & $\mathbf{543.1}$ \\
    \quad \texttt{ar\_refine} ($R{=}2$) & \xmark & $\mathbf{95.3 \pm 4.1}$ & $90.0 / 96.0 / 100.0$ & $569.9$ \\
    \bottomrule
  \end{tabular}
\end{table}
\FloatBarrier

\paragraph{Extended Benchmarks: Five Additional Environments.}
To test how well SunyaWM generalizes beyond our six main benchmarks, we train and evaluate the same $D{=}192$ full mutual-phase architecture on five additional visual control tasks spanning multi-object manipulation, larger combinatorial puzzles, quadrupedal locomotion, and sequential disk stacking.
Three OGBench manipulation tasks use a $T{=}6$ grid on the $25/50$ split at batch size $256$: \textbf{Cube Double} ($40\text{k}$ steps), \textbf{Cube Triple} (best checkpoint at $24\text{k}$ steps), and \textbf{Puzzle $4{\times}4$} ($40\text{k}$ steps).
The two longer-horizon tasks use a $T{=}11$ grid on the $50/100$ split trained for $25\text{k}$ steps at batch size $128$: \textbf{Visual AntMaze} and \textbf{OCBench Hanoi}.

\Cref{tab:extended_5envs} reports three-seed control success ($150$ episodes per cell across seeds $42$, $0$, and $1$) for all seven backprop-free planning modes.
Zero-hint SunyaWM performs strongly on four of the five tasks, reaching $96.0\%$--$99.3\%$ on Cube Double, $94.0\%$--$98.0\%$ on Cube Triple, $85.3\%$--$90.0\%$ on the $16$-button Puzzle~$4{\times}4$ (where self-verification adds $+12.0$ to $+16.7$ pp over unverified \texttt{inpaint}), and $99.3\%$--$100.0\%$ on OCBench Hanoi.
By contrast, single-token SunyaWM achieves only $31.3\%$--$36.7\%$ on $8$-DoF quadrupedal Visual AntMaze.
This contrast mirrors the latent-to-action compression ratios in \cref{tab:action_rank}: Visual AntMaze suffers heavy over-compression ($R_s$ ratio $0.40$, $R_{\mathrm{cov}}$ ratio $0.53$), whereas OCBench Hanoi's actions inhabit a low-rank manifold ($R_s$ ratio $1.76$) where SunyaWM hits $100.0\%$.

\begin{table*}[!htb]
  \centering
  \caption{\textbf{Control results across five additional visual benchmarks} for SunyaWM ($D{=}192$, full mutual phase, zero backprop; evaluation seeds $42, 0, 1$; $150$ episodes per cell, mean $\pm$ population SD \%, wall-clock seconds per 50 episodes in parentheses). Bold marks the highest zero-hint mean per column.}
  \label{tab:extended_5envs}
  \small
  \setlength{\tabcolsep}{3.5pt}
  \resizebox{\textwidth}{!}{%
  \begin{tabular}{@{}lcccccc@{}}
    \toprule
    Mode & Hint & Cube Double (25/50) & Cube Triple (25/50) & Puzzle $4{\times}4$ (25/50) & Visual AntMaze (50/100) & OCBench Hanoi (50/100) \\
    \midrule
    \texttt{verify\_min} & \xmark & $96.0 \pm 3.3$ (30.8s) & $97.3 \pm 0.9$ (9.3s) & $88.0 \pm 4.3$ (53.5s) & $31.3 \pm 3.4$ (72.5s) & $99.3 \pm 0.9$ (66.0s) \\
    \texttt{ar\_warmstart} & \xmark & $\mathbf{99.3 \pm 0.9}$ (13.6s) & $\mathbf{98.0 \pm 1.6}$ (7.6s) & $\mathbf{90.0 \pm 2.8}$ (63.4s) & $33.3 \pm 5.0$ (58.9s) & $\mathbf{100.0 \pm 0.0}$ (52.7s) \\
    \texttt{ar\_refine} & \xmark & $98.0 \pm 1.6$ (25.4s) & $94.0 \pm 1.6$ (10.7s) & $86.7 \pm 3.4$ (43.1s) & $\mathbf{36.7 \pm 5.7}$ (92.5s) & $99.3 \pm 0.9$ (58.1s) \\
    \texttt{ar\_pyramid} & \xmark & $98.0 \pm 2.8$ (20.9s) & $96.0 \pm 0.0$ (9.0s) & $85.3 \pm 4.1$ (55.5s) & $32.7 \pm 6.6$ (46.0s) & $\mathbf{100.0 \pm 0.0}$ (31.2s) \\
    \midrule
    \texttt{inpaint} & \cmark & $100.0 \pm 0.0$ (21.7s) & $97.3 \pm 0.9$ (8.9s) & $73.3 \pm 4.1$ (47.7s) & $30.0 \pm 4.3$ (69.3s) & $100.0 \pm 0.0$ (21.3s) \\
    \texttt{verify} & \cmark & $99.3 \pm 0.9$ (15.4s) & $98.0 \pm 1.6$ (8.2s) & $87.3 \pm 4.1$ (48.7s) & $35.3 \pm 6.6$ (53.6s) & $100.0 \pm 0.0$ (34.1s) \\
    \texttt{ar\_pyramid} & \cmark & $98.7 \pm 0.9$ (31.7s) & $97.3 \pm 1.9$ (10.4s) & $86.7 \pm 3.8$ (43.3s) & $32.7 \pm 6.6$ (53.9s) & $100.0 \pm 0.0$ (27.5s) \\
    \bottomrule
  \end{tabular}}
\end{table*}
\FloatBarrier

\section{Controlled Component and Representation Ablation Study}
\label{app:ablations}
\appsupplement{\cref{sec:paradox,sec:ablations} (full linear-probe numbers for the Rank--Control Paradox, controlled encoder interventions, action- vs.\ latent-rank analysis, and component ablations)}

This section supports the Rank--Control Paradox of \cref{sec:paradox} and the ablations of \cref{sec:ablations}, whose main PushT results are summarized in \cref{tab:ablations}.
We first give the full numbers behind the paradox and its controlled causal dissection on PushT (\cref{app:paradox_causal}).
To isolate each architectural component under matched conditions, we then report (i)~a controlled $20\text{k}$-step decomposition of Mutual Phase-Coupled Attention (\cref{sec:phase}), (ii)~causal phase interventions and from-scratch multi-task comparisons against static RoPE, and (iii)~the full per-mode and per-target linear-probe breakdown of the representation and schedule ablations.

\paragraph{Rank--Control Paradox: Full Probing Numbers.}
For (E1), higher effective rank or linear probing $R^2$ does not reliably predict higher success.
\Cref{tab:probing} gives effective rank, per-target linear-probe scores, and success across six PushT representation regimes, while \cref{tab:multienv_probing} gives the six-benchmark breakdown (including the Reacher numbers behind \cref{fig:plato_vs_buddha}).
In \cref{fig:plato_vs_buddha} and \cref{tab:probing,tab:multienv_probing}, LeWM and Fu's LeWAM use official checkpoints, whereas \cref{tab:multi_env} reports our matched-budget retraining.

\begin{table*}[!htb]
  \caption{\textbf{The Rank--Control Paradox across six representation regimes on PushT} (effective rank, linear-probe $R^2$/MAE for physical coordinates, and standard success). \cmark{} denotes a remaining-horizon hint (\texttt{h\_norm} for Fu's LeWAM, \texttt{dynslot} for \texttt{verify}), and the Plan entry of Fu's LeWAM additionally uses test-time BPTT. For DINO-WM, we probe frozen \texttt{dinov2\_vits14} mean patch tokens ($D{=}384$) on the exact same $4{,}000$ validation frames ($^\dagger$PushT success from Fig.~6 of \citet{fu2026lewam}). The two Spatial-5 rows are $20\text{k}$-step ablations with $D{=}320$ (the remaining rows have $D{=}192$), scored with \texttt{verify}\textsuperscript{\cmark} across three evaluation seeds. The rows for LeWM and Fu's LeWAM evaluate their official checkpoints. Neither higher effective rank nor higher linear-probe $R^2$ predicts higher success.}
  \label{tab:probing}
  \centering
  \small
  \setlength{\tabcolsep}{5pt}
  \begin{tabular}{@{}lcccccc@{}}
    \toprule
    Model / Representation Regime & Eff.\ Rank & Agent $R^2$ (MAE) & Block Pos $R^2$ & Block Rot $R^2$ & Mean $R^2$ & Standard SR \\
    \midrule
    EMA-JEPA (Spatial-5, 20k) & \textbf{114.0} & 0.798 (34.3px) & 0.782 & 0.032 & 0.537 & 43.3\% \\
    SIGReg (Spatial-5, 20k) & 16.8 & 0.951 (16.5px) & 0.809 & 0.079 & 0.613 & 57.3\% \\
    DINO-WM (frozen DINOv2-S) & 27.4 & 0.885 (24.7px) & 0.935 & 0.682 & 0.834 & $77.6\%^\dagger$ \\
    Official LeWM (CEM) & 92.5 & 0.949 (16.5px) & \textbf{0.966} & \textbf{0.873} & \textbf{0.929} & 88.7\% \\
    Fu's LeWAM (Policy\textsuperscript{\cmark} / Plan\textsuperscript{\cmark}) & 42.7 & \textbf{0.978 (9.5px)} & 0.935 & 0.843 & 0.919 & 84.7 / \textbf{98.7\%} \\
    \midrule
    \rowcolor{pnurow}\textbf{SunyaWM} (Zero-Hint / \texttt{verify}\textsuperscript{\cmark}) & 10.8 & 0.958 (15.7px) & 0.870 & 0.344 & 0.724 & 96.0 / 97.3\% \\
    \bottomrule
  \end{tabular}
\end{table*}

\begin{figure*}[!htb]
  \centering
  \includegraphics[width=\textwidth]{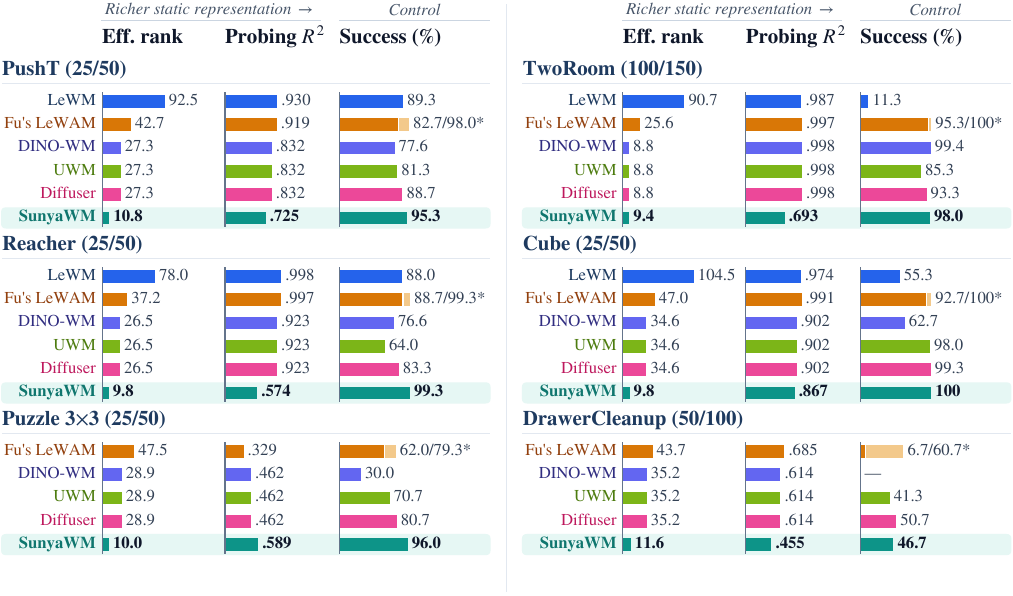}
  \caption{\textbf{Empirical Rank--Control Paradox across All Six Visual Control Benchmarks} (4,000 held-out validation frames per environment; $^*$~denotes Fu's LeWAM with an oracle hint (\texttt{h\_norm}) and test-time BPTT; DINO-WM success from \citet{fu2026lewam}; LeWM and Fu's LeWAM success from their official checkpoints rather than the matched-budget retraining; all other success values from \cref{tab:multi_env}, except on DrawerCleanup, where we report the single-token variant ($46.7\%$) to match its single-token rank ($11.6$) and probe $R^2$ ($0.455$) in \cref{tab:multienv_probing}). Across every benchmark, SunyaWM maintains a compact effective rank of $9.4$--$11.6$ (up to $10.7\times$ below LeWM and $4.8\times$ below Fu's LeWAM), has lower linear-probe $R^2$ than every baseline on $5$ of $6$ tasks, and exceeds the locally evaluated zero-hint baselines in \cref{tab:multienv_probing} on all six benchmarks (while trailing matched-budget Diffuser and Fu's matched-budget LeWAM policy on DrawerCleanup in \cref{tab:multi_env}). The published TwoRoom DINO-WM result is $99.4\%$, above SunyaWM at $98.0\%$. Full per-group linear-probe breakdowns appear in \cref{tab:multienv_probing}.}
  \label{fig:multienv_paradox}
\end{figure*}

\begin{table*}[!htb]
  \caption{\textbf{Multi-Environment Rank--Control Paradox across Six Benchmarks} (4,000 held-out validation frames per environment, ridge regression with $\alpha{=}10$ using an 80/20 train/test split; effective rank is the exponential entropy of normalized covariance eigenvalues). Reported means average coordinate-wise scores over: PushT (agent $xy$, block $xy$, $\sin/\cos\theta$; 6-D), TwoRoom (agent $xy$; 2-D), Reacher (finger $xy$, $\sin/\cos q$; 6-D), Cube (effector $xyz$, gripper, block $xyz$; 7-D), Puzzle~$3{\times}3$ (effector $xyz$, $\sin/\cos\text{yaw}$, 9 button states; 14-D), and DrawerCleanup (38-D proprio + 92-D scene state; 130-D). SunyaWM success is from \cref{tab:multi_env}, except on DrawerCleanup, where we report the single-token variant ($46.7\%$, matching its single-token probe rank $11.6$, vs.\ $47.3\%$ for the five-token variant in \cref{tab:multi_env}); Official LeWM and Fu's LeWAM rows evaluate the official checkpoints, not the matched-budget retraining of \cref{tab:multi_env} (Fu's LeWAM with BPTT, zero-hint / oracle-hint$^*$; $^\dagger$DINO-WM success from Fig.~6 of \citet{fu2026lewam}). Across all six environments, SunyaWM maintains an effective rank of $9.4$--$11.6$ and exceeds the locally evaluated zero-hint baselines in this table.}
  \label{tab:multienv_probing}
  \centering
  \small
  \setlength{\tabcolsep}{4.5pt}
  \begin{tabular}{@{}llcccl@{}}
    \toprule
    Benchmark & Model & Eff.\ Rank & Mean $R^2$ & Control SR (\%) & Per-Group Probing $R^2$ \\
    \midrule
    \multirow{4}{*}{PushT (25/50)}
      & Official LeWM & 92.5 & \textbf{0.930} & 89.3 & agent 0.944, block 0.961, rot 0.884 \\
      & Fu's LeWAM & 42.7 & 0.919 & 82.7 / 98.0$^*$ & agent 0.978, block 0.935, rot 0.843 \\
      & DINO-WM (DINOv2-S) & 27.3 & 0.832 & 77.6$^\dagger$ & agent 0.884, block 0.933, rot 0.679 \\
      & \cellcolor{pnurow}\textbf{SunyaWM} & \cellcolor{pnurow}\textbf{10.8} & \cellcolor{pnurow}0.725 & \cellcolor{pnurow}\textbf{95.3} & \cellcolor{pnurow}agent 0.958, block 0.870, rot 0.345 \\
    \midrule
    \multirow{4}{*}{TwoRoom (100/150)}
      & Official LeWM & 90.7 & 0.987 & 11.3 & agent 0.987 \\
      & Fu's LeWAM & 25.6 & 0.997 & 95.3 / 100$^*$ & agent 0.997 \\
      & DINO-WM (DINOv2-S) & 8.8 & \textbf{0.998} & \textbf{99.4}$^\dagger$ & agent 0.998 \\
      & \cellcolor{pnurow}\textbf{SunyaWM} & \cellcolor{pnurow}9.4 & \cellcolor{pnurow}0.693 & \cellcolor{pnurow}98.0 & \cellcolor{pnurow}agent 0.693 \\
    \midrule
    \multirow{4}{*}{Reacher (25/50)}
      & Official LeWM & 78.0 & \textbf{0.998} & 88.0 & finger 0.995, joints 0.999 \\
      & Fu's LeWAM & 37.2 & 0.997 & 88.7 / 99.3$^*$ & finger 0.999, joints 0.996 \\
      & DINO-WM (DINOv2-S) & 26.5 & 0.923 & 76.6$^\dagger$ & finger 0.983, joints 0.894 \\
      & \cellcolor{pnurow}\textbf{SunyaWM} & \cellcolor{pnurow}\textbf{9.8} & \cellcolor{pnurow}0.574 & \cellcolor{pnurow}\textbf{99.3} & \cellcolor{pnurow}finger 0.452, joints 0.635 \\
    \midrule
    \multirow{4}{*}{Cube (25/50)}
      & Official LeWM & 104.5 & 0.974 & 55.3 & effector 0.961, block 0.990 \\
      & Fu's LeWAM & 47.0 & \textbf{0.991} & 92.7 / 100$^*$ & effector 0.991, block 0.991 \\
      & DINO-WM (DINOv2-S) & 34.6 & 0.902 & 62.7$^\dagger$ & effector 0.905, block 0.899 \\
      & \cellcolor{pnurow}\textbf{SunyaWM} & \cellcolor{pnurow}\textbf{9.8} & \cellcolor{pnurow}0.867 & \cellcolor{pnurow}\textbf{100.0} & \cellcolor{pnurow}effector 0.936, block 0.776 \\
    \midrule
    \multirow{3}{*}{Puzzle $3{\times}3$ (25/50)}
      & Fu's LeWAM & 47.5 & 0.329 & 62.0 / 79.3$^*$ & effector 0.957, buttons $-0.020$ \\
      & DINO-WM (DINOv2-S) & 28.9 & 0.462 & 30.0$^\dagger$ & effector 0.723, buttons 0.318 \\
      & \cellcolor{pnurow}\textbf{SunyaWM} & \cellcolor{pnurow}\textbf{10.0} & \cellcolor{pnurow}\textbf{0.589} & \cellcolor{pnurow}\textbf{96.0} & \cellcolor{pnurow}effector 0.716, \textbf{buttons 0.518} \\
    \midrule
    \multirow{3}{*}{DrawerCleanup (50/100)}
      & Fu's LeWAM & 43.7 & \textbf{0.685} & 6.7 / 60.7$^*$ & proprio 0.854, state 0.615 \\
      & DINO-WM (DINOv2-S) & 35.2 & 0.614 & --- & proprio 0.790, state 0.541 \\
      & \cellcolor{pnurow}\textbf{SunyaWM} & \cellcolor{pnurow}\textbf{11.6} & \cellcolor{pnurow}0.455 & \cellcolor{pnurow}\textbf{46.7} & \cellcolor{pnurow}proprio 0.605, state 0.393 \\
    \bottomrule
  \end{tabular}
\end{table*}
\FloatBarrier

\subsection{Controlled Causal Dissection of the Rank--Control Paradox}
\label{app:paradox_causal}
\appsupplement{\cref{sec:paradox} (controlled encoder interventions, subspace split $z_\parallel / z_\perp$, and per-checkpoint probes)}

The cross-family comparison in \cref{sec:paradox} (see \cref{fig:multienv_paradox,tab:multienv_probing}) varies the architecture, latent width, training budget, and planner all at once, as discussed in \cref{app:related}.
To isolate the effect of the representation itself, we build a controlled single-architecture testbed on PushT using SunyaWM.
Holding the rest of the pipeline fixed lets us test two specific questions: \textbf{(E1)} asks whether higher state-only representation scores predict better control, and \textbf{(E2)} asks how strongly control depends on the inference method when the model weights are held constant.

Unless noted otherwise, every model in this study uses the same ViT-Tiny encoder with latent dimension $D{=}192$, the same $6$-layer DiT with Mutual Phase-Coupled Attention, the standard-offset PushT split, and a matched single-GPU training recipe with batch size $128$ and $\lambda_{\mathrm{reg}}{=}0.09$.
We evaluate exponential moving average (EMA) weights at the final training step ($20$k steps for the main runs and $5$k steps for the fine-tuning runs).
Each main control entry averages over three evaluation seeds for a total of $150$ episodes per cell.
Because this controlled recipe is smaller than our main PushT run, which trains for $40$k steps at batch size $256$, its absolute success rates are slightly lower than those reported in \cref{tab:multi_env}.
For every checkpoint, we also measure held-out linear ridge and two-layer MLP probe $R^2$ on physical coordinates.

\begin{figure*}[!htb]
  \centering
  \includegraphics[width=\textwidth]{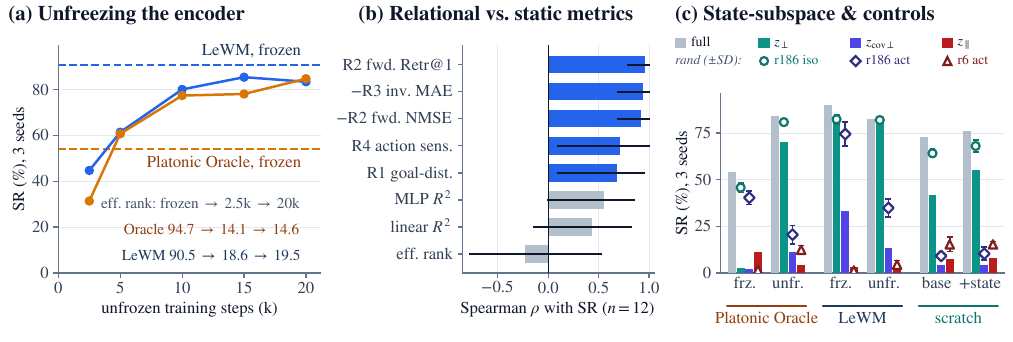}
  \caption{\textbf{Controlled causal dissection on PushT} (one SunyaWM DiT; data from \cref{tab:paradox_causal,tab:subspace_controls}). \textbf{(a)}~Unfreezing the Platonic Oracle or LeWM encoder collapses effective rank within the first $2.5$k steps, while success improves overall during training; the unfrozen Oracle surpasses its frozen counterpart ($54.0\%$) by step $5$k. \textbf{(b)}~Spearman $\rho$ between each measure and 3-seed \texttt{verify\_min} success over the $n{=}12$ final checkpoints, with 95\% bootstrap CIs; intervals exclude zero for the five dynamics and action measures (blue) and include zero for the three state-only measures (gray). \textbf{(c)}~$3$-seed \texttt{verify\_min} success after projecting latent states onto the full $192$-D space, probe complement $z_\perp$, full linear-erasure $z_{\mathrm{cov}\perp}$, or $6$-D probed subspace $z_\parallel$, overlaid with $5$-draw dimension- and variance-matched random controls (\texttt{r186 iso}, \texttt{r186 act}, \texttt{r6 act}; $\pm$SD); see \emph{Subspace decomposition} above.}
  \label{fig:paradox_causal_full}
\end{figure*}

\paragraph{Interventions.}
All four interventions below target a single empirical question: if a probe can accurately read physical state from a single frame, does that guarantee a planner can use that frame to select good actions?
Using the vocabulary of \cref{sec:intro}, \svabhava{} refers to a self-contained nature fixed independently of conditions, whereas \sunyata{} refers to the absence of such a fixed essence~\citep{nagarjuna1995mmk}.
In our testbed, freezing a state-supervised encoder holds its representation fixed while the Transformer learns to plan over it, whereas unfreezing the same encoder allows end-to-end flow gradients to reshape the representation for control.
We emphasize that these interventions test how the trained models rank under controlled conditions; effective rank simply measures the spread of latent variance and is not itself a metric of \sunyata{}.
We design four complementary experiments:
\begin{enumerate}
  \item \textbf{Frozen (\svabhava{}) vs.\ unfrozen (\pratitya{}) encoder.}
  Rather than artificially inflating rank with an entropy penalty, which can inject useless noise and confound high rank with poor optimization, we construct two strong, meaningful encoders that both achieve high rank and high linear probing $R^2$ inside the exact same ViT-Tiny + projector architecture and $\mathcal{N}(0, I_{192})$ SIGReg gauge.
  First, the \textbf{Platonic Oracle} is pretrained for $5$k steps solely on physical-state supervision, minimizing $\| \mathrm{Linear}(W_t) - s_t \|_2^2$ over standardized agent and block positions and $(\sin\theta, \cos\theta)$ together with SIGReg at $\lambda_{\mathrm{reg}}{=}0.5$.
  This encoder reaches an effective rank of $94.7$, an aggregate standard deviation of $\sigma_W {=} 0.996$, and a held-out linear probing $R^2$ of $0.978$, including $0.963$ on block rotation.
  Second, we take \textbf{Official LeWM}, whose published PushT ViT-Tiny and projector weights load directly into $E_\theta$ without modification.
  Official LeWM starts with a very similar effective rank of $90.5$ and scale $\sigma_W {=} 1.000$, along with a strong linear $R^2$ of $0.930$ and rotation $R^2$ of $0.879$.
  For each encoder, we train an identical SunyaWM DiT for $20$k steps under two regimes.
  In the \textbf{Frozen} regime, $E_\theta$ and its projector BatchNorm stay locked in evaluation mode with zero gradients and $\lambda_{\mathrm{reg}}{=}0$.
  In the \textbf{Unfrozen} regime, the encoder trains end-to-end with $4$-mode flow gradients and $\lambda_{\mathrm{reg}}{=}0.09$, and we save intermediate checkpoints from $2.5$k to $20$k steps.
  As a reference, we also train a $20$k \textbf{End-to-End Scratch} SunyaWM model from random initialization; all five runs appear in the top block of \cref{tab:paradox_causal}.

  \item \textbf{Reverse intervention: adding state supervision to an end-to-end model.}
  A natural follow-up question is whether explicitly boosting linear probing $R^2$ helps a model that has already converged end-to-end, without mixing up early visual convergence and privileged labels.
  To test this cleanly, we resume the converged $20$k scratch checkpoint for $5$k additional steps at learning rate $5{\times}10^{-5}$ while adding the linear state-supervision loss of \cref{sec:paradox} with weight $\lambda_{\mathrm{state}} \in \{0.0, 0.1, 1.0\}$.
  At test time, we discard the auxiliary linear head and evaluate control identically across all three checkpoints.

  \item \textbf{Geometric subspace decomposition and matched random controls.}
  To understand where control-relevant information actually lives inside the $192$-D latent vector, we project each checkpoint's encoded states at test time onto four geometric spaces: the $6$-D linear probe subspace $z_\parallel$, its $186$-D Euclidean complement $z_\perp$, the cross-covariance nullspace $z_{\mathrm{cov}\perp}$ that eliminates all refitted linear state decodability, and three matched random controls (\texttt{rand6 act}, \texttt{rand186 iso}, and \texttt{rand186 act}) averaged over five independent random draws.
  The exact mathematical definitions and evaluation protocol are detailed under \emph{Subspace decomposition} below.

  \item \textbf{Static vs.\ relational offline metrics, and horizon-matched (E2) comparisons.}
  Across all $n{=}12$ final checkpoints, comprising the eight $20$k/$25$k models above plus four $10$k rank-regularized checkpoints spanning effective ranks from $9.8$ to $72.1$, we compare three static state-only metrics against five relational dynamics and action metrics that require no environment rollouts.
  The static metrics are effective rank, linear $R^2$, and MLP $R^2$.
  The relational metrics, summarized in \cref{tab:paradox_causal} and \cref{fig:paradox_causal_full}b, are goal-distance Spearman alignment (\textbf{R1}), scale-free $5$-step forward latent normalized MSE and forward Top-1 retrieval Retr@1 (\textbf{R2}), inverse-dynamics action MAE (\textbf{R3}, plotted in \cref{fig:paradox_causal_full}b and omitted from \cref{tab:paradox_causal} for space), and action sensitivity $\mathrm{Var}_A(\hat{W}_{T-1})/\mathrm{Var}(W)$ (\textbf{R4}).
  Finally, to test \textbf{(E2)} without confounding inference method and replanning frequency, we pair planners with identical replanning horizons on the same frozen weights.
  Specifically, we compare $5$-step closed-loop \texttt{verify\_min} against $5$-step forward CEM, and $25$-step open-loop \texttt{inpaint} against $25$-step forward CEM, alongside unranked closed-loop \texttt{inpaint} without verification.
\end{enumerate}

\paragraph{Subspace decomposition.}
\label{app:subspace}
This diagnostic asks whether the directions read by a linear physical-state probe are sufficient for control, necessary for control, or neither.
Let $z\in\mathbb{R}^{D}$ with $D{=}192$ denote a latent state, and let $s\in\mathbb{R}^{6}$ denote the coordinatewise-standardized physical state of PushT, consisting of the agent position, the block position, and the block angle represented as $(\sin\theta,\cos\theta)$.
Using $4{,}000$ frames sampled from training episodes with mean latent state $\mu$, we fit a linear ridge probe with regularization $\alpha{=}10$:
\begin{equation}
  \label{eq:state_probe}
  \hat{s} = W_{\mathrm{state}}^{\top}(z-\mu),\qquad W_{\mathrm{state}}\in\mathbb{R}^{D\times 6}.
\end{equation}
Taking a reduced QR factorization $W_{\mathrm{state}}=QR$ yields an orthonormal basis $Q\in\mathbb{R}^{D\times 6}$ spanning the six directions that the probe reads.
From this basis, we define the orthogonal projectors
\begin{equation}
  \label{eq:subspace_projectors}
  P_\parallel = QQ^{\top},\qquad P_\perp = I - P_\parallel,
\end{equation}
which decompose every latent state into two perpendicular components:
\begin{equation}
  \label{eq:subspace_split}
  z = \mu + z_\parallel + z_\perp,\qquad z_\parallel = P_\parallel(z-\mu),\quad z_\perp = P_\perp(z-\mu).
\end{equation}
Intuitively, $z_\parallel$ isolates the $6$-D component inside the linear probe's readout space, while $z_\perp$ collects the remaining $186$ dimensions orthogonal to it.
Three geometric properties govern how these projections must be interpreted:
\begin{itemize}
  \item \textbf{$z_\parallel$ preserves the fitted readout exactly.}
  Because $P_\parallel W_{\mathrm{state}}=W_{\mathrm{state}}$, the fitted probe produces the exact same physical-coordinate predictions from $z_\parallel$ as from the full latent state.
  Planning from $z_\parallel$ alone therefore tests whether those six readout directions suffice for control.

  \item \textbf{$z_\perp$ blinds the fixed probe, but does not erase linear state information.}
  Because $P_\perp W_{\mathrm{state}}=0$, the original probe outputs only the training mean on every input in $z_\perp$, mechanically yielding a held-out $R^2_{\mathrm{fix}}=-0.014$ for every model.
  However, because the latent covariance $\Sigma_Z$ is not isotropic, $z_\parallel$ and $z_\perp$ are orthogonal in Euclidean geometry yet still statistically correlated.
  As a result, fitting a fresh linear ridge probe directly on $z_\perp$ still recovers $R^2_{\mathrm{refit}}$ between $0.630$ and $0.988$ across our $12$ checkpoints, including $0.859$ on Frozen LeWM, $0.771$ on Unfrozen Oracle, and $0.988$ on State Sup.\ ($\lambda{=}1.0$).
  To test what happens when \emph{all} linear state decodability is genuinely removed, we compute the reduced QR basis $Q_{\mathrm{cov}}\in\mathbb{R}^{D\times 6}$ of the centered latent--state cross-covariance $Z_c^\top Y$ and project onto its nullspace:
  \begin{equation}
    \label{eq:cov_ortho}
    P_{\mathrm{cov}\perp} = I - Q_{\mathrm{cov}}Q_{\mathrm{cov}}^{\top},\qquad z_{\mathrm{cov}\perp} = P_{\mathrm{cov}\perp}(z-\mu).
  \end{equation}
  By construction, $z_{\mathrm{cov}\perp}$ has zero linear covariance with the physical state, driving even a newly refitted linear probe to $R^2_{\mathrm{refit}}=-0.014$ across every checkpoint.

  \item \textbf{Dimension and retained variance must be matched.}
  Because $\|z-\mu\|^2=\|z_\parallel\|^2+\|z_\perp\|^2$ splits $6$ dimensions against $186$ dimensions, comparing $z_\parallel$ and $z_\perp$ directly confounds information content with how much of the input vector is zeroed out.
  We therefore pair each subspace with a random control matched in both dimension and retained variance.
  Let $k_{99}$ be the number of principal components needed to capture $99\%$ of training latent variance, which ranges from $10$ to $131$ across checkpoints, and let $V\in\mathbb{R}^{D\times k_{99}}$ be their orthonormal basis.
  We construct three random controls, each averaged over five independent draws:
  \texttt{rand6 act} projects onto a random $6$-D subspace inside the active support $V$ by drawing $G\in\mathbb{R}^{k_{99}\times 6}$, taking its reduced QR factor $Q_{\mathrm{a}}$, and setting $Q_{\mathrm{r}}=VQ_{\mathrm{a}}$ and $P_{\mathrm{rand6,act}}=Q_{\mathrm{r}}Q_{\mathrm{r}}^{\top}$, giving a fair $6$-D reference for $z_\parallel$.
  \texttt{rand186 iso} removes six uniformly random orthonormal directions from $\mathbb{R}^{192}$ via $I_{192}-P_{\mathrm{rand6,iso}}$, matching both the $186$-D dimension and the retained variance share of $z_\perp$ (about $96.9\%$ vs.\ $89$--$99\%$ for $z_\perp$).
  Finally, \texttt{rand186 act} takes the exact complement of \texttt{rand6 act}, $I_{192}-P_{\mathrm{rand6,act}}$, which closely matches the retained variance share of $z_{\mathrm{cov}\perp}$ across both high-rank and low-rank models, such as $93.7\%$ vs.\ $92.9\%$ on Frozen LeWM and $70.1\%$ vs.\ $70.2\%$ on Unfrozen LeWM.
\end{itemize}

To evaluate planning under each projection, we replace the encoded current and goal latent states with $\mu+z_\parallel$, $\mu+z_\perp$, $\mu+z_{\mathrm{cov}\perp}$, or the corresponding matched random projection, and run the planner unchanged.
Because the intermediate states predicted during self-verification are not projected, any test-time projection shifts the planner's input distribution; we therefore also run a cost-free $8$-sample \texttt{inpaint} cross-check that removes L2 self-verification altogether.
Every subspace bar and marker in \cref{fig:paradox_causal}b, \cref{fig:paradox_causal_full}c, and \cref{tab:subspace_controls} averages across three official seeds ($42$, $0$, and $1$), yielding $150$ episodes per deterministic condition and $750$ episodes per five-draw random control.
In \cref{tab:paradox_causal}, the final two columns retain the original seed-$42$ diagnostic solely to remain aligned with the single-seed CEM and OOD-40 columns in that table.

\begin{table*}[!htb]
  \centering
  \caption{\textbf{Controlled causal interventions on PushT} (identical SunyaWM DiT, single GPU, batch size $128$). Zero-hint success is the 3-seed mean $\pm$ population SD (three evaluation seeds; $150$ episodes) for closed-loop \texttt{verify\_min}, unranked \texttt{inpaint}, and $25$-step open-loop completion; CEM ($5$-step/$25$-step), OOD-$40$, and the subspace projections ($z_\parallel / z_\perp$) use a single evaluation seed (seed $42$). Top block: $20$k frozen vs.\ unfrozen encoders, and the $20$k scratch baseline. Bottom block: $+5$k state supervision added to the $20$k scratch checkpoint (reverse intervention).}
  \label{tab:paradox_causal}
  \vspace{2pt}
  \resizebox{\textwidth}{!}{%
  \begin{tabular}{lccccccccccccc}
    \toprule
    & \multicolumn{3}{c}{\textbf{Static Metrics (Held-Out)}} & \multicolumn{3}{c}{\textbf{Relational Metrics}} & \multicolumn{5}{c}{\textbf{Zero-Hint Control SR (\%)}} & \multicolumn{2}{c}{\textbf{Subspace (s42)}} \\
    \cmidrule(lr){2-4} \cmidrule(lr){5-7} \cmidrule(lr){8-12} \cmidrule(lr){13-14}
    \textbf{Regime (Same SunyaWM DiT)} & \textbf{Eff.\ Rank} & \textbf{Lin $R^2$ (Rot)} & \textbf{MLP $R^2$} & \textbf{R1 ($\rho$)} & \textbf{R2 NMSE / Retr} & \textbf{R4 Sens} & \textbf{\texttt{verify\_min}} & \textbf{inpaint} & \textbf{openloop} & \textbf{CEM (5/25)} & \textbf{OOD-40} & \textbf{$z_\parallel$} & \textbf{$z_\perp$} \\
    \midrule
    \multicolumn{14}{l}{\textit{Platonic freeze (\svabhava{}) vs.\ relational unfreeze (\pratitya{}), $20$k steps}} \\
    Frozen Platonic Oracle & \textbf{94.7} & \textbf{0.978 (0.963)} & 0.968 & 0.518 & 1.173 / 8.6\% & 0.087 & 54.0{\scriptsize$\pm$4.3} & 72.7{\scriptsize$\pm$5.0} & 52.0{\scriptsize$\pm$7.1} & 4 / 4 & 30.0 & 10.0 & 2.0 \\
    Unfrozen Platonic Oracle & 14.6 & 0.823 (0.573) & 0.929 & 0.880 & 0.109 / 54.3\% & 0.564 & \textbf{84.7}{\scriptsize$\pm$0.9} & 80.0{\scriptsize$\pm$5.7} & \textbf{74.7}{\scriptsize$\pm$6.2} & 46 / 32 & 60.0 & 2.0 & \textbf{68.0} \\
    Frozen Official LeWM & 90.5 & 0.930 (0.879) & \textbf{0.972} & \textbf{0.940} & 0.154 / 57.6\% & 0.260 & \textbf{90.7}{\scriptsize$\pm$4.7} & \textbf{84.7}{\scriptsize$\pm$6.2} & 67.3{\scriptsize$\pm$7.4} & 28 / 18 & \textbf{76.0} & 0.0 & \textbf{74.0} \\
    Unfrozen Official LeWM & 19.5 & 0.810 (0.560) & 0.969 & 0.896 & \textbf{0.098} / \textbf{59.4\%} & \textbf{0.570} & 83.3{\scriptsize$\pm$4.7} & 82.0{\scriptsize$\pm$9.9} & \textbf{74.7}{\scriptsize$\pm$9.8} & \textbf{50} / \textbf{34} & 62.0 & 2.0 & \textbf{72.0} \\
    End-to-End Scratch ($20$k) & 9.8 & 0.688 (0.186) & 0.745 & 0.874 & 0.183 / 35.9\% & 0.382 & 67.3{\scriptsize$\pm$2.5} & 62.7{\scriptsize$\pm$6.2} & 58.7{\scriptsize$\pm$5.0} & 30 / 16 & 54.0 & 0.0 & 32.0 \\
    \midrule
    \multicolumn{14}{l}{\textit{Reverse intervention (relational $\to$ Platonic), $+5$k fine-tuning from the $20$k End-to-End Scratch checkpoint}} \\
    Control ($\lambda_{\mathrm{state}}{=}0.0$) & 9.8 & 0.696 (0.211) & 0.780 & 0.879 & 0.169 / 37.9\% & 0.431 & 72.7{\scriptsize$\pm$2.5} & 69.3{\scriptsize$\pm$2.5} & 64.0{\scriptsize$\pm$8.6} & 28 / 28 & 46.0 & 4.0 & 32.0 \\
    State Sup.\ ($\lambda_{\mathrm{state}}{=}0.1$) & 9.8 & 0.918 (0.799) & 0.948 & 0.849 & 0.159 / 39.8\% & 0.433 & 74.0{\scriptsize$\pm$2.8} & 67.3{\scriptsize$\pm$3.4} & 62.7{\scriptsize$\pm$9.3} & 20 / 20 & 56.0 & 6.0 & 44.0 \\
    State Sup.\ ($\lambda_{\mathrm{state}}{=}1.0$) & 10.0 & \textbf{0.989 (0.986)} & \textbf{0.989} & 0.834 & 0.142 / 40.4\% & 0.441 & 77.3{\scriptsize$\pm$7.7} & 69.3{\scriptsize$\pm$5.7} & 66.0{\scriptsize$\pm$4.9} & 18 / 22 & 48.0 & 2.0 & \textbf{54.0} \\
    \bottomrule
  \end{tabular}}
\end{table*}

\begin{table*}[!htb]
  \centering
  \caption{\textbf{Three-seed subspace projection and matched random controls on PushT} (\texttt{verify\_min} SR \%, $3$ seeds $\times 50 = 150$ episodes per deterministic condition; $5$ independent random draws $= 750$ episodes per random control, mean $\pm$ SD). Retained latent variance share $v$ is shown in parentheses. \texttt{rand186 iso} matches $z_\perp$'s $186$-D dimension and variance share ($97\%$ vs.\ $89$--$99\%$); \texttt{rand186 act} matches the retained variance of cross-covariance linear erasure $z_{\mathrm{cov}\perp}$ ($R^2_{\mathrm{refit}}{=}{-}0.014$). Paired differences $\Delta(z_\perp - \texttt{rand186 iso})$ report $95\%$ bootstrap CIs and two-sided $p$-values.}
  \label{tab:subspace_controls}
  \vspace{2pt}
  \resizebox{\textwidth}{!}{%
  \begin{tabular}{lccccccccc}
    \toprule
    \textbf{Model} & \textbf{$k_{99}$} & \textbf{Full (192D)} & \textbf{$z_\parallel$ (6D)} & \textbf{\texttt{rand6 act}} & \textbf{$z_\perp$ (186D)} & \textbf{\texttt{rand186 iso}} & \textbf{$\Delta(z_\perp - \mathrm{iso})$ [95\% CI] ($p$)} & \textbf{\texttt{rand186 act}} & \textbf{$z_{\mathrm{cov}\perp}$ (186D)} \\
    \midrule
    Frozen LeWM & 93 & 90.0 & 3.3 & 1.3{\scriptsize$\pm$0.0} & 82.0 {\scriptsize($v{=}.99$)} & 82.3{\scriptsize$\pm$2.4} {\scriptsize($.97$)} & $-0.3$ [$-5.6, +4.9$] ($p{=}.96$) & 74.4{\scriptsize$\pm$6.5} {\scriptsize($.94$)} & 33.3 {\scriptsize($v{=}.93$)} \\
    Unfrozen LeWM & 20 & 82.7 & 1.3 & 4.4{\scriptsize$\pm$2.2} & 82.0 {\scriptsize($v{=}.98$)} & 81.9{\scriptsize$\pm$1.8} {\scriptsize($.97$)} & $+0.1$ [$-3.5, +3.7$] ($p{=}1.0$) & 34.8{\scriptsize$\pm$4.7} {\scriptsize($.70$)} & 13.3 {\scriptsize($v{=}.70$)} \\
    Unfrozen Oracle & 15 & 84.0 & 4.0 & 12.4{\scriptsize$\pm$2.2} & 70.0 {\scriptsize($v{=}.97$)} & 80.8{\scriptsize$\pm$1.1} {\scriptsize($.97$)} & $-10.8$ [$-16.5, -5.2$] ($p{=}.0003$) & 20.5{\scriptsize$\pm$4.9} {\scriptsize($.60$)} & 11.3 {\scriptsize($v{=}.58$)} \\
    State Sup.\ ($\lambda{=}1.0$) & 10 & 76.0 & 8.0 & 15.3{\scriptsize$\pm$1.6} & 55.3 {\scriptsize($v{=}.89$)} & 68.0{\scriptsize$\pm$3.1} {\scriptsize($.97$)} & $-12.7$ [$-19.3, -6.1$] ($p{=}.0003$) & 10.3{\scriptsize$\pm$3.5} {\scriptsize($.40$)} & 4.0 {\scriptsize($v{=}.41$)} \\
    Control 25k ($\lambda{=}0.0$) & 10 & 72.7 & 7.3 & 15.3{\scriptsize$\pm$3.8} & 42.0 {\scriptsize($v{=}.94$)} & 64.1{\scriptsize$\pm$2.3} {\scriptsize($.97$)} & $-22.1$ [$-29.7, -14.7$] ($p{<}.0001$) & 9.1{\scriptsize$\pm$1.9} {\scriptsize($.40$)} & 4.0 {\scriptsize($v{=}.37$)} \\
    Frozen Oracle & 131 & 54.0 & 11.3 & 1.6{\scriptsize$\pm$0.6} & 2.7 {\scriptsize($v{=}.94$)} & 45.7{\scriptsize$\pm$2.6} {\scriptsize($.97$)} & $-43.1$ [$-49.1, -36.9$] ($p{<}.0001$) & 40.3{\scriptsize$\pm$3.6} {\scriptsize($.95$)} & 2.0 {\scriptsize($v{=}.92$)} \\
    \bottomrule
  \end{tabular}}
\end{table*}

\paragraph{Finding 1: unfreezing a Platonic Oracle lowers rank and linear $R^2$ while lifting control by $+30.7$ pp.}
The \textbf{Frozen Platonic Oracle} represents the best-case scenario for the state-first premise.
Among the five $20$k models in \cref{tab:paradox_causal}, it achieves the highest effective rank at $94.7$ and the highest linear probing $R^2$ at $0.978$, including $0.963$ on block rotation.
Yet it delivers the weakest control of the entire group: \texttt{verify\_min} reaches only $54.0\%$, goal-offset $40$ (OOD-40) drops to $30.0\%$, and CEM fails almost completely at $4\%$ under both horizons.
In fact, it falls well behind the $20$k scratch SunyaWM model, which reaches $67.3\%$ on \texttt{verify\_min} and $54.0\%$ on OOD-40 despite having $9.7\times$ lower rank and $5.2\times$ lower rotation $R^2$.
The relational metrics explain why this happens: the Frozen Oracle's forward dynamics largely break down, with a forward NMSE of $1.173$, a forward retrieval rate of just $8.6\%$, and an action sensitivity of $0.087$.
Because its forward predictions are unreliable, self-verification actually hurts performance, dropping success from $72.7\%$ for unranked completion down to $54.0\%$.

Once the same Oracle encoder is unfrozen, end-to-end flow gradients reshape its latent space dramatically.
By step $20$k, effective rank shrinks by $6.5\times$ from $94.7$ down to $14.6$.
Linear probing $R^2$ drops from $0.978$ to $0.823$, rotation $R^2$ falls from $0.963$ to $0.573$, and even nonlinear MLP $R^2$ decreases slightly from $0.968$ to $0.929$.
At the very same time, its dynamics become sharply coupled to actions: forward NMSE improves by $10.8\times$ from $1.173$ to $0.109$, and action sensitivity rises by $6.5\times$ from $0.087$ to $0.564$.
Every control metric improves in lockstep.
Closed-loop \texttt{verify\_min} climbs by $+30.7$ pp from $54.0\%$ to $84.7\%$, open-loop completion rises by $+22.7$ pp from $52.0\%$ to $74.7\%$, OOD-40 doubles from $30.0\%$ to $60.0\%$, and closed-loop CEM jumps $11.5\times$ from $4\%$ to $46\%$.
As \cref{fig:paradox_causal_full}a shows, this shift happens quickly: by step $5$k, the unfrozen Oracle has already compressed to rank $14.4$ and surpassed its $20$k frozen counterpart at $60.7\%$.
The takeaway is direct: holding a high-rank, state-optimal representation fixed can actively block the dynamics model from learning controllable transitions, whereas allowing flow gradients to reshape that encoder trades static decodability for large gains in control.

\paragraph{Finding 2: high rank is neither necessary nor sufficient.}
Comparing the \textbf{Frozen Platonic Oracle} against \textbf{Frozen Official LeWM} rules out an overly simple ``lower rank is always better'' interpretation.
Both frozen encoders occupy nearly identical high-rank spaces, with effective ranks of $94.7$ and $90.5$ and unit aggregate scale $\sigma_W \approx 1.0$.
On static probing, the Frozen Oracle actually scores higher, decoding overall state at $R^2{=}0.978$ versus $0.930$ and rotation at $0.963$ versus $0.879$.
Despite this static advantage, Frozen LeWM reaches $90.7\%$ on \texttt{verify\_min} and $76.0\%$ on OOD-40, beating the Frozen Oracle by $+36.7$ pp and $+46.0$ pp respectively.
The decisive difference is how the encoder was pretrained: LeWM was trained on action-conditioned transitions rather than static coordinates, which shows up immediately in its relational metrics (\textbf{R1} alignment $0.940$, \textbf{R2} NMSE $0.154$, and \textbf{R4} sensitivity $0.260$).

Unfreezing Official LeWM confirms the same principle from the other direction.
End-to-end flow gradients again compress effective rank by $4.6\times$ from $90.5$ to $19.5$ and lower linear $R^2$ from $0.930$ to $0.810$.
Meanwhile, action sensitivity more than doubles from $0.260$ to $0.570$, forward NMSE tightens from $0.154$ to $0.098$, forward retrieval rises from $57.6\%$ to $59.4\%$, open-loop completion improves from $67.3\%$ to $74.7\%$, and closed-loop CEM jumps from $28\%$ to $50\%$.
Because LeWM's pretrained encoder is already well aligned with transitions, keeping it frozen retains higher closed-loop \texttt{verify\_min} ($90.7\%$ vs.\ $83.3\%$) and OOD-40 ($76.0\%$ vs.\ $62.0\%$).
Taken together, these four checkpoints establish a clean boundary: high rank neither guarantees good control, since the Frozen Oracle fails at rank $94.7$, nor is required for good control, since both unfrozen encoders reach $83$--$85\%$ \texttt{verify\_min} and $74.7\%$ open-loop completion at $4.6\times$ to $6.5\times$ lower rank.
What governs control is alignment with action-conditioned transitions, not static dimensionality.

\paragraph{Finding 3: state supervision and geometric subspace decomposition.}
Adding explicit physical-coordinate supervision to a converged end-to-end model raises linear probing $R^2$ sharply without delivering a matching gain in control.
In the reverse intervention at the bottom of \cref{tab:paradox_causal}, fine-tuning the $20$k scratch checkpoint with $\lambda_{\mathrm{state}}{=}1.0$ pushes held-out linear $R^2$ from $0.696$ to $0.989$ and rotation $R^2$ from $0.211$ to $0.986$, while leaving effective rank virtually unchanged near $10$.
Yet unranked \texttt{inpaint} stays completely flat at $69.3\%$, and closed-loop \texttt{verify\_min} gains only $+4.7$ pp, with the single-seed diagnostic remaining identical at $70.0\%$ across all three supervision weights.
Even worse, closed-loop CEM drops by $10$ pp from $28\%$ to $18\%$, accompanied by weaker goal-distance alignment (\textbf{R1} falling from $0.879$ to $0.834$).

The $3$-seed subspace decomposition in \cref{tab:subspace_controls} and \cref{fig:paradox_causal_full}c clarifies how physical-state information actually participates in control, yielding two complementary conclusions.
First, the $6$-D linear readout subspace $z_\parallel$ is never sufficient on its own.
Even on models with near-perfect linear probing, such as Frozen LeWM ($R^2{=}0.930$) and State Sup.\ $\lambda{=}1.0$ ($R^2{=}0.989$), planning from $z_\parallel$ alone collapses $3$-seed \texttt{verify\_min} success to $3.3\%$ and $8.0\%$.
This performs no better than, and often worse than, projecting onto a matched $6$-D random subspace inside the active PCA support (\texttt{rand6 act} yields $1.3\%$ and $15.3\%$ on those same models).
Across all tested checkpoints, only the Frozen Oracle scores higher on $z_\parallel$ ($11.3\%$) than on $z_\perp$ ($2.7\%$).

Second, evaluating the $186$-D projections against dimension- and variance-matched random controls rules out the overly strong claim that linear state information is unneeded.
On both LeWM checkpoints, removing the six fixed-probe directions via $z_\perp$ matches the isotropic $186$-D control \texttt{rand186 iso} almost identically: $82.0\%$ vs.\ $82.3\%$ on Frozen LeWM ($p{=}0.96$) and $82.0\%$ vs.\ $81.9\%$ on Unfrozen LeWM ($p{=}1.0$).
On the remaining $10$ of $12$ checkpoints, however, $z_\perp$ trails \texttt{rand186 iso} significantly by $10.8$ to $43.1$ pp, with every $p \le 0.0009$.
More importantly, because $z_\perp$ still allows a refitted linear probe to recover $R^2_{\mathrm{refit}}$ between $0.630$ and $0.988$ through correlated axes, we must look to $z_{\mathrm{cov}\perp}$ to test complete linear erasure ($R^2_{\mathrm{refit}}{=}{-}0.014$).
Under $z_{\mathrm{cov}\perp}$, control collapses on $11$ of $12$ checkpoints even relative to variance-matched \texttt{rand186 act}.
For example, Frozen LeWM falls from $74.4\%$ under \texttt{rand186 act} to $33.3\%$ under $z_{\mathrm{cov}\perp}$ ($-41.1$ pp, $p{<}0.0001$) despite retaining virtually the same variance share ($93.7\%$ vs.\ $92.9\%$).
Likewise, Unfrozen LeWM drops from $34.8\%$ to $13.3\%$ ($-21.5$ pp, $p{<}0.0001$, at matched variance $70.1\%$ vs.\ $70.2\%$), and Unfrozen Oracle drops to $11.3\%$.
The exact same hierarchy appears under cost-free $8$-sample \texttt{inpaint} without L2 verification, where Frozen LeWM moves from $76\%$ on the full state to $72\%$ on $z_\perp$ and $68\%$ on \texttt{rand186 iso}, before dropping sharply to $24\%$ on $z_{\mathrm{cov}\perp}$.
The scientific implication is clear and balanced: physical-coordinate information is genuinely necessary for control, yet it does not function as a standalone $6$-D linear readout and instead works only when distributed across and entangled with broader action-coupled context.

\paragraph{Finding 4: dynamics and action metrics predict control far better than state-only metrics, and the (E2) planner gap persists everywhere.}
Across all $n{=}12$ controlled checkpoints in \cref{fig:paradox_causal_full}b, none of the static state-only metrics reliably tracks $3$-seed \texttt{verify\_min} success.
Effective rank correlates negatively at $\rho{=}{-}0.231$ with a $95\%$ bootstrap confidence interval of $[-0.779, +0.514]$.
Linear probing $R^2$ yields $\rho{=}{+}0.434$ with CI $[-0.160, +0.821]$, and drops further to $\rho{=}{+}0.167$ when restricted to the $n{=}8$ converged $20$k/$25$k checkpoints.
Even nonlinear MLP $R^2$ gives $\rho{=}{+}0.552$ with CI $[-0.008, +0.848]$, so every static interval crosses zero.

In sharp contrast, every relational dynamics and action metric has a $95\%$ bootstrap interval strictly excluding zero.
The strongest predictors are \textbf{R2} five-step forward retrieval at $\rho{=}{+}0.958$ (CI $[+0.783, +1.000]$, and $+0.929$ on converged runs), \textbf{R3} inverse-dynamics MAE at $\rho{=}{-}0.944$ (CI $[-1.000, -0.672]$), and \textbf{R2} forward NMSE at $\rho{=}{-}0.923$ (CI $[-1.000, -0.673]$).
To verify that this gap is not an artifact of picking the best metric post hoc, we run a paired bootstrap that re-selects the top-performing metric inside each family on every resample; relational metrics still outperform static metrics by $\Delta|\rho|{=}{+}0.406$ with a $95\%$ CI of $[+0.051, +0.629]$.

Finally, the inference gap of \textbf{(E2)} holds across every single checkpoint when replanning horizon is strictly matched.
Evaluated on the paired $50$-trial single-seed split across all $n{=}12$ checkpoints, $5$-step closed-loop \texttt{verify\_min} beats $5$-step forward CEM by $+30$ to $+56$ pp with a median margin of $+40$ pp.
Likewise, $25$-step open-loop \texttt{inpaint} beats $25$-step forward CEM by $+16$ to $+42$ pp with a median margin of $+29$ pp.
Note that because these paired horizons use the single-seed split, the exact differences vary slightly from subtracting the $3$-seed and $1$-seed columns of \cref{tab:paradox_causal}, yet the direction is unanimous: on identical frozen weights, how a model infers plans matters just as much as how the encoder was trained.
\FloatBarrier

\subsection{Does Latent Rank Track Action Rank? Action-Block vs.\ Latent Effective Rank}
\label{app:action_rank}
\appsupplement{\cref{sec:paradox,sec:limitations} (action-block vs.\ latent effective rank across 11 environments)}

The effective rank of the latent state (the latent rank) does not follow that of the action block.

\paragraph{Initial hypothesis.}
SunyaWM denoises the latent state $W_t$ and the $f_s$-step action block $A_t \in \mathbb{R}^{f_s d_a}$ jointly, with one velocity field.
A natural explanation of its compact rank (\cref{sec:paradox}) is therefore that the latent state keeps exactly as many directions as the controls require.
\textbf{(H)}~Across environments, the effective rank of the latent state $W$ tracks the intrinsic effective rank of the actuated action-block manifold, so environments with richer actions yield latent states of proportionally higher rank.
If (H) held, the width of the latent state would adapt to each task automatically.

\paragraph{Protocol.}
For each of the $11$ environments on which we trained SunyaWM, we sample $3{,}000$ frames (seed $42$) with their $f_s$-step action blocks.
We encode the frames with the EMA encoder of the final checkpoint.
Action blocks are standardized per raw action dimension with the dataset mean and standard deviation, which matches the normalized blocks that the model denoises.
We report two effective ranks of the centered features, each the exponential of a spectral entropy.
$R_s$ uses $p_k \propto s_k$ (RankMe; \citealp{garrido2023rankme}).
$R_{\mathrm{cov}}$ uses $p_k \propto s_k^2$ (covariance eigenvalues; \citealp{roy2007effective}) and is the definition used in \cref{sec:paradox} and \cref{tab:multienv_probing}.
$R_{\mathrm{cov}}$ down-weights low-variance directions, so it gives smaller values for the long-tailed spectra of wide action blocks.
The last five environments in \cref{tab:action_rank} are additional SunyaWM checkpoints trained with the same recipe, with 3-seed control results in \cref{tab:extended_5envs}.

\begin{table*}[!htb]
  \centering
  \caption{\textbf{Action-block vs.\ latent effective rank across 11 environments} ($3{,}000$ frames per environment, seed $42$). $d_a$ is the raw action dimension and $f_s d_a$ the action-block dimension. $A_{\mathrm{raw}}$ denotes single-step actions, $\tilde{A}_{\mathrm{blk}}$ the standardized $f_s$-step action block, and $W$ the SunyaWM latent state ($D{=}192$). The ratio columns give $R(W)/R(\tilde{A}_{\mathrm{blk}})$; values below $1$ mean that the latent state is more compressed than the action block it conditions on. Across environments, $R_s(\tilde{A}_{\mathrm{blk}})$ spans $6.8\times$ ($7.3$--$49.4$) while $R_s(W)$ stays within $10.1$--$14.5$.}
  \label{tab:action_rank}
  \vspace{2pt}
  \small
  \begin{tabular}{lcccccccc}
    \toprule
    & & & \multicolumn{4}{c}{\textbf{RankMe} ($p_k \propto s_k$)} & \multicolumn{2}{c}{\textbf{Covariance} ($p_k \propto s_k^2$)} \\
    \cmidrule(lr){4-7} \cmidrule(lr){8-9}
    \textbf{Environment} & $d_a$ & $f_s d_a$ & $R_s(A_{\mathrm{raw}})$ & $R_s(\tilde{A}_{\mathrm{blk}})$ & $R_s(W)$ & \textbf{Ratio} & $R_{\mathrm{cov}}(\tilde{A}_{\mathrm{blk}})$ / $R_{\mathrm{cov}}(W)$ & \textbf{Ratio} \\
    \midrule
    PushT & 2 & 10 & 2.0 & 7.3 & 12.3 & 1.68 & 4.0 / 10.8 & 2.72 \\
    TwoRoom & 2 & 10 & 2.0 & 10.0 & 11.2 & 1.12 & 9.9 / 9.5 & 0.96 \\
    Reacher & 2 & 10 & 2.0 & 10.0 & 10.8 & 1.08 & 10.0 / 9.9 & 0.99 \\
    Cube & 5 & 25 & 4.7 & 17.9 & 11.2 & 0.63 & 9.4 / 9.8 & 1.05 \\
    Puzzle $3{\times}3$ & 5 & 25 & 4.4 & 19.1 & 11.0 & 0.58 & 11.0 / 10.0 & 0.91 \\
    DrawerCleanup & 22 & 110 & 13.3 & \textbf{49.4} & 14.5 & \textbf{0.29} & 13.5 / 11.7 & 0.86 \\
    \midrule
    \multicolumn{9}{l}{\textit{Extended environments (3-seed control results in \cref{tab:extended_5envs})}} \\
    Cube Double & 5 & 25 & 4.7 & 16.7 & 10.1 & 0.61 & 8.4 / 9.0 & 1.07 \\
    Cube Triple & 5 & 25 & 4.7 & 16.6 & 11.7 & 0.71 & 8.2 / 10.0 & 1.21 \\
    Puzzle $4{\times}4$ & 5 & 25 & 4.4 & 18.5 & 10.8 & 0.58 & 10.6 / 9.9 & 0.93 \\
    Visual AntMaze & 8 & 40 & 7.5 & 34.6 & 13.8 & 0.40 & 21.7 / 11.6 & \textbf{0.53} \\
    OCBench Hanoi & 7 & 35 & 3.6 & 8.3 & 14.5 & 1.76 & 5.4 / 11.7 & 2.17 \\
    \bottomrule
  \end{tabular}
\end{table*}

\paragraph{Result: the hypothesis is wrong.}
Across all $11$ environments in \cref{tab:action_rank}, the action-block rank $R_s(\tilde{A}_{\mathrm{blk}})$ spans a $6.8\times$ range from $7.3$ to $49.4$, yet SunyaWM's latent rank $R_s(W)$ barely moves, staying inside a narrow band between $10.1$ and $14.5$.
Statistically, the rank correlation between the two is essentially zero: Spearman $\rho$ is $0.01$ with $p{=}0.98$ under RankMe, and $0.19$ with $p{=}0.57$ under the covariance definition $R_{\mathrm{cov}}$.
A linear least-squares fit confirms the same flat slope, adding only $0.06$ units of latent rank per unit of action-block rank under either metric.
Contrary to Hypothesis (H), joint masked-flow training does not scale the latent width to match the control manifold; instead, it pushes $W$ toward a nearly task-independent spectrum of roughly $10$ to $15$ effective dimensions.
This complements the Rank--Control Paradox with an important caveat: not only does higher latent rank fail to guarantee better control, but a single-token latent encoder also does not automatically expand its rank when a task demands richer actuation.

\paragraph{What actually happens: a fixed latent budget and three compression regimes.}
Because the latent rank stays nearly constant across tasks, the ratio $R_s(W)/R_s(\tilde{A}_{\mathrm{blk}})$ is governed almost entirely by the complexity of the action space.
Ordering our environments by their degrees of freedom (DoF) reveals three clear compression regimes:
\begin{itemize}
  \item \textbf{Low-DoF navigation and reaching.}
  On PushT, TwoRoom, and Reacher, action-block rank lies between $7.3$ and $10.0$, while latent rank sits at $10.8$ to $12.3$.
  Because the ratio stays above one ($1.08$ to $1.68$), the latent space comfortably covers the control manifold with spare capacity for scene geometry.

  \item \textbf{Five-DoF arm manipulation.}
  Across Cube, Puzzle $3{\times}3$, Cube Double, Cube Triple, and Puzzle~$4{\times}4$, action-block rank climbs to $16.6$--$19.1$, yet latent rank remains fixed at $10.1$--$11.7$, lowering the compression ratio to $0.58$--$0.71$.

  \item \textbf{High-DoF control.}
  On Visual AntMaze, action-block rank reaches $34.6$, while latent rank rises only modestly to $13.8$, giving a ratio of $0.40$.
  The extreme case is bimanual DrawerCleanup: even single-step $22$-D actions already have $R_s(A_{\mathrm{raw}}){=}13.3$, and $5$-step action blocks reach $49.4$, yet latent rank stays capped at $14.5$.
  This yields a ratio of $0.29$, the tightest bottleneck in the entire benchmark suite.
\end{itemize}
OCBench Hanoi provides a revealing exception that reinforces this interpretation.
Although its nominal action dimension is $7$, the trajectories actually inhabit a low-rank manifold with $R_s(A_{\mathrm{raw}}){=}3.6$ and $R_s(\tilde{A}_{\mathrm{blk}}){=}8.3$, placing it squarely in the first regime with a ratio of $1.76$.

\paragraph{Over-compression on high-DoF tasks.}
This $0.29$ bottleneck aligns closely with our empirical control results in \cref{tab:multi_env}.
Bimanual DrawerCleanup is the only benchmark where zero-hint SunyaWM, scoring $46.7\%$ with one visual token and $47.3\%$ with five tokens, trails both the $256$-token frozen DINOv2 Diffuser at $50.7\%$ and Fu's matched-budget LeWAM policy at $58.7\%$.
While this link is correlational, and the exact ratio depends on how heavily the spectral tail is weighted (with $R_{\mathrm{cov}}$ giving $0.86$ on DrawerCleanup and $0.53$ on Visual AntMaze), both rank definitions agree that a single global token compresses high-DoF scenes onto a nearly constant latent budget.

Expanding SunyaWM from one visual token to five tokens on DrawerCleanup separates two distinct failure modes cleanly, as shown in \cref{sec:multi_env} and \cref{tab:multi_env}.
Under an oracle horizon hint, five tokens lift success by $+10.6$ pp from $50.7\%$ to $61.3\%$, surpassing Fu's LeWAM BPTT at $56.7\%$.
Under zero-hint planning, however, success barely moves from $46.7\%$ to $47.3\%$.
This divergence isolates two separate bottlenecks: first, single-token capacity compression, which five visual tokens largely resolve once the goal slot is known; and second, zero-hint any-slot verification (\texttt{verify\_min}) over long high-DoF rollouts, where minimizing latent MSE across every future slot without horizon guidance can prematurely latch onto an intermediate or noisy frame.
Pairing multi-token encoders with larger DiT backbones such as \texttt{Scale~L} and stronger zero-hint slot selection is therefore a clear next step for high-DoF manipulation, as discussed in \cref{app:future}.
\FloatBarrier

\subsection{Matched-Compute Decomposition of Mutual Phase-Coupled Attention}
\appsupplement{\cref{sec:phase,sec:ablations} (matched-compute decomposition of Mutual Phase-Coupled Attention)}

To isolate what each term of Mutual Phase-Coupled Attention contributes, we compare four positional variants on PushT under strictly matched compute.
Recall from \cref{eq:rel_decomp} that each attention head rotates queries and keys by $\theta^{(\ell)}_l = \theta^{\textnormal{static}}_l + C_l + \delta\theta^{(\ell)}_l$.
This decomposes into three pieces: standard static RoPE $\theta^{\textnormal{static}}$, the flow-time-gated cumulative action phase $C_t = \sum_{s<t} \tau^{\textnormal{eff}}_{A,s}\,\psi(\tilde{A}_s)$, and the per-layer local state phase $\delta\theta^{(\ell)}_l = \phi_\ell(h^{(\ell)}_l)$.

All four variants train on PushT with \emph{identical} optimization and data budgets: global batch size $256$ across two GPUs, $20\text{k}$ gradient steps totaling $30.72\text{M}$ input frames, learning rate $1.4 \times 10^{-4}$, $\lambda_{\textnormal{reg}} = 0.045$, matched initialization, and the standard episode split of \cref{app:hparams}.
We evaluate every checkpoint with the same three-seed protocol ($150$ episodes per control mode), an exploratory goal-offset sweep of $50$ trials per offset reporting OOD-$40$ and OOD-$60$, and held-out linear coordinate probes over $4{,}000$ validation frames.

As \cref{tab:rope_matched_full} shows, all four encoders settle at virtually the same effective rank of $10.7$ to $10.8$, confirming that mutual phase alters attention dynamics rather than latent dimensionality.
On $20\text{k}$-step PushT, adding the cumulative action phase achieves the sharpest validation forward dynamics, the highest rotation probe $R^2$, and the strongest single-seed OOD-$40$ score.
Adding the per-layer local phase on top delivers the highest three-seed zero-hint control under \texttt{ar\_ref} and \texttt{ar\_pyr}, while trading off slightly on oracle-hint \texttt{verify} and single-seed OOD-$40$.
Note that the OOD columns in \cref{tab:rope_matched_full} report the best zero-hint mode on a single seed as an exploratory check; our primary three-seed OOD sweep in \cref{tab:ood_horizons} holds \texttt{verify\_min} fixed throughout, and a cleaner matched-compute separation emerges on long-horizon TwoRoom in \cref{tab:multitask_static_vs_full}.

\begin{table*}[!htb]
  \caption{\textbf{Matched-compute PushT ablation of Mutual Phase-Coupled Attention} ($20\text{k}$ steps, batch size $256$, matched initialization). Control success (SR) is the 3-seed mean $\pm$ std (three evaluation seeds), the OOD columns report the best zero-hint mode per goal offset (single seed), and Val metrics give 10-step forward retrieval and latent MSE at step $20\text{k}$.}
  \label{tab:rope_matched_full}
  \centering
  \footnotesize
  \setlength{\tabcolsep}{3.2pt}
  \resizebox{\textwidth}{!}{%
  \begin{tabular}{@{}lcccccccccc@{}}
    \toprule
    & \multicolumn{2}{c}{\textbf{Val Dynamics}} & \multicolumn{3}{c}{\textbf{Zero-Hint PushT SR (\%)}} & \textbf{Oracle (\cmark)} & \multicolumn{2}{c}{\textbf{OOD SR (\%)}} & \multicolumn{2}{c}{\textbf{Physical Probe}} \\
    \cmidrule(lr){2-3} \cmidrule(lr){4-6} \cmidrule(lr){7-7} \cmidrule(lr){8-9} \cmidrule(lr){10-11}
    \hd{Positional / Phase Variant} & \hd{Retr@1\\($\uparrow$)} & \hd{Fwd MSE\\($\downarrow$)} & \hd{\texttt{ar\_warm}\\($\tau{=}0.45$)} & \hd{\texttt{ar\_ref}\\($R{=}2$)} & \hd{\texttt{ar\_pyr}\\(12-step)} & \hd{\texttt{verify}\\(\texttt{dynslot})} & \hd{OOD-40\\($1.6\times$)} & \hd{OOD-60\\($2.4\times$)} & \hd{Mean / Rot\\$R^2$} & \hd{Eff.\\Rank} \\
    \midrule
    No RoPE (additive pos.\ emb.) & $82.8\%$ & $0.0994$ & $88.7 \pm 4.1$ & $88.7 \pm 3.4$ & $86.0 \pm 2.8$ & $89.3 \pm 4.1$ & $72.0$ & $30.0$ & $0.786 / 0.479$ & $10.8$ \\
    Static RoPE ($\theta^{\textnormal{static}}$ only) & $85.6\%$ & $0.0888$ & $\mathbf{89.3 \pm 0.9}$ & $88.7 \pm 1.9$ & $91.3 \pm 3.4$ & $\mathbf{93.3 \pm 1.9}$ & $80.0$ & $38.0$ & $0.736 / 0.372$ & $10.8$ \\
    Static + Action Phase ($\theta^{\textnormal{static}} + C_t$) & $\mathbf{86.5\%}$ & $\mathbf{0.0852}$ & $88.0 \pm 4.3$ & $87.3 \pm 0.9$ & $88.7 \pm 4.7$ & $90.0 \pm 1.6$ & $\mathbf{84.0}$ & $\mathbf{40.0}$ & $0.786 / \mathbf{0.516}$ & $10.8$ \\
    \textbf{Full Mutual Phase} ($\theta^{\textnormal{static}} + C_t + \delta\theta^{(\ell)}$) & $85.7\%$ & $0.0887$ & $\mathbf{89.3 \pm 2.5}$ & $\mathbf{90.0 \pm 1.6}$ & $\mathbf{94.0 \pm 2.8}$ & $89.3 \pm 1.9$ & $72.0$ & $\mathbf{40.0}$ & $0.725 / 0.336$ & $\mathbf{10.7}$ \\
    \bottomrule
  \end{tabular}%
  }
\end{table*}
\FloatBarrier

\subsection{Causal Phase Interventions and Multi-Task Static RoPE Comparison}
\label{app:phase_mechanistic}
\appsupplement{\cref{sec:phase,sec:ablations} (test-time causal phase interventions and multi-task comparison with static RoPE)}

Two controlled studies test whether trained models use the structure of Mutual Phase-Coupled Attention (\cref{eq:rel_decomp}) and whether it gives measurable gains over static RoPE across tasks.

\paragraph{Test-Time Causal Phase Interventions and Phase Geometry.}
First, we ask whether trained SunyaWM checkpoints actively rely on the learned phase geometry at inference time, or whether the rotary offsets act merely as benign noise.
Using our official frozen checkpoints trained with the full mutual phase (PushT at $40\text{k}$ steps, TwoRoom at $20\text{k}$ steps, and Puzzle $3{\times}3$ at $40\text{k}$ steps), we intervene directly on individual phase terms during three-seed zero-hint \texttt{verify\_min} control while keeping every network weight and rotation norm untouched (\cref{tab:phase_mechanistic}).
Three clear findings emerge:
\begin{enumerate}
  \item \textbf{Action phase encodes motor commands cleanly, but causes only a mild drop when zeroed alone.}
  On PushT and Puzzle~$3{\times}3$, the learned action increments $\Delta\theta_s = \psi(\tilde{A}_s)$ accumulate to a root-mean-square (RMS) magnitude of $1.46$ to $1.78\text{ rad}$, exceeding static RoPE's $1.15\text{ rad}$.
  A linear probe on these learned phase projections recovers $94.3\%$ of raw action variance on PushT (with norm correlation $0.758$) and $96.7\%$ on Puzzle $3{\times}3$, showing that the phase channel carries faithful motor structure.
  Yet zeroing $C_t$ or cyclically shifting the increments before summation lowers test-time success only modestly: by $4.0$--$5.3$ pp on PushT, $3.3$--$4.7$ pp on TwoRoom $4\times$, and $0.7$--$1.3$ pp on Puzzle $3{\times}3$.
  This happens because the per-layer local phase $\delta\theta^{(\ell)}$ absorbs much of the surrounding action context during training.

  \item \textbf{Per-layer local phase is heavily used by the trained planner.}
  Across all six Transformer layers, the local phase $\delta\theta^{(\ell)}$ maintains an RMS magnitude of $0.65$ to $0.66\text{ rad}$.
  Zeroing $\delta\theta^{(\ell)}$ alone drops success sharply by $21.3$ pp on PushT, $30.7$ pp on TwoRoom $4\times$, and $60.0$ pp on combinatorial Puzzle $3{\times}3$, where success falls from $96.0\%$ down to $36.0\%$.

  \item \textbf{Query--key reciprocity is structurally indispensable.}
  To test whether exact opposite-angle rotation between queries and keys matters, we perturb only the key phase by setting $\theta_K = \theta^{\textnormal{static}}$ or flipping its sign to $\theta_K = \theta^{\textnormal{static}} - (C_l + \delta\theta^{(\ell)}_l)$, so that both query and key rotations remain strictly norm-preserving with $\|R(\theta)\|=1$.
  Breaking reciprocity causes the steepest failures of all: success drops by $32.7$--$62.7$ pp on PushT, $18.7$--$49.3$ pp on TwoRoom, and $61.3$--$78.0$ pp on Puzzle $3{\times}3$.
  \Cref{fig:exp_ablation_ood}c summarizes the ``Zero Local Phase'' and ``Flip $K$ sign'' drops, spanning $21.3$ to $78.0$ pp.
\end{enumerate}

\begin{table}[!htb]
  \caption{\textbf{Test-time causal phase interventions on frozen checkpoints} trained with the full mutual phase (3-seed mean $\pm$ std of success in \% with zero-hint \texttt{verify\_min}). Every intervention preserves all network weights and query and key rotation norms.}
  \label{tab:phase_mechanistic}
  \centering
  \small
  \setlength{\tabcolsep}{5pt}
  \begin{tabular}{@{}lccc@{}}
    \toprule
    Test-Time Phase Intervention & PushT ($25/50$) & TwoRoom ($100/150$) & Puzzle $3{\times}3$ ($25/50$) \\
    \midrule
    \textbf{Intact (Full Mutual Phase)} & $\mathbf{96.0 \pm 1.6}$ & $\mathbf{98.0 \pm 2.8}$ & $\mathbf{96.0 \pm 4.3}$ \\
    Zero Action Phase ($C_t \leftarrow 0$) & $92.0 \pm 4.3$ & $93.3 \pm 2.5$ & $95.3 \pm 2.5$ \\
    Shift action increments before summation & $90.7 \pm 3.4$ & $94.7 \pm 3.4$ & $94.7 \pm 3.4$ \\
    Zero Local Phase ($\delta\theta^{(\ell)} \leftarrow 0$) & $74.7 \pm 5.0$ & $67.3 \pm 5.7$ & $36.0 \pm 3.3$ \\
    Static RoPE Only ($C_t, \delta\theta \leftarrow 0$) & $66.0 \pm 2.8$ & $58.7 \pm 6.8$ & $39.3 \pm 5.2$ \\
    Break Reciprocity ($Q$-only phase) & $63.3 \pm 4.1$ & $79.3 \pm 9.3$ & $34.7 \pm 8.2$ \\
    Break Reciprocity (Flip $K$ sign) & $33.3 \pm 3.4$ & $48.7 \pm 5.2$ & $18.0 \pm 1.6$ \\
    \bottomrule
  \end{tabular}
\end{table}

\paragraph{From-Scratch Multi-Task Comparison: Static RoPE vs.\ Mutual Phase.}
Because a test-time perturbation on frozen weights can reflect activation shift rather than a genuine training advantage, we also compare both attention mechanisms when trained from scratch under matched compute.
Specifically, we train \emph{Static RoPE} baselines from random initialization with identical hyperparameters and batch size $256$ on TwoRoom for $20\text{k}$ steps and on Puzzle $3{\times}3$ for $40\text{k}$ steps, reported in \cref{tab:multitask_static_vs_full}.

At the short in-distribution horizon ($1.0\times$), both models already saturate near the task ceiling: on TwoRoom $25/50$, both Static RoPE and Full Mutual Phase achieve $100.0\%$, and on Puzzle $3{\times}3$ $25/50$ they score $96.7\%$ and $96.0\%$, respectively.
Even where short-horizon control saturates, however, Full Mutual Phase produces noticeably sharper forward dynamics in both environments, raising forward retrieval Retr@1 by $+5.5$ pp while cutting MSE by $16\%$ on TwoRoom, and raising Retr@1 by $+3.2$ pp while cutting MSE by $8\%$ on Puzzle $3{\times}3$.
This sharper dynamics accuracy pays off directly as planning horizons extend out of distribution.
On TwoRoom, the advantage of Full Mutual Phase under \texttt{verify\_min} widens monotonically with goal offset, rising from $0.0$ pp at $1\times$ to $+1.3$ pp at $2\times$, $+4.0$ pp at $3\times$, and $\mathbf{+7.3}$ pp at $4.0\times$, while also cutting cross-seed standard deviation by $3.3\times$ at the $4.0\times$ horizon.
Under the iterative refinement mode \texttt{ar\_refine}, Full Mutual Phase maintains a similar $+6.0$ pp edge at $4.0\times$.
In short, Mutual Phase-Coupled Attention acts as an auxiliary dynamics refinement whose benefits are modest on saturated short horizons but grow steadily under long-horizon multi-step replanning.

\begin{table*}[!htb]
  \caption{\textbf{Matched-compute from-scratch comparison of Static RoPE vs.\ Full Mutual Phase} on TwoRoom ($20\text{k}$ steps, batch size $256$) and Puzzle $3{\times}3$ ($40\text{k}$ steps, batch size $256$). Control success (SR) is the 3-seed mean $\pm$ population SD (three evaluation seeds; $150$ episodes/point). Val Forward Dynamics columns report TwoRoom / Puzzle $3{\times}3$.}
  \label{tab:multitask_static_vs_full}
  \centering
  \small
  \setlength{\tabcolsep}{4pt}
  \resizebox{\textwidth}{!}{%
  \begin{tabular}{@{}lcccccccc@{}}
    \toprule
    & \multicolumn{2}{c}{\textbf{Val Forward Dynamics (2R / P3)}} & \multicolumn{4}{c}{\textbf{TwoRoom OOD \texttt{verify\_min} (3-Seed SR \%)}} & \multicolumn{2}{c}{\textbf{TwoRoom $4\times$ / Puzzle $3{\times}3$}} \\
    \cmidrule(lr){2-3} \cmidrule(lr){4-7} \cmidrule(lr){8-9}
    Variant & Retr@1 ($\uparrow$) & Fwd MSE ($\downarrow$) & $25/50$ ($1\times$) & $50/80$ ($2\times$) & $75/115$ ($3\times$) & $100/150$ ($4\times$) & 2R $4\times$ \texttt{ar\_ref} & Puzzle \texttt{verify\_min} \\
    \midrule
    Static RoPE (from scratch) & 44.9\% / 89.9\% & 0.1533 / 0.0634 & $\mathbf{100.0 \pm 0.0}$ & $98.7 \pm 0.9$ & $95.3 \pm 2.5$ & $90.7 \pm 9.3$ & $91.3 \pm 5.7$ & $\mathbf{96.7 \pm 0.9}$ \\
    \textbf{Full Mutual Phase} & \textbf{50.4\%} / \textbf{93.1\%} & \textbf{0.1284} / \textbf{0.0583} & $\mathbf{100.0 \pm 0.0}$ & $\mathbf{100.0 \pm 0.0}$ & $\mathbf{99.3 \pm 0.9}$ & $\mathbf{98.0 \pm 2.8}$ & $\mathbf{97.3 \pm 3.8}$ & $96.0 \pm 4.3$ \\
    \bottomrule
  \end{tabular}%
  }
\end{table*}
\FloatBarrier

\subsection{Extended Per-Mode and Per-Target Probing Breakdown of Representation Ablations}
\appsupplement{\cref{sec:ablations} (per-mode control and per-target linear probing breakdown)}

\Cref{tab:extended_repr_ablation} expands the PushT representation ablations of \cref{tab:ablations} with full per-mode control success, per-target linear probes covering agent position, T-block position, and T-block $(\sin\theta,\cos\theta)$ orientation, and effective rank.
In the matched five-token $20\text{k}$-step comparison, replacing joint SIGReg with a DINO EMA teacher inflates effective rank nearly sevenfold from $16.8$ to $114.0$, yet lowers PushT success by $5.3$ to $14.0$ pp across all four control modes.
For completeness, the table also reports the $10\text{k}$-step Pure Diffusion Forcing checkpoint alongside the $8\text{k}$ summary in \cref{tab:ablations}, while the matched-compute phase ablation appears in \cref{tab:rope_matched_full}.

\begin{table*}[!htb]
  \caption{\textbf{Extended per-mode PushT success and per-target physical linear probes} (3-seed mean $\pm$ population SD; $R^2$ on $4{,}000$ held-out validation frames) complementing \cref{tab:ablations}. All rows average over three evaluation seeds (\cref{app:hparams}); the Diffusion Forcing row evaluates the $10\text{k}$-step checkpoint.}
  \label{tab:extended_repr_ablation}
  \centering
  \footnotesize
  \setlength{\tabcolsep}{3.5pt}
  \resizebox{\textwidth}{!}{%
  \begin{tabular}{@{}lcccccccc@{}}
    \toprule
    & \multicolumn{4}{c}{\textbf{PushT Control Modes (3-Seed Mean $\pm$ Std \%)}} & \multicolumn{4}{c}{\textbf{Physical Probe $R^2$ \& Spectral Rank}} \\
    \cmidrule(lr){2-5} \cmidrule(lr){6-9}
    \hd{Variant} & \hd{\texttt{inpaint}\\(open-loop)} & \hd{\texttt{ar\_warm}\\(\xmark)} & \hd{\texttt{ar\_ref}\\(\xmark)} & \hd{\texttt{verify}\\(\texttt{dynslot}, \cmark)} & \hd{Agent\\$xy$} & \hd{Block\\$xy$} & \hd{Block\\rot} & \hd{Eff.\\Rank} \\
    \midrule
    DINO EMA Teacher (5-token, $20\text{k}$) & $24.7 \pm 0.9$ & $38.0 \pm 3.3$ & $36.7 \pm 2.5$ & $43.3 \pm 1.9$ & $0.798$ & $0.782$ & $0.032$ & $114.0$ \\
    Joint SIGReg (5-token, $20\text{k}$) & $38.7 \pm 4.1$ & $43.3 \pm 7.7$ & $44.0 \pm 1.6$ & $57.3 \pm 9.3$ & $0.951$ & $0.809$ & $0.079$ & $16.8$ \\
    Pure Diffusion Forcing (\texttt{df}=0.30, $10\text{k}$) & --- & $90.0 \pm 3.3$ & $93.3 \pm 2.5$ & $94.0 \pm 1.6$ & $\mathbf{0.976}$ & $\mathbf{0.913}$ & $\mathbf{0.626}$ & $10.8$ \\
    \rowcolor{pnurow}\textbf{SunyaWM Full ($40\text{k}$)} & --- & $\mathbf{94.0 \pm 0.0}$ & $\mathbf{94.0 \pm 1.6}$ & $\mathbf{97.3 \pm 0.9}$ & $0.958$ & $0.870$ & $0.344$ & $10.8$ \\
    \bottomrule
  \end{tabular}%
  }
\end{table*}
\FloatBarrier

\section{Qualitative Rollouts and Latent Plan Traces}
\label{app:qualitative}
\appsupplement{\cref{sec:multi_env} (recorded rollouts across benchmarks, imagined vs.\ reached latent plan traces, and Bridge vs.\ Verify visualizations)}

This appendix illustrates what the visual rollouts look like in each environment, and shows that joint completion reaches the goals it plans whereas forward search with CEM does not.
It presents recorded rollouts, then imagined vs.\ reached latent states, then the Bridge and Verify steps.

\begin{figure}[!htb]
  \centering
  \includegraphics[width=0.68\textwidth]{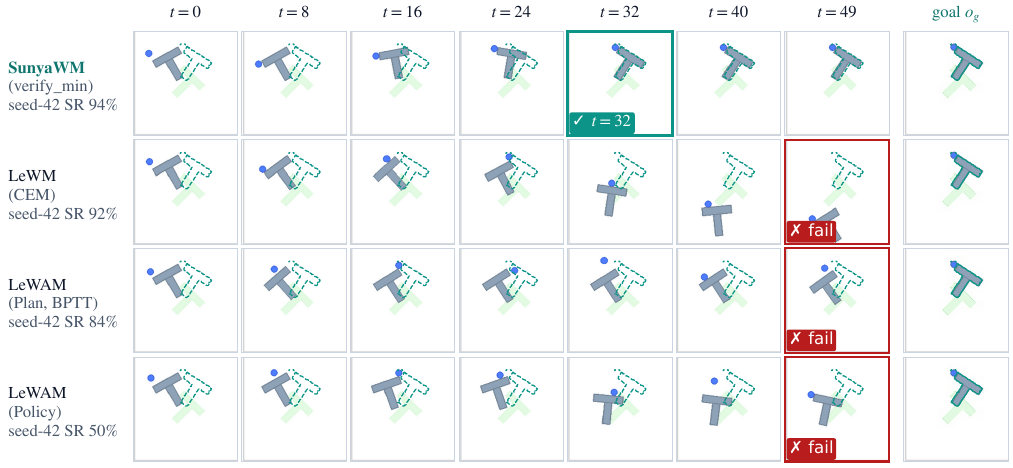}
  \caption{\textbf{One PushT episode, four controllers} (episode $48$, zero-hint, budget $50$ steps). Every row starts from the same state and receives the same goal image (right). The dashed teal outline marks the goal pose of the T block in every frame; the faded green T is the renderer's fixed default target, not this episode's goal. SunyaWM aligns the block with the goal at $t{=}32$, whereas LeWM rotates it away and both variants of Fu's LeWAM circle around the goal without reaching it. Seed-level success is given on the left.}
  \label{fig:rollout_compare}
  \par\vspace{2.5mm}
  \begin{tikzpicture}
    \node[anchor=south west, inner sep=0] (img) at (0,0) {\includegraphics[width=0.68\textwidth]{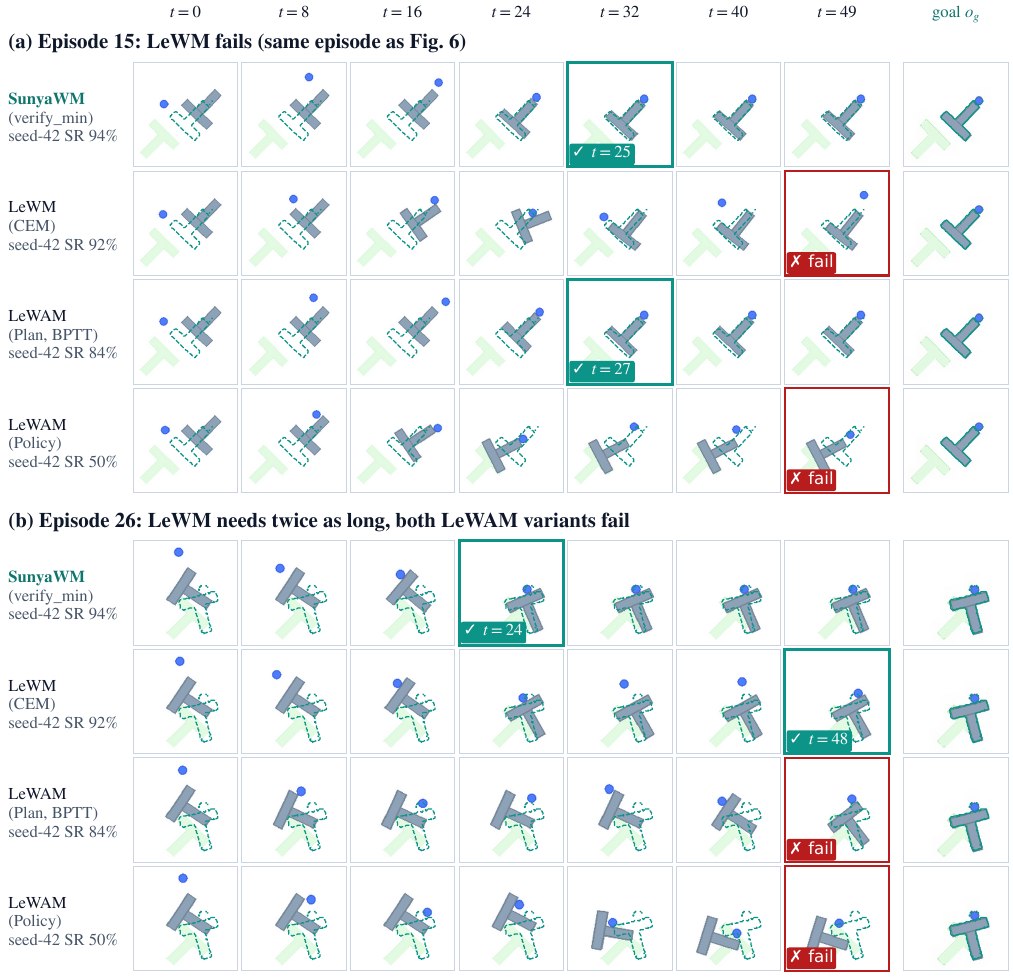}};
    \begin{scope}[x={(img.south east)}, y={(img.north west)}]
      \fill[white] (0.437,0.938) rectangle (0.495,0.976);
      \node[anchor=west, inner sep=0, font=\bfseries\fontsize{6.6}{7.5}\selectfont, text=black!88] at (0.440,0.955) {\ref*{fig:latent_plan})};
    \end{scope}
  \end{tikzpicture}
  \caption{\textbf{Further PushT episodes, four controllers} (same run and conventions as \cref{fig:rollout_compare}: zero-hint, budget $50$ steps; dashed teal outline: goal pose; faded green T: the renderer's fixed default target). \textbf{(a)}~Episode $15$: SunyaWM and Fu's LeWAM with BPTT succeed; LeWM and Fu's LeWAM policy fail. \textbf{(b)}~Episode $26$: SunyaWM succeeds at $t{=}24$, LeWM only at $t{=}48$, and both variants of Fu's LeWAM fail.}
  \label{fig:rollout_cases_a}
\end{figure}

We re-ran the zero-hint PushT ($25/50$) evaluation on one held-out split ($50$ episodes, identical start states and goals for every method) using the official checkpoints of LeWM and Fu's LeWAM alongside SunyaWM and recorded every frame each controller produced.
SunyaWM (\texttt{verify\_min}, which accepts the goal at any slot), LeWM with CEM, Fu's LeWAM with BPTT, and Fu's LeWAM policy reached $94\%$, $92\%$, $84\%$, and $50\%$ success, respectively.
The cases in \cref{fig:rollout_compare,fig:rollout_cases_a} use the same 50 trials.
SunyaWM failed trials $14$, $21$, and $39$.
All four controllers failed trial $14$.
Episode numbers in the figures index trials within the recording.

\FloatBarrier

\begin{figure*}[!htb]
  \centering
  \includegraphics[width=0.92\textwidth]{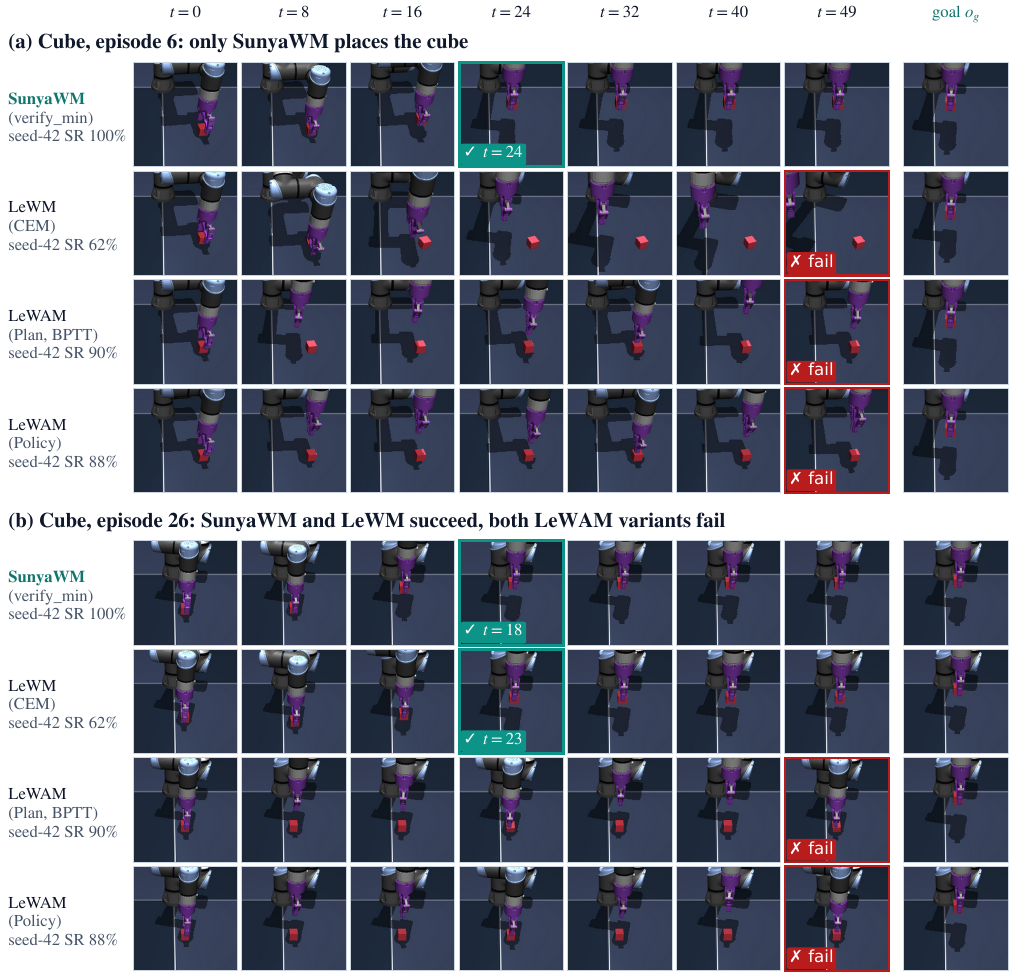}
  \caption{\textbf{OGBench Cube ($25/50$), four controllers} (zero-hint; each frame is cropped to the region around the cube, identically for all rows of an episode). \textbf{(a)}~Episode $6$: only SunyaWM lifts the cube into the goal pose; LeWM drops it by $t{=}16$ and both variants of Fu's LeWAM leave it on the table. \textbf{(b)}~Episode $26$: SunyaWM ($t{=}18$) and LeWM ($t{=}23$) succeed, while both variants of Fu's LeWAM fail. SunyaWM solves all $50$ episodes on this split, so no failure case exists for this benchmark.}
  \label{fig:rollout_cube}
\end{figure*}

\begin{figure*}[p]
  \centering
  \includegraphics[width=0.96\textwidth]{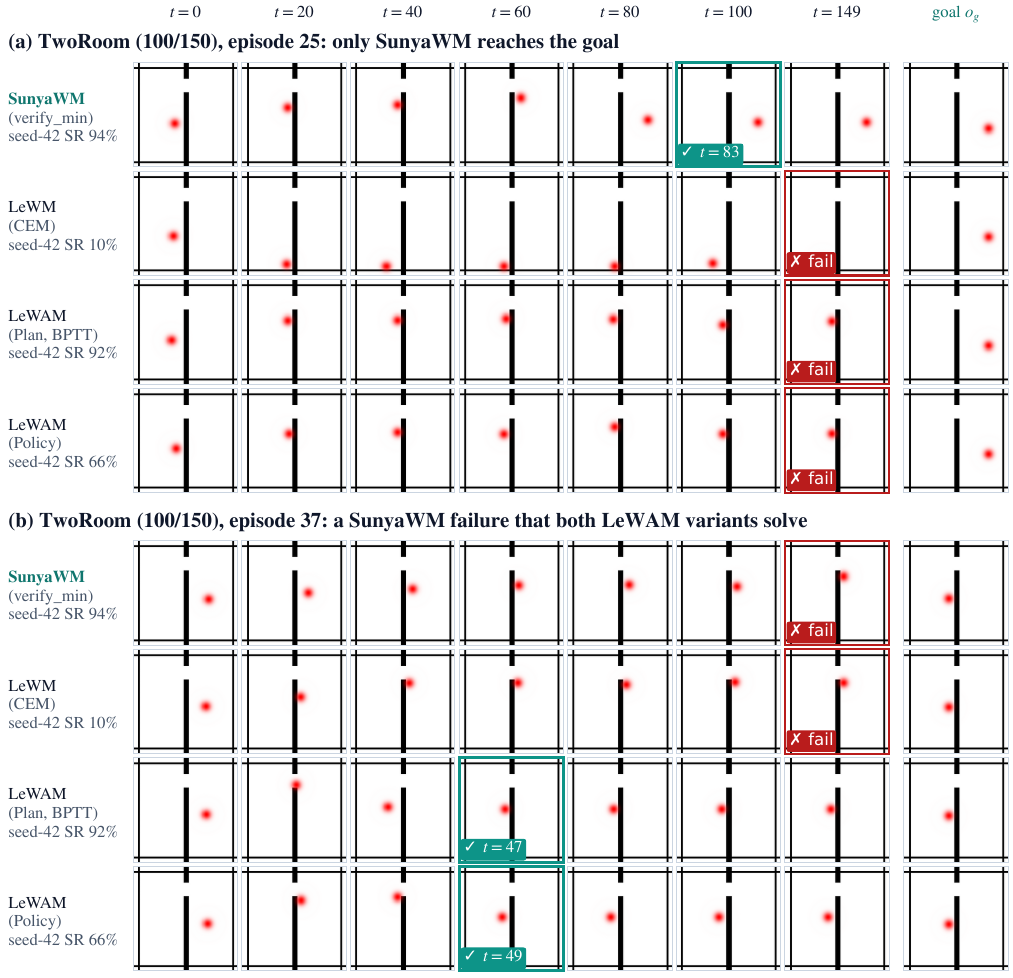}
  \caption{\textbf{TwoRoom ($100/150$), four controllers} (zero-hint, budget $150$ steps; the red dot is the agent; the gap in the central wall is the doorway). \textbf{(a)}~Episode $25$: only SunyaWM passes through the doorway and reaches the goal ($t{=}83$); LeWM slides along the bottom wall and both variants of Fu's LeWAM stall at the central wall. \textbf{(b)}~Episode $37$, a failure case: SunyaWM stays at the wall below the doorway while both variants of Fu's LeWAM reach the goal ($t{=}47$, $t{=}49$). SunyaWM fails $3$ of the $50$ episodes (episodes $22$, $37$, $47$).}
  \label{fig:rollout_tworoom}
\end{figure*}

\begin{figure*}[p]
  \centering
  \includegraphics[width=0.96\textwidth]{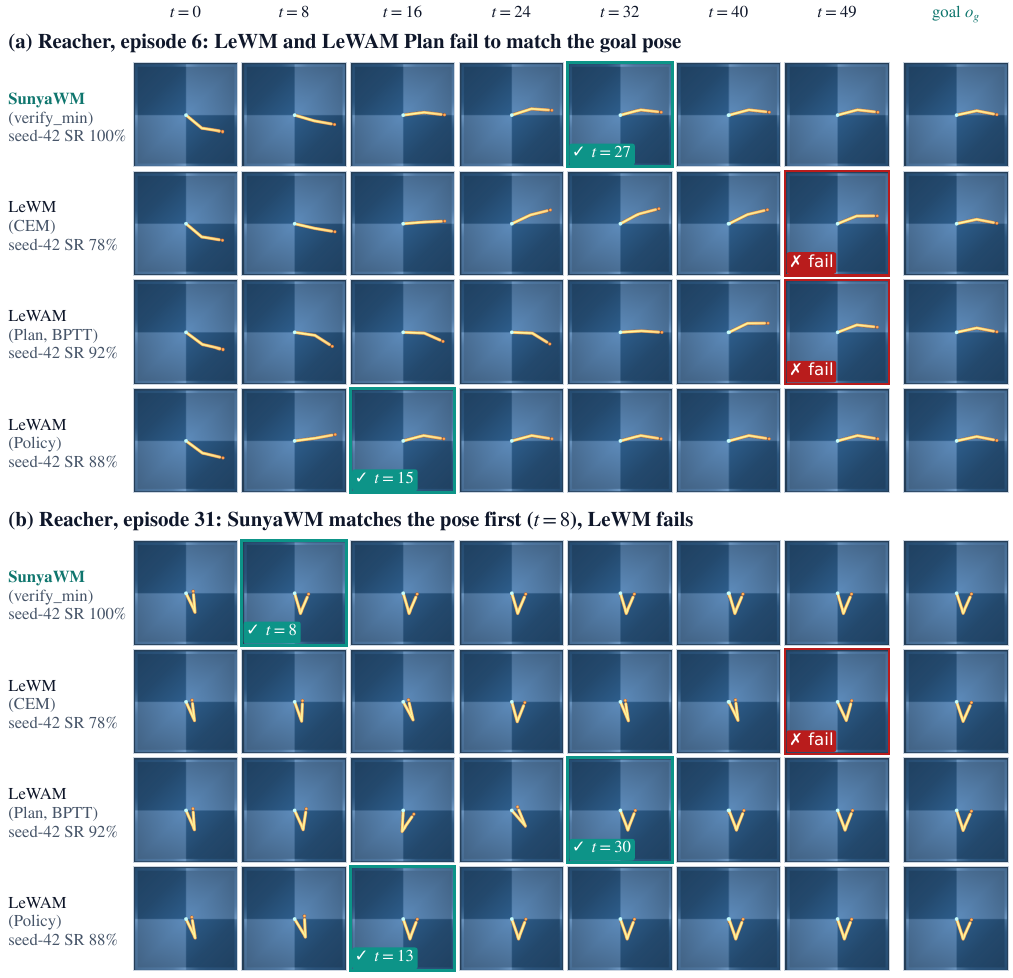}
  \caption{\textbf{Reacher ($25/50$), four controllers} (zero-hint; the task is to match the goal joint configuration). \textbf{(a)}~Episode $6$: SunyaWM ($t{=}27$) and Fu's LeWAM policy ($t{=}15$) reach the goal pose, while LeWM and Fu's LeWAM with BPTT stop in a different pose. \textbf{(b)}~Episode $31$: SunyaWM matches the pose at $t{=}8$, Fu's LeWAM policy at $t{=}13$, and Fu's LeWAM with BPTT at $t{=}30$; LeWM fails. SunyaWM solves all $50$ episodes on this split, so no failure case exists for this benchmark.}
  \label{fig:rollout_reacher}
\end{figure*}

\begin{figure*}[p]
  \centering
  \includegraphics[width=0.75\textwidth]{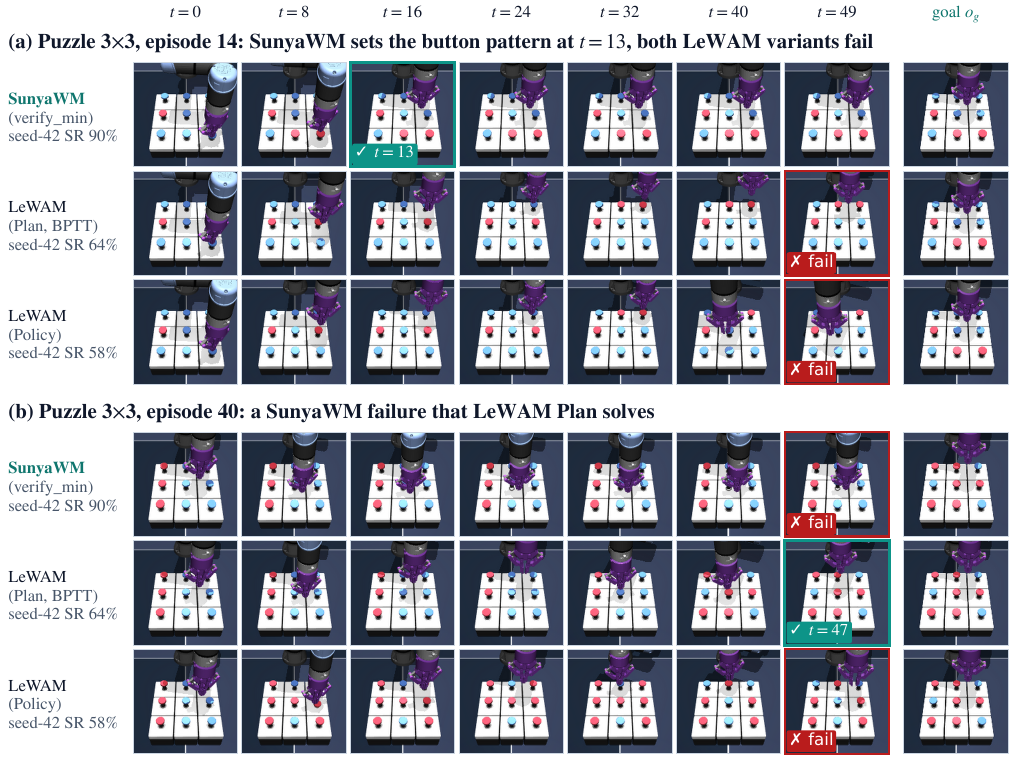}
  \caption{\textbf{OGBench Puzzle $3{\times}3$ ($25/50$), three controllers} (zero-hint; frames cropped to the button board). \textbf{(a)}~Episode $14$: SunyaWM reaches the goal button pattern at $t{=}13$; both variants of Fu's LeWAM end with a different pattern. \textbf{(b)}~Episode $40$, a failure case: SunyaWM does not reach the goal pattern, whereas Fu's LeWAM with BPTT does at $t{=}47$.}
  \label{fig:rollout_puzzle}
  \par\vspace{3.5mm}
  \includegraphics[width=0.75\textwidth]{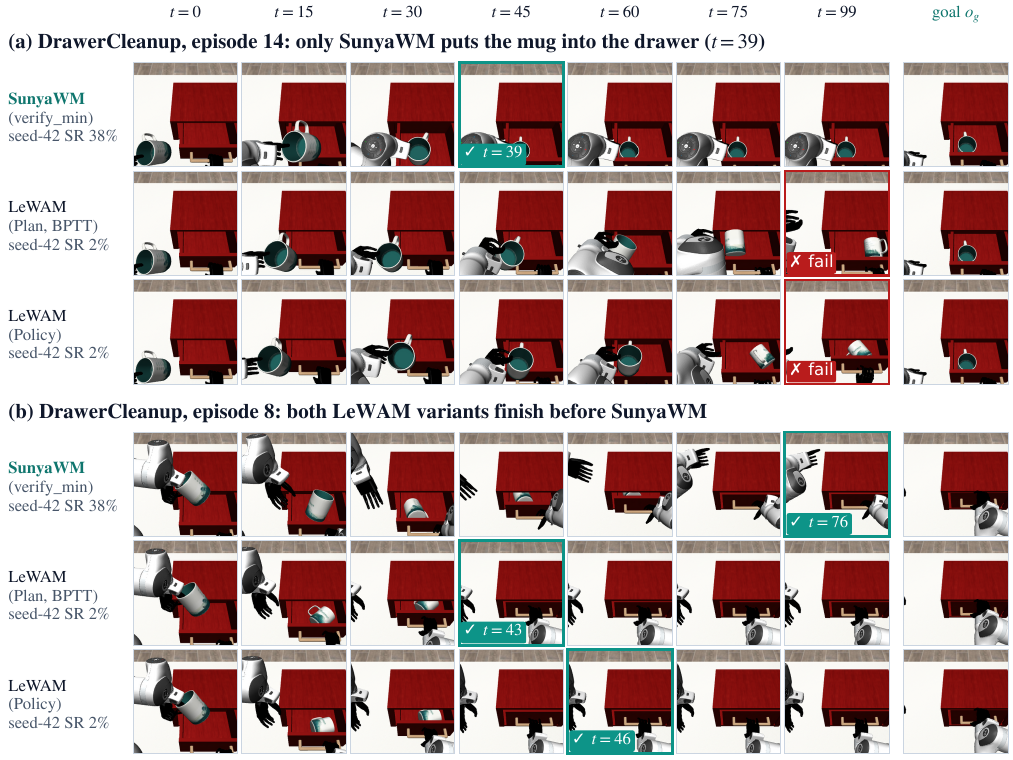}
  \caption{\textbf{DexMimicGen DrawerCleanup ($50/100$, bimanual, $22$-DoF actions), three controllers} (zero-hint, budget $100$ steps). \textbf{(a)}~Episode $14$: SunyaWM places the mug in the drawer at $t{=}39$; both variants of Fu's LeWAM drop it on the drawer edge. \textbf{(b)}~Episode $8$: all three controllers succeed, with both variants of Fu's LeWAM reaching the goal ($t{=}43$, $t{=}46$) earlier than SunyaWM ($t{=}76$).}
  \label{fig:rollout_drawer}
\end{figure*}

\paragraph{Other benchmarks.}
The remaining figures (\cref{fig:rollout_cube,fig:rollout_tworoom,fig:rollout_reacher,fig:rollout_puzzle,fig:rollout_drawer}) show two recorded trials per task.
In the order SunyaWM, official LeWM, Fu's official LeWAM with BPTT, and Fu's official LeWAM policy, success on the single recorded split ($50$ trials) was $100/62/90/88\%$ on Cube, $94/10/92/66\%$ on TwoRoom ($100/150$), and $100/78/92/88\%$ on Reacher.
For Puzzle~$3{\times}3$ and DrawerCleanup (where LeWM has no official checkpoints, and where we evaluate single-token SunyaWM on DrawerCleanup), the three controllers (SunyaWM, Fu's official LeWAM with BPTT, and Fu's official LeWAM policy) reached $90/64/58\%$ and $38/2/2\%$, respectively.
Because these frame recordings evaluate the official baseline checkpoints (and SunyaWM's single-token DrawerCleanup checkpoint) on a single seed, their success rates correspond to the official-checkpoint protocol of \cref{tab:multienv_probing} rather than the matched-budget retrained suite of \cref{tab:multi_env}.

\FloatBarrier

\begin{figure*}[!htb]
  \centering
  \includegraphics[width=0.92\textwidth]{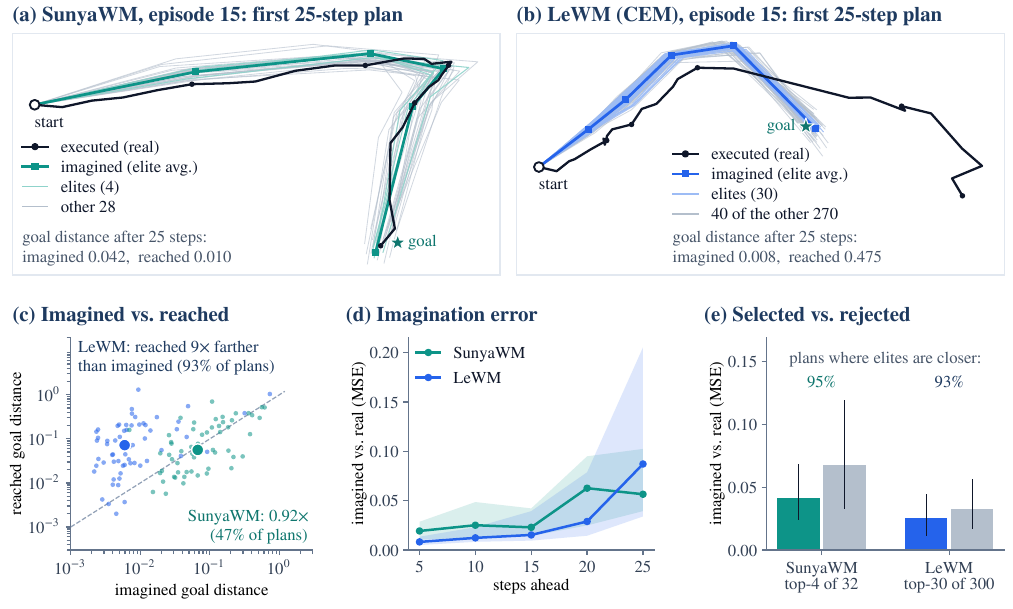}
  \caption{\textbf{Imagination vs.\ reality, full comparison} (extends \cref{fig:latent_plan}; PushT, zero-hint). Both planners execute every plan open-loop for $25$ steps ($5$ blocks of $5$ steps, LeWM's official receding horizon), so each imagined trajectory can be checked against the latent states that executing it actually produced. SunyaWM imagines with the forward replays that \texttt{verify\_min} scores in self-verification ($S{=}32$, $k_{\textnormal{el}}{=}4$); LeWM imagines with its predictor rollouts from the final CEM iteration ($300$ samples, top-$30$). Distances are mean squared errors in each model's own latent space, normalized by its median start-to-goal error. If a trial ends before step 25, panel (c) uses its last observed state. \textbf{(a, b)}~The first plan of episode $15$ projected onto a 2-D PCA basis fit strictly to each model's executed (real) trajectory (squares: the $6$ world-row slots of the elite-mean imagined plan; black: the executed path). LeWM's plan is imagined to land on the goal but the executed path veers off and the episode fails; SunyaWM's imagined and executed paths coincide and it succeeds at step $25$. \textbf{(c)}~Imagined vs.\ reached goal distance at the end of every plan ($61$ LeWM and $55$ SunyaWM plans; large dots: medians; dashed: $y{=}x$). \textbf{(d)}~Error between the elite-mean imagined trajectory and the latent states reached $5$--$25$ steps later (median and interquartile band; points with fewer than $10$ plans omitted). \textbf{(e)}~Imagination error of the selected elites vs.\ the rejected candidates (median and interquartile range); numbers on top give the fraction of plans in which the elites are closer to reality.}
  \label{fig:latent_plan_full}
\end{figure*}

\paragraph{Imagination vs.\ Reality.}
\Cref{fig:latent_plan,fig:latent_plan_full} compare what each planner imagines with what actually happens during execution.
The two world models differ less in how accurately they predict than in how their planners use those predictions.
For a controlled comparison, SunyaWM here executes its whole $25$-step plan before replanning, exactly as LeWM does.
Even though LeWM's $5$-step predictor is slightly more accurate ($0.008$ vs.\ $0.019$ normalized median error, though this reverses at $25$ steps to $0.087$ vs.\ $0.057$; \cref{fig:latent_plan_full}d) and LeWM achieves comparable open-loop success ($92\%$ vs.\ $90\%$; SunyaWM reaches $94\%$ with its standard $5$-step receding horizon), CEM's $9{,}000$-candidate search exploits model error to drive the \emph{imagined} outcome onto the goal.
As a result, LeWM's plans end a median distance of $0.006$ from the goal in imagination but $0.072$ in reality (median within-plan reached-to-imagined ratio $9.3$), falling short of imagination in $93\%$ of plans (\cref{fig:latent_plan_full}c).
SunyaWM generates its plans in the Bridge step, between two fixed endpoints, and ranks $32$ candidates by self-verification.
In this recording, the median within-plan reached-to-imagined ratio is $0.92$, and reality is worse than imagined in only $47\%$ of plans.
Episode $15$ (\cref{fig:latent_plan_full}a,b) shows the failure mode concretely: LeWM imagines reaching the goal to within $0.008$ and ends $0.475$ away, while SunyaWM imagines $0.042$ and ends $0.010$ away.
Selection itself works for both models.
The selected elites are closer to reality than the rejected candidates in $95\%$ of SunyaWM's plans and $93\%$ of LeWM's (\cref{fig:latent_plan_full}e), where all candidates are compared against the executed trajectory of the selected actions.

\FloatBarrier
\clearpage

\begin{figure*}[!htb]
  \centering
  \includegraphics[width=0.86\textwidth]{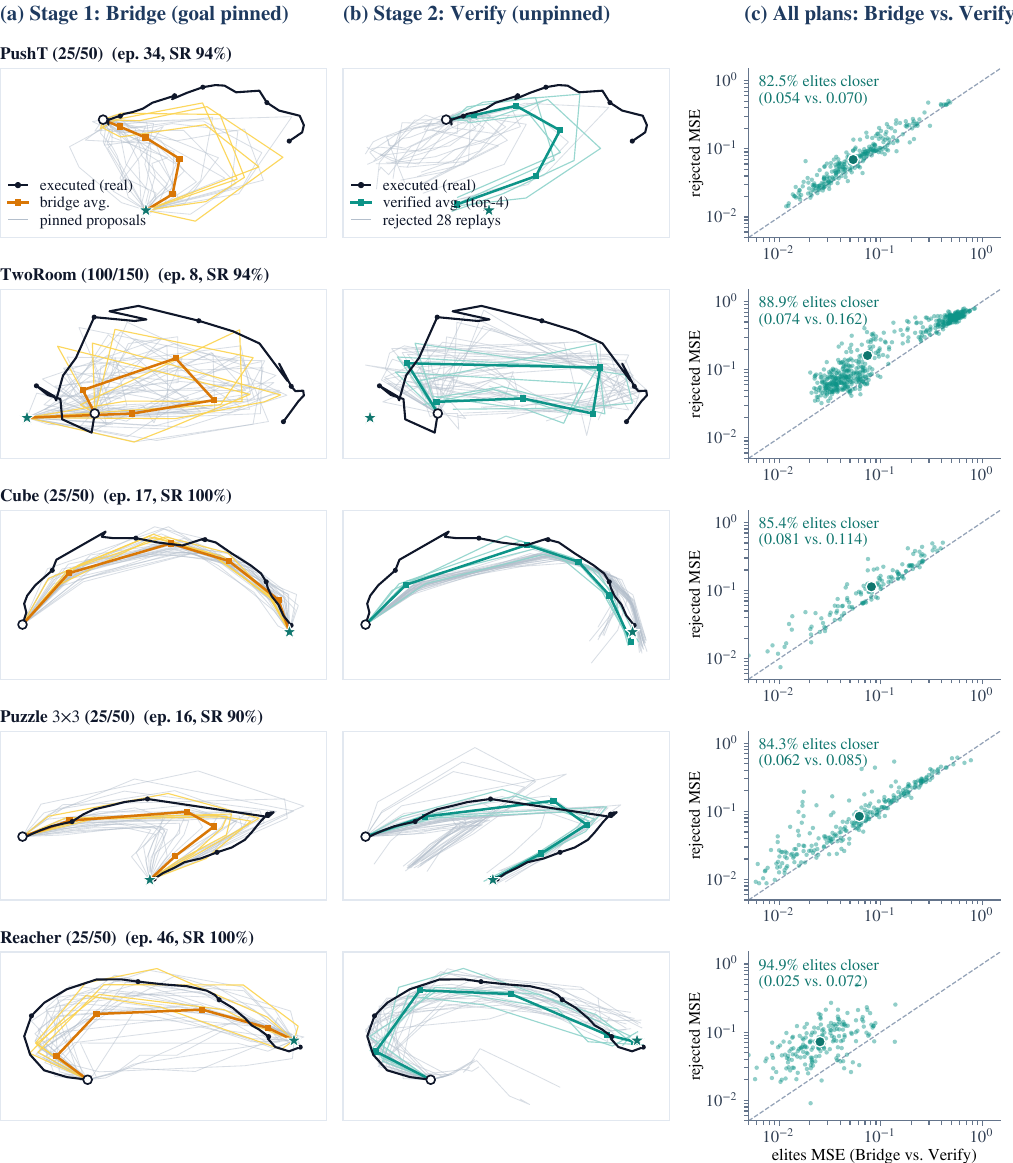}
  \caption{\textbf{Unverified Bridge (Stage~1) vs.\ Self-Verification (Stage~2) across five environments} (seed $42$, $50$ episodes per task, zero-hint \texttt{verify\_min}, $5$-step receding horizon). For each task, \textbf{(a)}~and~\textbf{(b)} project a representative successful episode onto the \emph{exact same} 2-D PCA basis fit strictly on the executed (real) trajectory (identical axis limits). Fixing $W_{\textnormal{goal}}$ in Stage~1 forces all $32$ proposals to terminate at the goal regardless of dynamical consistency. Releasing the goal in Stage~2 exposes drifting proposals (grey) while the selected top-$4$ elites (teal) stay aligned with both the executed trajectory and the goal (especially clear on Puzzle~$3{\times}3$ and Reacher). \textbf{(c)}~Normalized Bridge--Verify MSE across all plans ($N{=}130$--$549$ per task): selected elites are more self-consistent than rejected candidates in $82.5\%$--$94.9\%$ of plans across all five environments.}
  \label{fig:bridge_vs_verify_multitask}
\end{figure*}

\begin{figure*}[p]
  \centering
  \includegraphics[width=0.96\textwidth]{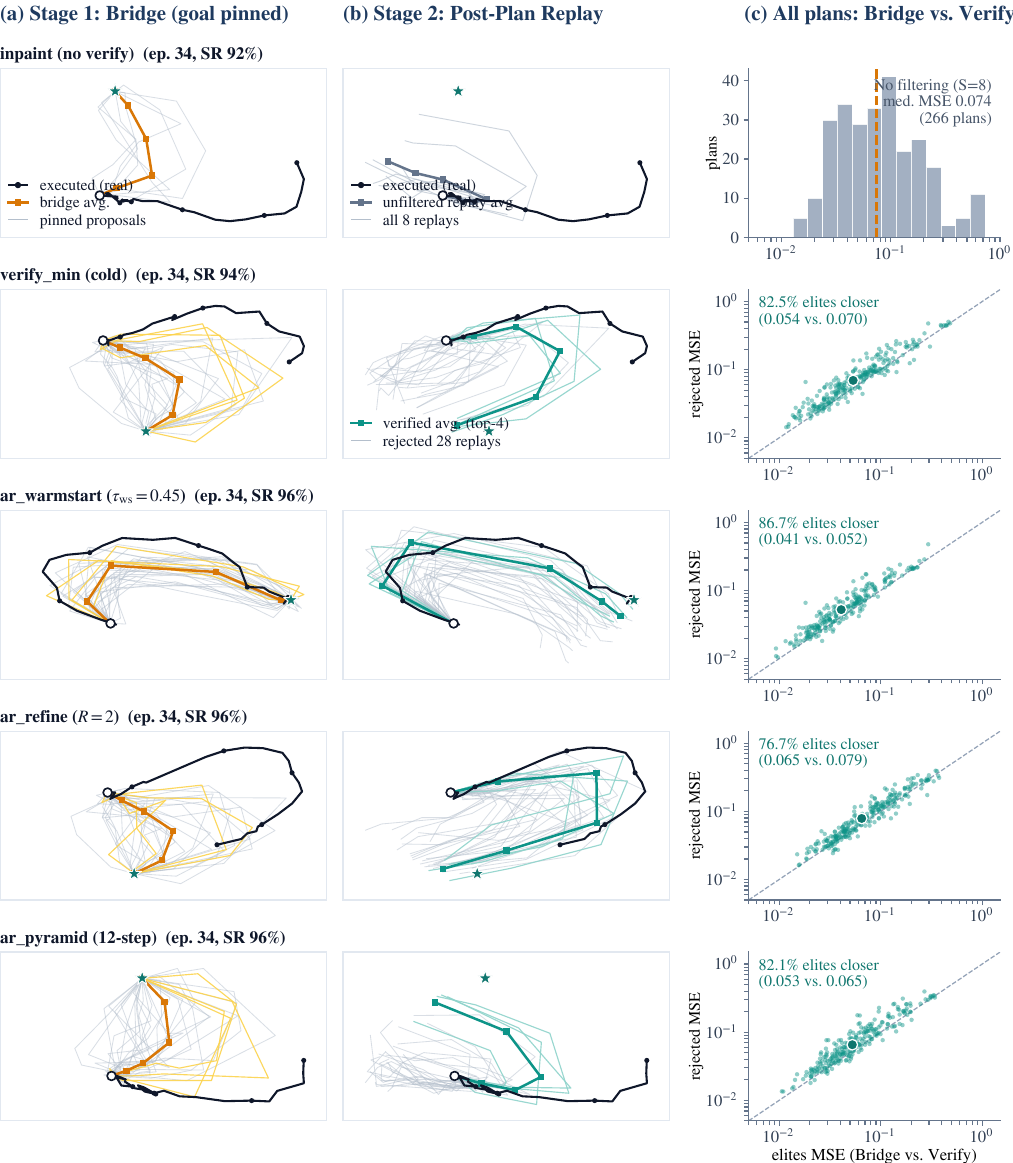}
  \caption{\textbf{Stage~1 (Bridge) vs.\ Stage~2 (Verify) across all five zero-hint planning modes on PushT} (same checkpoint, seed $42$, $50$ episodes, $5$-step receding horizon; \textbf{(a, b)} show the same episode (Episode~$34$), which succeeds under all five modes). Without verification (\texttt{inpaint}, $S{=}8$, success $92\%$), forward replays with the goal released drift away from the bridge with the goal fixed (median Bridge--Verify MSE $0.074$). Adding self-verification (\texttt{verify\_min}, success $94\%$), closed-loop warm starts (\texttt{ar\_warmstart}, success $96\%$), iterative elite refinement (\texttt{ar\_refine}, success $96\%$), or pyramid denoising (\texttt{ar\_pyramid}, success $96\%$) consistently filters out inconsistent proposals ($76.7\%$--$86.7\%$ of plans have more self-consistent elites), with \texttt{ar\_warmstart} attaining the tightest Bridge--Verify agreement (median $0.041$).}
  \label{fig:bridge_vs_verify_modes}
\end{figure*}

\paragraph{Stage~1 (Bridge) vs.\ Stage~2 (Verify) across Tasks and Planning Modes.}
Fixing the goal makes every candidate look successful, and the Verify step tells them apart.
\Cref{fig:bridge_vs_verify_multitask,fig:bridge_vs_verify_modes} compare the Bridge step (Stage~1, goal fixed) with the Verify step (Stage~2, forward replay with the goal released) in the same PCA frame of the executed trajectory.
Across all five environments under \texttt{verify\_min} (\cref{fig:bridge_vs_verify_multitask}), fixing $W_{\textnormal{goal}}$ in Stage~1 makes every candidate appear to reach the goal by construction.
Releasing the goal in Stage~2 separates the dynamically consistent top-$4$ elites from drifting candidates in $82.5\%$ (PushT), $88.9\%$ (TwoRoom~$4\times$, $2.2\times$ lower median gap), $85.4\%$ (Cube), $84.3\%$ (Puzzle~$3{\times}3$), and $94.9\%$ (Reacher, $2.9\times$ lower median gap) of plans.
Across all five PushT planning modes (\cref{fig:bridge_vs_verify_modes}), unverified \texttt{inpaint} ($92\%$) leaves inconsistent candidates unfiltered (median Bridge--Verify MSE $0.074$).
Every verified mode filters them out (elites more self-consistent in $76.7\%$--$86.7\%$ of plans, $94\%$--$96\%$ success), and warm-started closed-loop planning (\texttt{ar\_warmstart}) cuts the Bridge--Verify gap to $0.041$.

\FloatBarrier

\section{Scaling Laws and Practical Scale-Up Guidelines}
\label{app:scaling_laws}
\appsupplement{\cref{sec:experiments} (scaling laws for model size, compute, data, the encoder--DiT split, and test-time compute on long-horizon Cube-Triple)}

Because the standard evaluation splits in \cref{tab:multi_env} already sit near saturation at $95\%$ to $100\%$ success under $25$-step offsets, they leave little headroom for measuring scaling behavior.
We therefore run a systematic scaling study on a harder long-horizon benchmark that remains far from saturation.
Specifically, we track how predictive loss, latent geometry, and closed-loop control respond across five axes: a $134\times$ sweep in model size, $3.5$ orders of magnitude in training compute, a $500\times$ sweep in dataset size, decoupled scaling of the vision encoder versus the DiT, and test-time compute scaling across up to $256$ candidates and $32$ ODE steps.
Three clear laws emerge: validation loss follows clean power laws, scaling the DiT drives control gains while scaling the encoder alone does not, and moderate test-time selection outperforms aggressive search.

\paragraph{Long-Horizon Benchmark and Leakage-Free Protocol.}
We choose \textbf{OGBench Visual Cube-Triple Long-Horizon} (\texttt{visual-cube-triple-play-v0}), which contains $3{,}000$ episodes of $1{,}001$ steps each, totaling $3.0\text{M}$ frames of native $64{\times}64$ RGB imagery where a $5$-DoF robot arm manipulates three cubes.
At a short $25$-step offset, only $62.7\%$ of trajectory segments move any cube by more than $4\,\text{cm}$, and just $0.7\%$ move two or more cubes.
To test genuine multi-stage planning, we define two primary zero-hint splits: \textbf{LH-50}, which uses a $50$-step goal offset with a $100$-step execution budget, and \textbf{LH-100}, which uses a $100$-step offset with a $200$-step budget.
Under LH-50 and LH-100, at least one cube moves in $92.3\%$ and $98.4\%$ of episodes, respectively, and $29.6\%$ of LH-100 episodes require relocating two or more cubes in sequence.
An episode counts as a success only when all three cubes and the end-effector simultaneously lie within $4.0\,\text{cm}$ of their target positions.
Every control result averages over three evaluation seeds of $50$ episodes each, for $150$ episodes per cell.

All splits are strictly leakage-free.
We first exclude all $235$ episodes touched by any evaluation draw across offsets $\{25,50,100,150\}$ and seeds $\{42,0,1,43,44\}$, and then hold out another $250$ disjoint episodes as a fixed validation set.
The remaining $2{,}515$ training episodes are ordered deterministically so that our six data-scaling subsets, $D_{\textnormal{ep}} \in \{5,25,75,250,750,2515\}$, form a strictly nested ladder.
All $15$ models in this study share the same SunyaWM design and training recipe: a $T{=}11$ trajectory grid with frame stride $f_s{=}5$, patch size $8$, fixed latent dimension $D{=}192$, global batch size $128$, \texttt{AdamW} with a cosine learning-rate schedule peaking at $10^{-4}$, and SIGReg weight $\lambda_{\textnormal{reg}}{=}0.09$.

Because different encoders learn latent spaces with different internal scales, latent-space losses cannot be compared fairly across model sizes.
We therefore evaluate every checkpoint using the encoder-independent \textbf{action flow loss} $L_A$, defined as the Rectified Flow velocity MSE in raw physical action space, averaged over goal-bridging, inverse, and random masks on the held-out validation split.
Alongside $L_A$, we record exact training compute $C = 3\,C_{\textnormal{fwd}}\,B\,S_{\textnormal{step}}$ measured directly with PyTorch \texttt{FlopCounterMode}.
To confirm that our test-time compute findings generalize beyond Cube-Triple, we also repeat the test-time sweeps on $22$-DoF bimanual \textbf{DrawerCleanup} over three seeds on the $50/100$ split.

\begin{figure*}[!htb]
  \centering
  \includegraphics[width=\textwidth]{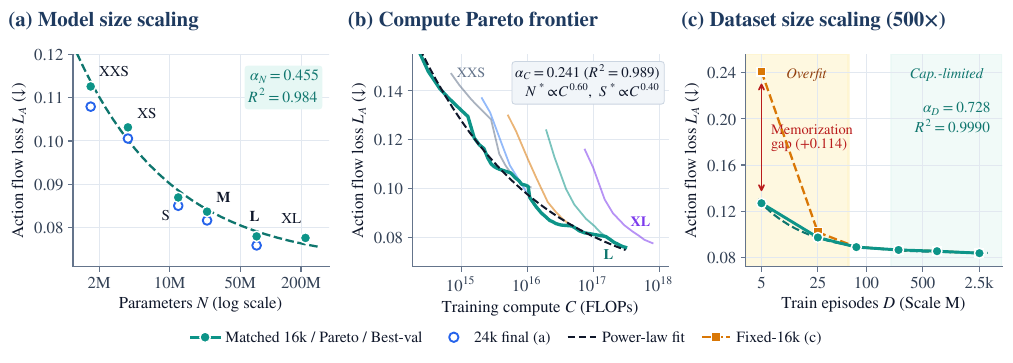}
  \caption{\textbf{Model Size, Training Compute, and Dataset Size Scaling Laws on OGBench Cube-Triple.}
  \textbf{(a)}~Held-out encoder-independent action flow loss $L_A$ across $134\times$ parameter scaling (\texttt{XXS} $1.65\text{M}$ to \texttt{XL} $221.4\text{M}$) obeys a clean power law at matched $16\text{k}$ steps ($R^2{=}0.984$, $\alpha_N{=}0.455$).
  \textbf{(b)}~Across $3.5$ orders of magnitude in exact training FLOPs ($2.34{\times}10^{14}\to 7.94{\times}10^{17}$), the lower Pareto envelope follows $L_A^*(C) \propto C^{-0.241}$ ($R^2{=}0.989$), and a joint Chinchilla fit over $74$ validation checkpoints yields compute-optimal exponents $N^*(C)\propto C^{0.60}$ and $S_{\textnormal{step}}^*(C)\propto C^{0.40}$ (labeled $S^*(C)$ in the plot).
  \textbf{(c)}~Across a $500\times$ episode sweep ($D_{\textnormal{ep}}{=}5\to 2{,}515$ at default Scale~\texttt{M}, shown as $D$ in the plot), early-stopped $L_A(D_{\textnormal{ep}})$ follows a power law ($R^2{=}0.9990$, $\alpha_D{=}0.728$), separating a finite-data memorization regime ($D_{\textnormal{ep}}{\le}25$, $+0.114$ gap at $D_{\textnormal{ep}}{=}5$) from a capacity-limited plateau ($D_{\textnormal{ep}}{\ge}250$).}
  \label{fig:scaling_compute_data}
\end{figure*}

\paragraph{Model Size, Compute Pareto, Chinchilla, and Dataset Scaling.}
Held-out action flow loss $L_A$ obeys tight power laws across four scaling dimensions: parameter count $N$, total training compute $C$ in FLOPs, model size and gradient steps $S_{\textnormal{step}}$ jointly at fixed batch size $B{=}128$ following the Chinchilla formulation~\citep{hoffmann2022chinchilla}, and dataset size $D_{\textnormal{ep}}$ in episodes.
\Cref{fig:scaling_compute_data} and \cref{tab:scaling_model_data} summarize all four power-law fits, with $95\%$ confidence intervals estimated from $500$ residual bootstrap resamples:
{\small
\begin{align}
  L_A(N) &= 0.0716 + 28.54\,N^{-0.455}, \label{eq:scale_N}\\
  L_A^*(C) &= 0.0570 + 286.1\,C^{-0.241}, \label{eq:scale_C}\\
  L_A(N, S_{\textnormal{step}}) &= 0.0473{+}10.86\,N^{-0.374}{+}3.69\,S_{\textnormal{step}}^{-0.554}, \label{eq:scale_chinchilla}\\
  L_A(D_{\textnormal{ep}}) &= 0.0836 + 0.140\,D_{\textnormal{ep}}^{-0.728}, \label{eq:scale_D}
\end{align}
}%
Written in terms of total trajectories seen $D_{\textnormal{seen}} = B\,S_{\textnormal{step}}$, \cref{eq:scale_chinchilla} takes the equivalent form $0.0473 + 10.86\,N^{-0.374} + 54.24\,D_{\textnormal{seen}}^{-0.554}$.
Every fit explains nearly all variance across its ladder: \cref{eq:scale_N} reaches $R^2{=}0.984$ across $n{=}6$ model scales with $\alpha_N \in [0.283, 0.640]$; \cref{eq:scale_C} reaches $R^2{=}0.989$ with $\alpha_C \in [0.211, 0.273]$; \cref{eq:scale_chinchilla} reaches $R^2{=}0.970$ across $n{=}74$ validation checkpoints; and \cref{eq:scale_D} reaches $R^2{=}0.9990$ across $n{=}6$ episode subsets with $\alpha_D \in [0.683, 0.757]$.

Minimizing \cref{eq:scale_chinchilla} under a fixed compute budget $C \propto N S_{\textnormal{step}}$ yields compute-optimal allocation exponents of $N^*(C)\propto C^{0.597}$ and $S_{\textnormal{step}}^*(C)\propto C^{0.403}$.
Practically, this means that once enough trajectories are available, SunyaWM gains more from enlarging model capacity than from running extra optimization steps.
The dataset-scaling curve in \cref{fig:scaling_compute_data}c directly illustrates this boundary through two distinct regimes.
When fewer than roughly $75$ episodes are provided, the default $23.5\text{M}$ Scale~\texttt{M} model memorizes the training set: at $D_{\textnormal{ep}}{=}5$, validation loss bottoms out early at $2\text{k}$ steps with $L_A{=}0.1269$ and then diverges to $0.2410$ by $16\text{k}$ steps.
Once dataset size reaches $D_{\textnormal{ep}}{\ge}250$, overfitting disappears completely, yet closed-loop success plateaus between $18.7\%$ and $22.7\%$ because Scale~\texttt{M} hits its capacity floor at $E_M{=}0.0836$.

Scaling model capacity uniformly from \texttt{XXS} at $1.65\text{M}$ parameters to \texttt{L} at $72.6\text{M}$ parameters breaks through this ceiling decisively.
Under optimal test-time compute, LH-50 success climbs $8.4\times$ from $6.7\%$ to $56.0\%$, mean cube placement error falls from $6.40$ to $3.45\,\text{cm}$ with $84.0\%$ of individual cubes solved, and LH-100 success climbs $20.0\times$ from $1.3\%$ to $26.7\%$.
At the largest uniform scale, \texttt{XL} ($221.4\text{M}$ parameters trained for $16\text{k}$ steps) reaches the lowest matched-step flow loss of $0.07763$, yet its closed-loop success dips back to $30.7\%$ under optimal TTC.
Probing reveals the reason: its $87.2\text{M}$ ViT-Base vision encoder is undertrained when learned from scratch on a single $64{\times}64$ environment, stalling at a three-cube linear-probe $R^2$ of $0.238$ compared with $0.330$ for Scale~\texttt{L}.

\begin{table*}[!htb]
  \caption{\textbf{Model Size ($134\times$) and Dataset Size ($500\times$) Scaling Ladders on OGBench Visual Cube-Triple.}
  All predictive metrics ($L_A$, forward retrieval, inverse MAE) are measured on the disjoint $250$-episode validation split; control metrics report zero-hint 3-seed means ($150$ episodes; deltas computed before rounding) under default TTC ($S{=}32, k_{\textnormal{el}}{=}4, N_{\textnormal{ode}}{=}10$) and optimal TTC ($S{=}8, k_{\textnormal{el}}{=}4, N_{\textnormal{ode}}{=}2$). Effective rank stays compact ($9.5$--$17.7 / 192$, $<9.3\%$) across every model and data scale.}
  \label{tab:scaling_model_data}
  \centering
  \scriptsize
  \setlength{\tabcolsep}{2.6pt}
  \begin{tabular}{@{}lrrrrrrrrrrr@{}}
    \toprule
    Setting & \hd{Params / Frames\\(Enc/DiT M)} & \hd{Steps /\\FLOPs $C$} & \hd{$L_A$@16k\\(Best)$^\dagger$} & \hd{$L_A$ Final\\(Gap)} & \hd{Retr\\(\%) $\uparrow$} & \hd{Inv\\MAE $\downarrow$} & \hd{LH-50\\def (\%)} & \hd{LH-50\\opt (\%)} & \hd{Err\\(cm)} & \hd{LH-100\\SR (\%)} & \hd{Rank /\\$R^2$} \\
    \midrule
    \multicolumn{12}{@{}l}{\emph{Model Size Ladder ($D_{\textnormal{ep}}{=}2{,}515$ train episodes; $1.65\text{M}\to 221.4\text{M}$; Err and LH-100 at opt-TTC)}} \\
    \texttt{XXS} & 1.65M (0.3/1.4) & 24k / 3.75e15 & .11255 & .10790 & 46.6 & .2048 & 4.7$\pm$3.4 & 6.7$\pm$0.9 & 6.40 & 1.3 & 10.7 / .230 \\
    \texttt{XS} & 3.86M (0.9/3.0) & 24k / 1.12e16 & .10313 & .10055 & 59.0 & .1796 & 8.7$\pm$1.9 & 8.0$\pm$2.8 & 6.05 & 2.7 & 9.5 / .227 \\
    \texttt{S} & 12.16M (2.4/9.8) & 24k / 3.26e16 & .08696 & .08504 & 75.2 & .1533 & 25.3$\pm$3.8 & 23.3$\pm$2.5 & 5.78 & 20.7 & 12.9 / .200 \\
    \texttt{M} (def.) & 23.46M (6.2/17.3) & 24k / 8.15e16 & .08368 & .08166 & 84.7 & .1484 & 22.7$\pm$3.8 & 28.0$\pm$4.9 & 5.30 & 20.0 & 14.4 / .244 \\
    \rowcolor{pnurow}\textbf{\texttt{L}} & \textbf{72.61M} (22.6/50.0) & 24k / 3.09e17 & .07799 & \textbf{.07590} & \textbf{90.7} & \textbf{.1409} & \textbf{38.7$\pm$5.0} & \textbf{56.0$\pm$1.6} & \textbf{3.45} & \textbf{26.7} & 15.0 / \textbf{.330} \\
    \texttt{XL} & 221.38M (87.2/134.2) & 16k / 7.94e17 & \textbf{.07763} & .07763 & 85.3 & .1442 & 26.0$\pm$3.3 & 30.7$\pm$0.9 & 4.96 & 20.0 & 17.0 / .238 \\
    \midrule
    \multicolumn{12}{@{}l}{\emph{Dataset Size Ladder (Scale \texttt{M}, $23.5\text{M}$, $16\text{k}$ steps; $^\dagger$best val $L_A$ and $16\text{k}$ gap; Err and LH-100 at default TTC$^*$)}} \\
    $D_{\textnormal{ep}}{=}5$ & 5,005 frames & 16k / 5.43e16 & .12693 & .24098 (+.114) & 40.6 & .2389 & 9.3$\pm$0.9 & --- & 6.47$^*$ & 7.3$^*$ & 16.0 / --- \\
    $D_{\textnormal{ep}}{=}25$ & 25,025 frames & 16k / 5.43e16 & .09726 & .10180 (+.005) & 77.5 & .1726 & 20.7$\pm$0.9 & --- & 5.92$^*$ & 12.7$^*$ & 17.7 / --- \\
    $D_{\textnormal{ep}}{=}75$ & 75,075 frames & 16k / 5.43e16 & .08894 & .08899 (+.000) & 80.6 & .1605 & 16.7$\pm$1.9 & --- & 6.35$^*$ & 13.3$^*$ & 15.8 / --- \\
    $D_{\textnormal{ep}}{=}250$ & 250,250 frames & 16k / 5.43e16 & .08649 & .08649 (.000) & 78.9 & .1573 & 18.7$\pm$4.1 & --- & 6.34$^*$ & 14.7$^*$ & 14.9 / --- \\
    $D_{\textnormal{ep}}{=}750$ & 750,750 frames & 16k / 5.43e16 & .08541 & .08541 (.000) & 81.0 & .1544 & 22.7$\pm$0.9 & --- & 5.76$^*$ & 14.0$^*$ & 15.0 / --- \\
    $D_{\textnormal{ep}}{=}2{,}515$ & 2,517,515 frames & 16k / 5.43e16 & \textbf{.08368} & \textbf{.08368} (.000) & \textbf{84.8} & \textbf{.1510} & \textbf{22.7$\pm$3.8}$^*$ & --- & \textbf{5.36}$^*$ & \textbf{15.3}$^*$ & 14.4 / .244 \\
    \bottomrule
  \end{tabular}
  \vspace{1mm}
  \begin{minipage}{\textwidth}\footnotesize
    $^*$Dataset-scaling control columns report default-TTC LH-50 cube error and LH-100 SR; the $D_{\textnormal{ep}}{=}2{,}515$ control columns show the $24\text{k}$ Scale~\texttt{M} baseline.
  \end{minipage}
\end{table*}

\begin{figure*}[!htb]
  \centering
  \includegraphics[width=\textwidth]{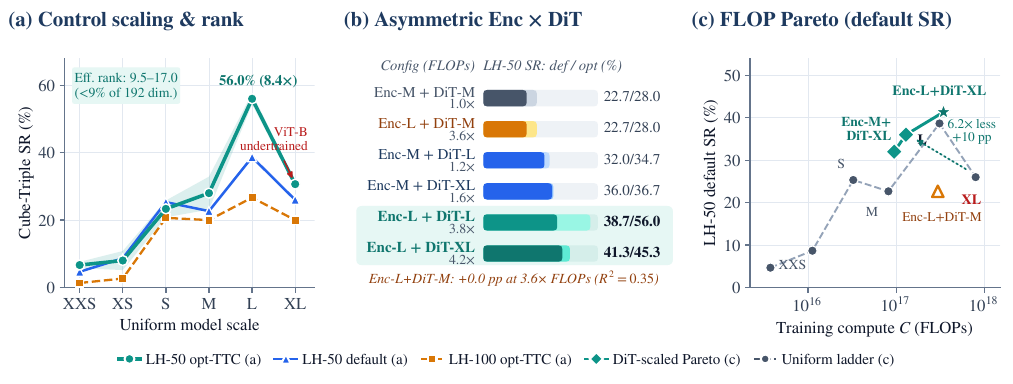}
  \caption{\textbf{Long-Horizon Control Scaling, Asymmetric Component Decoupling, and FLOP Efficiency.}
  \textbf{(a)}~Cube-Triple LH-50 opt-TTC success climbs $8.4\times$ from \texttt{XXS} ($6.7\%$) to \texttt{L} ($56.0\%$) and LH-100 climbs $20\times$ ($1.3\%\to 26.7\%$), while SIGReg keeps effective rank strictly compact ($9.5$--$17.0 / 192$, $<9\%$). Uniform \texttt{XL} dips due to from-scratch ViT-Base undertraining.
  \textbf{(b)}~Decoupling encoder and DiT scale at $24\text{k}$ steps (solid: default TTC; light extension: opt-TTC): scaling vision alone (\texttt{Enc-L+DiT-M}, $3.63\times$ FLOPs) gives $+0.0\,\text{pp}$ success despite the highest linear-probe $R^2$ for the cubes ($0.350$), whereas scaling the DiT alone (\texttt{Enc-M+DiT-L/XL}, $1.16\times$/$1.58\times$ FLOPs) yields $+9.3$/$+13.3\,\text{pp}$ default-TTC success.
  \textbf{(c)}~Training-FLOP Pareto frontier: \texttt{Enc-M+DiT-XL} beats uniform \texttt{XL} by $+10.0\,\text{pp}$ using $6.2\times$ less compute, and law-optimal \texttt{Enc-L+DiT-XL} achieves the highest default-TTC success ($41.3\%$) at $2.3\times$ less compute than \texttt{XL}.}
  \label{fig:scaling_control_decoupling}
\end{figure*}

\paragraph{Asymmetric World--Action Scaling Law and Persistence of the Rank--Control Paradox.}
When scaling a unified world--action model, where should extra compute go: into a bigger vision encoder, or into a bigger trajectory Transformer?
In SunyaWM, the Siamese ViT encoder processes $T \times 64 = 704$ image patches per trajectory, whereas the joint DiT attends over only $2T = 22$ latent world and action tokens.
Consequently, \emph{scaling the DiT adds very little compute while scaling the ViT dominates total FLOPs}.
To measure each component's real return on compute, we sweep a $2{\times}3$ decoupled grid of \texttt{Enc-M/L} crossed with \texttt{DiT-M/L/XL} for $24\text{k}$ steps (\cref{fig:scaling_control_decoupling}b--c and \cref{tab:scaling_decoupling}).
The grid uncovers a sharp architectural asymmetry:
\begin{enumerate}[leftmargin=1.4em]
  \item \textbf{Scaling the vision encoder alone yields zero control gain.}
  Upgrading only the vision encoder from \texttt{Enc-M} to \texttt{Enc-L} (\texttt{Enc-L+DiT-M}) multiplies training FLOPs by $3.63\times$ and raises three-cube linear-probe $R^2$ from $0.244$ to the highest value in the entire study at $0.350$.
  Yet closed-loop control improves by exactly \textbf{$+0.0\,\text{pp}$}, staying flat at $22.7\%$ under default TTC and $28.0\%$ under optimal TTC.
  In other words, the Rank--Control Paradox of \cref{sec:paradox} reappears directly as an architectural scaling law: better static visual decoding does not translate into better planning unless the dynamics backbone has the capacity to exploit it.

  \item \textbf{Scaling the DiT alone is dramatically more FLOP-efficient.}
  Keeping the lightweight \texttt{Enc-M} encoder fixed while enlarging only the DiT to \texttt{DiT-L} or \texttt{DiT-XL} costs just $1.16\times$ and $1.58\times$ the baseline FLOPs, respectively.
  Despite this tiny compute increase, \texttt{Enc-M+DiT-XL} lowers $L_A$ to $0.07407$, while default-TTC LH-50 success jumps by $+9.3\,\text{pp}$ to $32.0\%$ for \texttt{DiT-L} and by $+13.3\,\text{pp}$ to $36.0\%$ for \texttt{DiT-XL}.
  Notably, \texttt{Enc-M+DiT-XL} beats uniform \texttt{XL} ($26.0\%$) by \textbf{$+10.0\,\text{pp}$ while using $6.2\times$ fewer total FLOPs}, even though it runs $24\text{k}$ updates versus $16\text{k}$.
  This confirms that replacing the undertrained ViT-Base encoder with a compact ViT-Tiny completely eliminates uniform \texttt{XL}'s dip.

  \item \textbf{Combining a well-trained encoder with a large DiT delivers the best overall trade-off.}
  Pairing the well-converged ViT-Small encoder \texttt{Enc-L} with \texttt{DiT-XL} produces \texttt{Enc-L+DiT-XL} ($156.7\text{M}$ parameters), which uses $4.21\times$ the FLOPs of Scale~\texttt{M} yet still $2.3\times$ fewer FLOPs than uniform \texttt{XL}.
  This law-optimal pairing sets study records across default-TTC LH-50 success at \textbf{$41.3\%$} ($+18.7\,\text{pp}$ over default \texttt{M}), world flow loss $L_W$ at $0.0531$, inverse action MAE at $0.1392$, and LH-100 cube error at $8.66\,\text{cm}$.
  It also shrinks the Goodhart gap between default and optimal TTC from $-17.3\,\text{pp}$ on \texttt{Enc-L+DiT-L} down to $-4.0\,\text{pp}$ ($41.3\%$ vs.\ $45.3\%$), even though the fixed optimal-TTC hyperparameters ($S{=}8, N_{\textnormal{ode}}{=}2$) were tuned specifically on \texttt{Enc-L+DiT-L}.
\end{enumerate}
Importantly, across the entire $134\times$ parameter ladder and $500\times$ dataset sweep, SIGReg keeps SunyaWM's effective rank tightly bounded between $9.5$ and $17.7$ out of $192$ ambient dimensions, or less than $9.3\%$ of the space.
Scaling SunyaWM therefore improves long-horizon dynamics and control steadily without reverting to high-rank latent representations.

\begin{table*}[!htb]
  \caption{\textbf{Asymmetric Component Decoupling (\texttt{Enc-M/L} $\times$ \texttt{DiT-M/L/XL}, $24\text{k}$ steps, Cube-Triple).}
  Scaling vision alone (\texttt{Enc-L+DiT-M}, $3.63\times$ FLOPs) maximizes the linear-probe $R^2$ for the cubes ($0.350$) with $+0.0\,\text{pp}$ control gain, whereas scaling the DiT alone (\texttt{Enc-M+DiT-L/XL}, $1.16\times$/$1.58\times$ FLOPs) yields $+9.3$/$+13.3\,\text{pp}$ default success. Law-optimal \texttt{Enc-L+DiT-XL} ($2.3\times$ less compute than uniform \texttt{XL}) achieves the best default-TTC success ($41.3\%$), $L_W$ ($0.0531$), and LH-100 error ($8.66\,\text{cm}$), while the fixed opt-TTC point ($S{=}8, N_{\textnormal{ode}}{=}2$) was tuned on \texttt{Enc-L+DiT-L}.}
  \label{tab:scaling_decoupling}
  \centering
  \footnotesize
  \setlength{\tabcolsep}{3.5pt}
  \resizebox{\textwidth}{!}{%
  \begin{tabular}{@{}lrrrrrrrrrr@{}}
    \toprule
    Architecture & \hd{Enc / DiT\\(M params)} & \hd{Train FLOPs\\(Rel.\ \texttt{M})} & $L_A$ $\downarrow$ & $L_W$ $\downarrow$ & \hd{Retr\\(\%) $\uparrow$} & \hd{Cube\\$R^2$ $\uparrow$} & \hd{Eff.\\Rank} & \hd{LH-50 SR\\def (\%)} & \hd{LH-50 SR\\opt (\%)} & \hd{LH-100\\Err (cm)} \\
    \midrule
    \texttt{Enc-M+DiT-M} (Def.) & 6.2 / 17.3 & 8.15e16 (1.00$\times$) & .08166 & .0803 & 84.7 & .244 & 14.4 & 22.7 & 28.0 & 9.24 \\
    \texttt{Enc-L+DiT-M} (Vision) & 22.6 / 17.3 & 2.96e17 (3.63$\times$) & .08134 & .0823 & 88.0 & \textbf{.350} & 14.5 & 22.7 (+0.0) & 28.0 (+0.0) & 9.08 \\
    \texttt{Enc-M+DiT-L} (DiT-L) & 6.2 / 50.0 & 9.48e16 (1.16$\times$) & .07699 & .0669 & 84.5 & .274 & 14.1 & 32.0 (+9.3) & 34.7 (+6.7) & 9.42 \\
    \texttt{Enc-M+DiT-XL} (DiT-XL) & 6.2 / 134.2 & 1.29e17 (1.58$\times$) & \textbf{.07407} & .0593 & 81.9 & .286 & 14.7 & 36.0 (+13.3) & 36.7 (+8.7) & 9.08 \\
    \texttt{Enc-L+DiT-L} (Joint \texttt{L}) & 22.6 / 50.0 & 3.09e17 (3.79$\times$) & .07590 & .0602 & \textbf{90.7} & .330 & 15.0 & 38.7 (+16.0) & \textbf{56.0} (+28.0) & 8.86 \\
    \rowcolor{pnurow}\textbf{\texttt{Enc-L+DiT-XL}} (Opt.) & 22.6 / 134.2 & 3.43e17 (4.21$\times$) & .07408 & \textbf{.0531} & 89.6 & \textbf{.350} & 15.4 & \textbf{41.3} (+18.7) & 45.3 (+17.3) & \textbf{8.66} \\
    \bottomrule
  \end{tabular}%
  }
\end{table*}

\begin{figure*}[!htb]
  \centering
  \includegraphics[width=\textwidth]{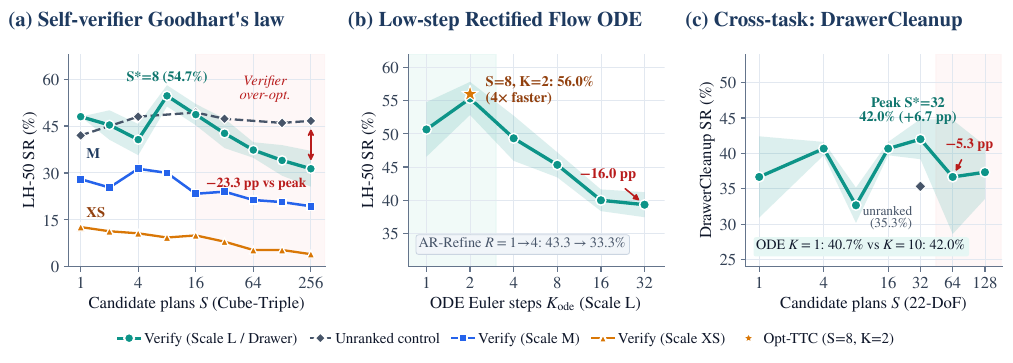}
  \caption{\textbf{Test-Time Compute Scaling: Self-Verifier Goodhart's Law, Low-Step ODE Optimality, and Cross-Task Validation.}
  \textbf{(a)}~On Cube-Triple LH-50, Best-of-$S$ self-verification (zero-hint \texttt{verify\_min}, abbreviated \texttt{verify} in \cref{tab:scaling_ttc}) follows an inverted-U curve: Scale~\texttt{L} peaks at $S^*{=}8$ ($54.7\%$, $+7.3\,\text{pp}$ over the default-budget unranked baseline of $47.3\%$ at $S{=}32$), then collapses by $23.3\,\text{pp}$ to $31.3\%$ at $S{=}256$, while the unranked control remains flat ($46\%$--$49\%$ for $S{\ge}4$); optimal $S^*$ grows with model capacity (\texttt{XS}: $1$, \texttt{M}: $4$--$8$, \texttt{L}: $8$).
  \textbf{(b)}~Rectified Flow Euler integration on Scale~\texttt{L} peaks at $N_{\textnormal{ode}}{=}2$ ($55.3\%$, shown as $K_{\textnormal{ode}}$ in panels b--c) and degrades by $16.0\,\text{pp}$ at $N_{\textnormal{ode}}{=}32$; combining $S{=}8$ and $N_{\textnormal{ode}}{=}2$ reaches $56.0\%$ at $4\times$ lower wall-clock latency. Multi-round AR refinement likewise degrades ($43.3\%\to 33.3\%$).
  \textbf{(c)}~Cross-task validation on $22$-DoF bimanual DrawerCleanup reproduces the same inverted-U curve with a higher peak at $S^*{=}32$ ($42.0\%$ vs.\ $35.3\%$ unranked, dropping by $5.3\,\text{pp}$ at $S{=}64$), with a $1$-step ODE ($40.7\%$) retaining $97\%$ of $10$-step performance ($42.0\%$).}
  \label{fig:scaling_ttc_goodhart}
\end{figure*}

\paragraph{Test-Time Compute Scaling: Self-Verifier Goodhart's Law and Low-Step Flow Optimality.}
Spending more compute at inference time does not monotonically improve control.
In \cref{fig:scaling_ttc_goodhart} and \cref{tab:scaling_ttc}, we sweep three test-time compute levers under zero-hint \texttt{verify\_min} (labeled \texttt{verify} in the table): the number of proposed candidates $S$ from $1$ to $256$, the number of Rectified Flow Euler steps $N_{\textnormal{ode}}$ from $1$ to $32$, and the number of iterative refinement rounds $R$ from $0$ to $4$.
Three clear patterns emerge:
\begin{itemize}[leftmargin=1.4em]
  \item \textbf{Self-Verifier Goodhart's Law.}
  Goodhart's law warns that when a proxy score is optimized too aggressively, it stops tracking the true objective.
  In SunyaWM, Stage~1 (Bridge) and Stage~2 (Verify) share the same Transformer weights and compact $15$-rank latent space.
  Mild selection, with $S/k_{\textnormal{el}}$ between $2$ and $8$, effectively filters out dynamically inconsistent proposals.
  Pushing selection much harder to $S \ge 32$, however, lets the planner exploit blind spots in its own latent space, selecting adversarial trajectories that minimize predicted latent distance without physically moving all three cubes into place.
  On Scale~\texttt{L} LH-50, zero-hint \texttt{verify\_min} peaks at $S^*{=}8$ and $k_{\textnormal{el}}{=}4$ with $54.7\%$ success and $3.51\,\text{cm}$ error, and then falls log-linearly by $23.3\,\text{pp}$ down to $31.3\%$ at $S{=}256$.
  By contrast, the \texttt{unranked} baseline stays completely flat between $46.0\%$ and $49.3\%$ for all $S{\ge}4$, proving that the drop comes strictly from verifier over-optimization rather than proposal quality.

  \item \textbf{The optimal candidate budget $S^*$ grows with model capacity and task DoF.}
  Because stronger models have a more accurate internal verifier, they tolerate stronger selection before Goodharting sets in.
  The weakest model, \texttt{XS}, degrades monotonically right from $S^*{=}1$, dropping from $12.7\%$ to $4.0\%$.
  Scale~\texttt{M} peaks at $S^*{=}4$--$8$ at $31.3\%$ before falling to $19.3\%$, while Scale~\texttt{L} peaks at $S^*{=}8$ on LH-50 and shifts upward to $S^*{=}16$ on LH-100 ($25.3\%$ down to $19.3\%$).
  On $22$-DoF bimanual \textbf{DrawerCleanup} (\cref{fig:scaling_ttc_goodhart}c), the higher-dimensional action space shifts the optimal budget further out to $S^*{=}32$, reaching $42.0\%$ versus $35.3\%$ unranked ($+6.7\,\text{pp}$) before dipping back to $36.7\%$ at $S{=}64$ and $37.3\%$ at $S{=}128$.

  \item \textbf{Low-step Rectified Flow is both faster and more accurate.}
  Because Rectified Flow learns nearly straight transport paths, adding many Euler integration steps ($N_{\textnormal{ode}}{=}2$ to $32$) or stacking repeated refinement rounds ($R{=}1$ to $4$, which lowers success from $43.3\%$ to $33.3\%$) amplifies candidate variance and feeds verifier over-optimization rather than improving trajectory accuracy.
  On Scale~\texttt{L} LH-50, success peaks at just $N_{\textnormal{ode}}{=}2$ with $55.3\%$ and $3.55\,\text{cm}$ error.
  Combining calibrated selection ($S{=}8, k_{\textnormal{el}}{=}4$) with two-step integration ($N_{\textnormal{ode}}{=}2$) achieves our best result of \textbf{$56.0\pm 1.6\%$ success} and $3.45\,\text{cm}$ error while cutting wall-clock latency by \textbf{$4\times$} relative to the paper default of $S{=}32$ and $N_{\textnormal{ode}}{=}10$.
  DrawerCleanup shows the same efficiency: even a single Euler step ($N_{\textnormal{ode}}{=}1$, $40.7\%$) retains $97\%$ of ten-step performance ($42.0\%$).
\end{itemize}

\begin{table*}[!htb]
  \caption{\textbf{Test-Time Compute Sweeps on Cube-Triple LH-50 (Scale~\texttt{L}) and $22$-DoF DrawerCleanup} (3 seeds $\times 50$ episodes $= 150$ episodes per cell; $k_{\textnormal{el}}{=}4$ when $S{\ge}4$). Mild selection ($S^*{=}8$ on Cube-Triple, $S^*{=}32$ on DrawerCleanup) and low-step Rectified Flow ($N_{\textnormal{ode}}{=}2$) maximize control, while extreme selection ($S{\ge}64$) over-optimizes the verifier, which shares the Transformer with the proposer (Goodhart's law).}
  \label{tab:scaling_ttc}
  \centering
  \footnotesize
  \setlength{\tabcolsep}{4.2pt}
  \begin{tabular}{@{}lrrrrrrrrr@{}}
    \toprule
    Candidate Sweep ($S$) & $S{=}1$ & $S{=}2$ & $S{=}4$ & $S{=}8$ & $S{=}16$ & $S{=}32$ & $S{=}64$ & $S{=}128$ & $S{=}256$ \\
    \midrule
    Cube-Triple \texttt{L} \texttt{verify} SR (\%) & 48.0 & 45.3 & 40.7 & \textbf{54.7} & 48.7 & 42.7 & 37.3 & 34.0 & 31.3 \\
    Cube-Triple \texttt{L} \texttt{verify} Err (cm) & 3.65 & 3.82 & 4.12 & \textbf{3.51} & 3.56 & 3.76 & 4.12 & 4.28 & 4.42 \\
    Cube-Triple \texttt{L} \texttt{unranked} SR (\%) & 42.0 & --- & 48.0 & --- & \textbf{49.3} & 47.3 & --- & 46.0 & 46.7 \\
    \midrule
    DrawerCleanup ($22$-DoF) \texttt{verify} SR (\%) & 36.7 & --- & 40.7 & 32.7 & 40.7 & \textbf{42.0}$^*$ & 36.7 & 37.3 & --- \\
    \midrule
    ODE Step Sweep ($N_{\textnormal{ode}}$) & $1$ & $2$ & $4$ & $8$ & $10$ & $16$ & $32$ & \multicolumn{2}{c}{Opt.\ ($S{=}8, N_{\textnormal{ode}}{=}2$)} \\
    \midrule
    Cube-Triple \texttt{L} ($S{=}32$) SR (\%) & 50.7 & \textbf{55.3} & 49.3 & 45.3 & --- & 40.0 & 39.3 & \multicolumn{2}{c}{\textbf{56.0$\pm$1.6\%}} \\
    Cube-Triple \texttt{L} ($S{=}32$) Err (cm) & \textbf{3.47} & 3.55 & 3.63 & 3.51 & --- & 3.94 & 4.22 & \multicolumn{2}{c}{\textbf{3.45 cm}} \\
    DrawerCleanup ($22$-DoF, $S{=}32$) SR (\%) & 40.7 & 40.0 & 40.7 & --- & \textbf{42.0} & --- & --- & \multicolumn{2}{c}{($1$-step: $97\%$ of $10$-step)} \\
    \bottomrule
  \end{tabular}
  \vspace{1mm}
  \begin{minipage}{\textwidth}\footnotesize
    $^*$DrawerCleanup \texttt{unranked} control at $S{=}32$ achieves $35.3\%$ SR ($-6.7\,\text{pp}$ below \texttt{verify}).
  \end{minipage}
  \par\vspace{4mm}
  \begin{paradoxbox}{Practical Guidelines for Scaling Up SunyaWM}
  \textbf{1.~Prioritize scaling the Joint DiT (\texttt{Enc-M/L+DiT-L/XL}).} Because the DiT attends over $2T$ latent tokens rather than $T{\times}64$ image patches, expanding DiT capacity adds only $1.16\times$--$1.58\times$ FLOPs while yielding $+9$ to $+13\,\text{pp}$ SR gains and reducing verifier Goodharting; scaling the vision encoder alone yielded no control gain in our experiments.\\[2.5pt]
  \textbf{2.~Match from-scratch ViT capacity to dataset scale and resolution.} In our $\sim 3\text{M}$-frame, $64{\times}64$ single-environment regime, from-scratch vision encoders effectively saturate at ViT-Small (\texttt{Enc-L}, $22.6\text{M}$); scaling past $100\text{M}$ total parameters with ViT-Base (\texttt{XL}) likely requires proportionally larger or more diverse data, or pretrained vision features.\\[2.5pt]
  \textbf{3.~Favor model capacity over extra steps once $D_{\textnormal{ep}} \gtrsim 250$ episodes ($250\text{k}$ frames).} Chinchilla exponents ($N^*\propto C^{0.60}, S_{\textnormal{step}}^*\propto C^{0.40}$) and the $500\times$ data sweep show that default $23.5\text{M}$ SunyaWM transitions from finite-data memorization ($D_{\textnormal{ep}}{\le}75$ episodes) to a capacity-limited regime once sufficient trajectories are available.\\[2.5pt]
  \textbf{4.~Calibrate test-time compute ($S/k_{\textnormal{el}} \in [2,8]$, $N_{\textnormal{ode}}\in\{2,4\}$).} Moderate Best-of-$S$ selection ($S{=}8$--$16$ on $5$-DoF Cube-Triple; $S{=}32$ on $22$-DoF DrawerCleanup) paired with $2$-step Rectified Flow delivers peak SR at $4\times$ lower latency; aggressive selection ($S{\ge}64$) or multi-round self-refinement tends to over-optimize a shared-backbone verifier unless paired with an independent or ensemble verifier.
  \end{paradoxbox}
\end{table*}
\FloatBarrier

\section{Encoder Visual Focus: Spatial Attention and Causal Saliency Across Benchmarks}
\label{app:encoder_focus}
\appsupplement{\cref{sec:paradox,sec:sigreg} (spatial attention and causal saliency of the vision encoders across benchmarks)}

To examine the spatial counterpart of the Rank--Control Paradox (\cref{sec:paradox}), we test two claims from \cref{sec:sigreg}: first, that end-to-end flow training teaches the same ViT-Tiny backbone to ignore static background clutter and track controllable objects; and second, that the flow loss rather than SIGReg determines which visual features survive in the latent state.
We combine two complementary tools: spatial attention maps reveal \emph{where} each encoder looks, while causal saliency measures how much the latent vector actually changes when a region of the image is perturbed.
We run this analysis across all six primary benchmarks (\texttt{PushT}, \texttt{TwoRoom}, \texttt{Reacher}, \texttt{Cube}, \texttt{Puzzle 3$\times$3}, and \texttt{DrawerCleanup}) using $100$ leakage-free validation frames per task, drawn as $5$ evenly spaced frames from $20$ held-out episodes for $600$ frames in total.

\paragraph{Encoder Architectures and Attribution Protocol.}
Official \textbf{LeWM} and \textbf{SunyaWM} (evaluated with the single-token checkpoint on DrawerCleanup) share the \emph{exact same} from-scratch ViT-Tiny backbone: $12$ layers, $3$ attention heads, patch size $14$ forming a $16{\times}16$ grid at $224{\times}224$ resolution, and a \texttt{[CLS]} token fed into the projector.
For comparison, the official checkpoint of \textbf{Fu's LeWAM} uses a ResNet-18 trunk with $32$ spatial-softmax keypoints on a $202{\times}202$ center crop, and \textbf{DINO-WM} uses frozen DINOv2-S with $12$ layers and $6$ heads.
Because deep ViT \texttt{[CLS]} attention can route information through register or background patches, and cannot be compared directly against convolutional keypoints, we cross-validate three attribution signals on every frame:
\begin{enumerate}[leftmargin=1.4em]
  \item \textbf{Native spatial attention.}
  For ViT encoders, we record last-layer \texttt{[CLS]}-to-patch attention averaged across heads, separated per head ($\text{H1}$--$\text{H3}$), and tracked across all $12$ layers.
  For Fu's LeWAM, we visualize the $32$ spatial-softmax keypoint probability maps together with their expected $(x,y)$ coordinates.

  \item \textbf{Causal patch-occlusion sensitivity ($\|\Delta W\|_2$).}
  We occlude each $14{\times}14$ patch $p$ with the per-image channel mean and measure the resulting latent shift $\|W(I) - W(I_{\setminus p})\|_2$.
  This yields an architecture-agnostic $16{\times}16$ sensitivity map that is unaffected by register patches.

  \item \textbf{Latent Jacobian sensitivity ($\|\partial W / \partial I\|_F$).}
  We estimate the Frobenius norm of the latent-to-pixel Jacobian at full $224{\times}224$ resolution using $16$ Rademacher probes.
\end{enumerate}
To measure foreground focus objectively without hand-drawn masks, we compute each episode's temporal median background $B_{\textnormal{ep}}$ over $25$ evenly spaced frames and define the \emph{dynamic foreground} $F_t$ as the patches where $|I_t - B_{\textnormal{ep}}|$ exceeds an active-pixel threshold of at least $8\%$.
We then define \emph{foreground enrichment} as the per-frame mean of attribution mass inside $F_t$ divided by the foreground area fraction $|F_t|/256$, namely $\mathbb{E}[\text{mass}_t / (|F_t|/256)]$, where $1\times$ corresponds to uniform chance.

\begin{figure*}[!htb]
  \centering
  \includegraphics[width=\textwidth]{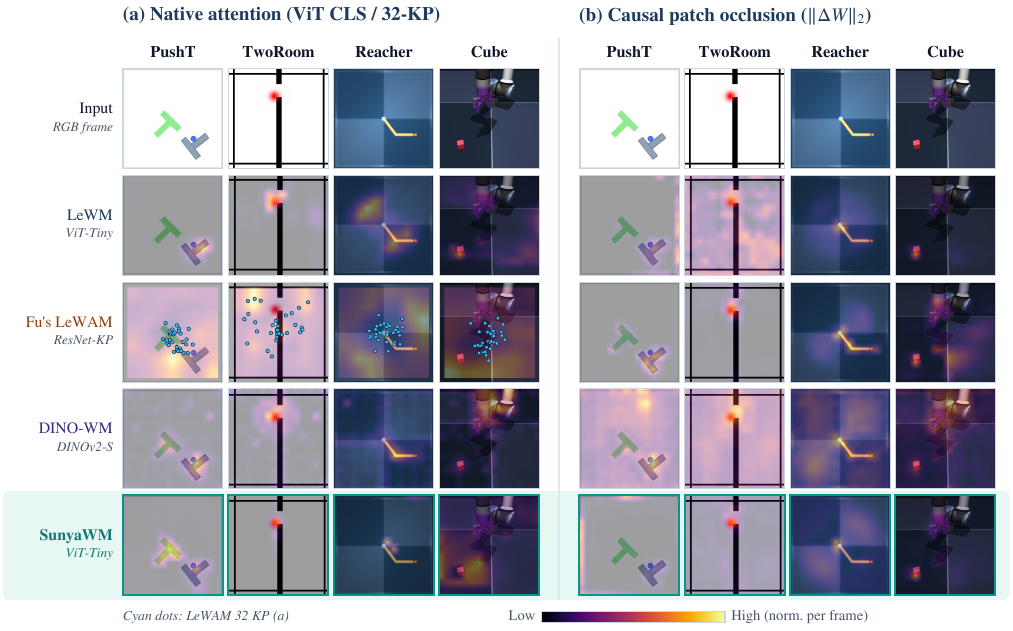}
  \caption{\textbf{Complete Four-Model Spatial Focus Comparison on PushT, TwoRoom, Reacher, and Cube} (all benchmarks with official checkpoints for every model; zero missing panels).
  \textbf{(a)}~Native spatial attention: last-layer \texttt{[CLS]}$\to$patch maps for LeWM (ViT-Tiny), DINO-WM (DINOv2-S), and SunyaWM (the same ViT-Tiny backbone as LeWM), alongside the $32$-keypoint spatial-softmax density and expected keypoint coordinates (cyan dots) of Fu's LeWAM.
  \textbf{(b)}~Architecture-agnostic causal patch-occlusion sensitivity ($\|\Delta W\|_2$, unbiased mean-fill). Using the exact same ViT-Tiny backbone as LeWM, SunyaWM links the moving block/agent to the fixed center T-landmark on PushT, eliminates room-wide floor noise on TwoRoom ($20.2\times$ last-CLS focus on the red dot), pinpoints the two actuated joints on Reacher, and cleanly isolates the red cube and gripper tip on Cube ($50.9\%$ mass, highest among all four models).}
  \label{fig:encoder_focus_4bench}
\end{figure*}

\begin{figure*}[!htb]
  \centering
  \includegraphics[width=\textwidth]{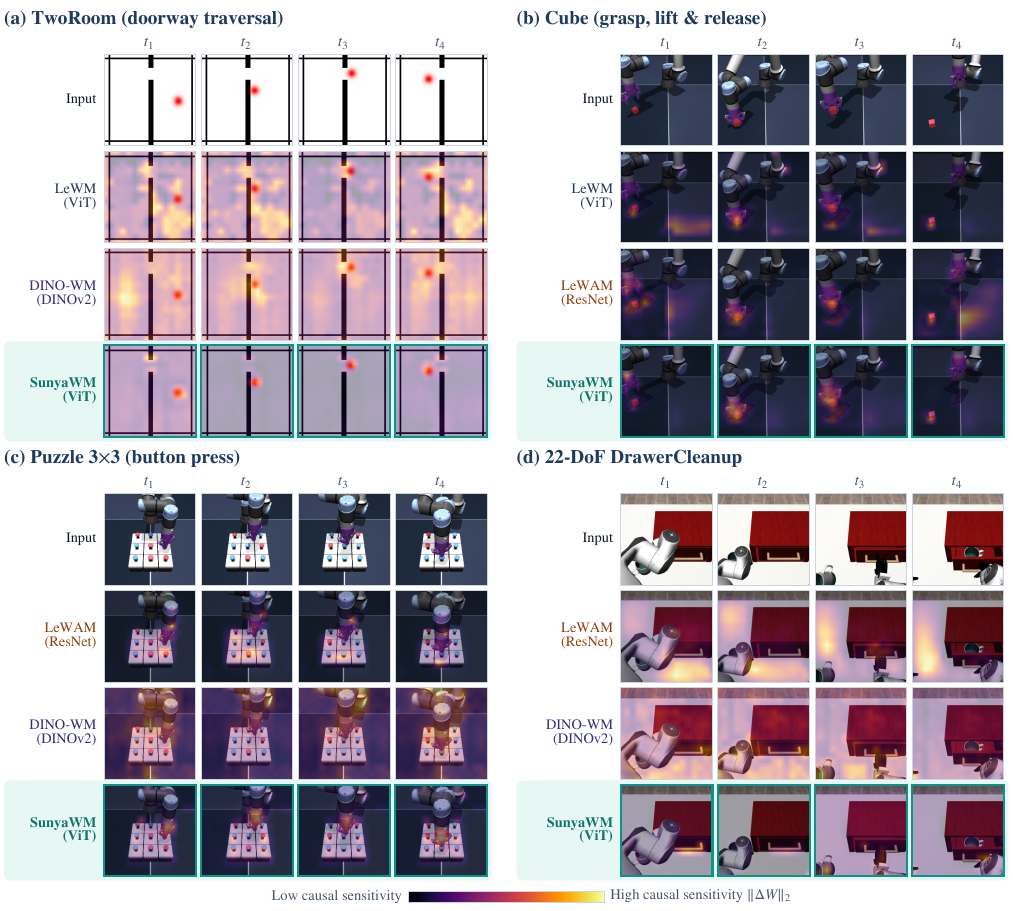}
  \caption{\textbf{Expanded Four-Task Temporal Object Tracking via Causal Patch Occlusion ($\|\Delta W\|_2$, $t_1 \to t_4$)} on held-out validation episodes (showing only models with official checkpoints per task).
  \textbf{(a)~TwoRoom:} LeWM and DINO-WM exhibit heavy background sensitivity across both empty rooms, whereas SunyaWM isolates only the red agent and central doorway ($t_1$) and tracks the agent cleanly through the doorway ($t_2$--$t_4$).
  \textbf{(b)~Cube:} LeWM and Fu's LeWAM leak onto the empty table surface and center seam, whereas SunyaWM selectively tracks the red cube and purple gripper across approach, grasp, lift, and release.
  \textbf{(c)~Puzzle~$3{\times}3$:} DINO-WM focuses on the static upper metallic forearm and table seam, whereas SunyaWM tracks each pressed button and gripper contact point directly.
  \textbf{(d)~22-DoF DrawerCleanup:} Fu's LeWAM spikes strongly on the empty white tabletop corner across all four frames, whereas SunyaWM shifts its spotlight across manipulation sub-stages: from the wooden drawer handle ($t_1, t_2$), to the handle, fingers, and mug ($t_3$), and finally to the mug inside the open drawer and closing hand ($t_4$).}
  \label{fig:encoder_tracking_expanded}
\end{figure*}

\paragraph{Key Visual and Quantitative Findings.}
Together, \cref{fig:encoder_focus_4bench,fig:encoder_tracking_expanded,fig:encoder_heads_and_quant} and \cref{tab:encoder_focus} reveal four consistent spatial patterns that explain how SunyaWM's low-rank latent space operates visually:
\begin{enumerate}[leftmargin=1.4em]
  \item \textbf{Spatial-anchor binding and per-head specialization on PushT and TwoRoom.}
  Even though LeWM and SunyaWM train the exact same ViT-Tiny backbone from scratch, LeWM's one-way latent prediction produces redundant heads on PushT that all collapse onto the moving block alone, and leaves noisy room-wide sensitivity on TwoRoom consistent with its $11.3\%$ success rate.
  Under end-to-end flow gradients, SunyaWM's heads instead bind the moving block and agent to the fixed center T-marker, using that static landmark as a spatial reference frame rather than a target goal (\cref{fig:rollout_compare}).
  On TwoRoom, the three heads cleanly factorize the scene into the dividing wall ($\text{H1}$), the red agent ($\text{H2}$, concentrating $65.8\%$ of last-layer \texttt{[CLS]} attention onto a $3.3\%$ dot for $20.2\times$ enrichment), and the central doorway ($\text{H3}$).

  \item \textbf{Minimal actuated-joint encoding on Reacher.}
  Rather than tracing passive arm-link pixels as DINO-WM does or leaking onto empty floor regions as LeWM does, SunyaWM focuses tightly on the shoulder pivot and elbow hinge, the exact two actuated joints that govern arm kinematics.

  \item \textbf{Filtering out visually salient distractors on Cube and Puzzle~$3{\times}3$.}
  In 3D manipulation scenes, frozen DINOv2-S allocates much of its attention to the large reflective upper robot forearm, while LeWM and Fu's LeWAM leak onto the empty table seam and background floor.
  SunyaWM suppresses the static upper arm completely, achieving the highest causal occlusion focus on Cube with $50.9\%$ foreground mass ($2.17\times$ enrichment) and tracking each active button contact across $t_1$ through $t_4$ on Puzzle~$3{\times}3$.

  \item \textbf{Sub-stage dynamic tracking on $22$-DoF DrawerCleanup.}
  On bimanual DrawerCleanup, Fu's LeWAM places its strongest occlusion peaks on the empty white tabletop corner, capturing only $24.3\%$ foreground mass ($1.17\times$ enrichment).
  SunyaWM's causal sensitivity instead follows the active manipulation interface across every sub-stage, achieving $46.3\%$ occlusion mass ($2.47\times$) and $69.8\%$ Jacobian mass ($3.80\times$), the highest among all tested models.
  Although deep Layer-$12$ \texttt{[CLS]} attention in 3D scenes can also reference static goal landmarks such as the target red drawer box, intermediate layers (reaching $4.2\times$ at Layer~6 on Cube and $4.3\times$ at Layer~3 on DrawerCleanup) alongside causal occlusion confirm that the latent vector $W_t$ is anchored directly to the manipulated objects.
\end{enumerate}

\paragraph{Object-Dependent Perception Rather Than a State with an Intrinsic Nature.}
Taken together, these spatial analyses give a concrete visual meaning to our philosophical framing.
SunyaWM's ViT encoder does \emph{not} construct a self-contained representation of the full scene (\svabhava{}), such as static room walls, tabletop textures, passive arm segments, or visually prominent but unactuated distractors.
Instead, its representation is \emph{object- and interaction-dependent} (\pratitya{}): the exact same ViT-Tiny backbone discards background appearance and ties $W_t$ strictly to controllable objects, actuated joints, spatial reference landmarks, and active contact interfaces.
Because the end-to-end flow loss of \cref{sec:sigreg} backpropagates only through transitions that actions can change, this selectivity explains visually why SunyaWM outperforms scene-level encoders using only a fraction of their effective rank.

\begin{table*}[!htb]
  \caption{\textbf{Quantitative Encoder Dynamic-Foreground Focus across Six Benchmarks} ($100$ leakage-free held-out frames per task $= 20$ episodes $\times 5$ frames). Columns report per-frame mean dynamic-foreground enrichment (mass divided by frame foreground area fraction; $1\times$ = uniform chance) and mean raw foreground mass (\%) for Causal Patch-Occlusion ($\|\Delta W\|_2$), Latent Jacobian ($\|\partial W/\partial I\|_F$), ViT Last-Layer \texttt{[CLS]} attention, and Peak ViT Layer (L1--L12) enrichment.}
  \label{tab:encoder_focus}
  \centering
  \footnotesize
  \setlength{\tabcolsep}{4.2pt}
  \begin{tabular}{@{}llcccc@{}}
    \toprule
    Benchmark (Fg Area) & Model (Backbone) & \hd{Causal Occlusion\\Fg Enr (Mass)} & \hd{Latent Jacobian\\Fg Enr (Mass)} & \hd{ViT Last-CLS\\Fg Enr (Mass)} & \hd{Peak ViT Layer\\Fg Enr (Layer)} \\
    \midrule
    \multirow{4}{*}{PushT (6.9\%)$^\dagger$}
      & LeWM (ViT-Tiny) & 8.43$\times$ (57.1\%) & \textbf{9.20$\times$} (62.8\%) & \textbf{11.76$\times$} (80.7\%) & 13.1$\times$ (L9) \\
      & Fu's LeWAM (ResNet-KP) & \textbf{10.82$\times$} (73.3\%) & 4.27$\times$ (29.6\%) & --- & --- \\
      & DINO-WM (DINOv2-S) & 1.96$\times$ (13.4\%) & 0.58$\times$ (4.1\%) & 5.02$\times$ (34.3\%) & 7.1$\times$ (L9) \\
      & \cellcolor{pnurow}\textbf{SunyaWM} (ViT-Tiny) & \cellcolor{pnurow}1.67$\times$ (11.7\%)$^\dagger$ & \cellcolor{pnurow}3.64$\times$ (25.0\%) & \cellcolor{pnurow}6.16$\times$ (41.8\%)$^\dagger$ & \cellcolor{pnurow}\textbf{13.8$\times$} (L4) \\
    \midrule
    \multirow{4}{*}{TwoRoom (3.3\%)}
      & LeWM (ViT-Tiny) & 1.54$\times$ (5.0\%) & 3.88$\times$ (12.7\%) & 15.76$\times$ (51.3\%) & 18.0$\times$ (L9) \\
      & Fu's LeWAM (ResNet-KP) & \textbf{11.14$\times$} (36.2\%) & \textbf{13.97$\times$} (45.5\%) & --- & --- \\
      & DINO-WM (DINOv2-S) & 1.54$\times$ (5.0\%) & 0.85$\times$ (2.8\%) & 6.02$\times$ (19.6\%) & 8.1$\times$ (L8) \\
      & \cellcolor{pnurow}\textbf{SunyaWM} (ViT-Tiny) & \cellcolor{pnurow}2.54$\times$ (8.2\%) & \cellcolor{pnurow}1.07$\times$ (3.5\%) & \cellcolor{pnurow}\textbf{20.22$\times$} (65.8\%) & \cellcolor{pnurow}\textbf{24.5$\times$} (L9) \\
    \midrule
    \multirow{4}{*}{Reacher (3.6\%)$^\ddagger$}
      & LeWM (ViT-Tiny) & 4.44$\times$ (16.0\%) & 2.16$\times$ (7.9\%) & 3.62$\times$ (13.2\%) & 6.6$\times$ (L10) \\
      & Fu's LeWAM (ResNet-KP) & \textbf{11.86$\times$} (42.1\%) & \textbf{3.36$\times$} (12.1\%) & --- & --- \\
      & DINO-WM (DINOv2-S) & 2.02$\times$ (7.3\%) & 0.65$\times$ (2.4\%) & \textbf{5.54$\times$} (20.0\%) & \textbf{9.1$\times$} (L11) \\
      & \cellcolor{pnurow}\textbf{SunyaWM} (ViT-Tiny) & \cellcolor{pnurow}1.76$\times$ (6.4\%)$^\ddagger$ & \cellcolor{pnurow}1.14$\times$ (4.1\%)$^\ddagger$ & \cellcolor{pnurow}3.18$\times$ (11.1\%)$^\ddagger$ & \cellcolor{pnurow}5.0$\times$ (L5/L7) \\
    \midrule
    \multirow{4}{*}{Cube (24.0\%)}
      & LeWM (ViT-Tiny) & 1.54$\times$ (37.2\%) & 1.83$\times$ (42.4\%) & 1.59$\times$ (36.9\%) & 3.2$\times$ (L3) \\
      & Fu's LeWAM (ResNet-KP) & 1.67$\times$ (39.7\%) & \textbf{2.01$\times$} (46.8\%) & --- & --- \\
      & DINO-WM (DINOv2-S) & 1.85$\times$ (43.2\%) & 0.58$\times$ (14.2\%) & \textbf{2.71$\times$} (62.6\%) & 3.0$\times$ (L11) \\
      & \cellcolor{pnurow}\textbf{SunyaWM} (ViT-Tiny) & \cellcolor{pnurow}\textbf{2.17$\times$} (50.9\%) & \cellcolor{pnurow}1.47$\times$ (34.7\%) & \cellcolor{pnurow}0.80$\times$ (19.2\%) & \cellcolor{pnurow}\textbf{4.2$\times$} (L6) \\
    \midrule
    \multirow{3}{*}{Puzzle $3{\times}3$ (26.9\%)}
      & Fu's LeWAM (ResNet-KP) & \textbf{2.15$\times$} (56.4\%) & \textbf{2.41$\times$} (62.3\%) & --- & --- \\
      & DINO-WM (DINOv2-S) & 1.61$\times$ (42.9\%) & 0.45$\times$ (12.0\%) & \textbf{2.59$\times$} (68.0\%) & \textbf{2.7$\times$} (L11) \\
      & \cellcolor{pnurow}\textbf{SunyaWM} (ViT-Tiny) & \cellcolor{pnurow}1.95$\times$ (51.9\%) & \cellcolor{pnurow}1.51$\times$ (40.2\%) & \cellcolor{pnurow}1.49$\times$ (39.2\%) & \cellcolor{pnurow}2.2$\times$ (L3/L4) \\
    \midrule
    \multirow{3}{*}{DrawerCleanup (21.9\%)}
      & Fu's LeWAM (ResNet-KP) & 1.17$\times$ (24.3\%) & 2.33$\times$ (48.1\%) & --- & --- \\
      & DINO-WM (DINOv2-S) & 1.38$\times$ (29.0\%) & 0.73$\times$ (15.2\%) & \textbf{2.96$\times$} (59.1\%) & 3.1$\times$ (L11) \\
      & \cellcolor{pnurow}\textbf{SunyaWM} (ViT-Tiny) & \cellcolor{pnurow}\textbf{2.47$\times$} (46.3\%) & \cellcolor{pnurow}\textbf{3.80$\times$} (69.8\%) & \cellcolor{pnurow}0.97$\times$ (20.6\%) & \cellcolor{pnurow}\textbf{4.3$\times$} (L3) \\
    \bottomrule
  \end{tabular}
  \vspace{1mm}
  \begin{minipage}{\textwidth}\footnotesize
    $^\dagger$On PushT, SunyaWM splits Layer-12 \texttt{[CLS]} attention between the moving T-block/agent and the static center T-landmark (the renderer's fixed reference marker, outside the dynamic-motion mask), and mean-fill occlusion responds to erasing the dark arena border frame.
    $^\ddagger$On Reacher, SunyaWM concentrates tightly on the static shoulder pivot and elbow hinge rather than the sweeping link pixels.
  \end{minipage}
\end{table*}
\FloatBarrier

\section{Limitations and Future Work}
\label{app:future}
\appsupplement{\cref{sec:conclusion} (expanded discussion of the three limitations and of future work)}

This section expands \cref{sec:conclusion} in the same order.
It covers the measured boundaries, the three limitations, and future work.

\paragraph{Empirical Boundaries and Trade-Offs.}
Our evaluations highlight three trade-offs, involving horizon length, latent token count, and training budget.
First, zero-hint SunyaWM leads all zero-hint baselines at every goal offset beyond the training horizon, up to $2.4\times$ that horizon on PushT and $4.0\times$ on TwoRoom (\cref{tab:ood_horizons}).
Absolute success decreases when the trajectory far exceeds the training horizon, where a remaining-horizon hint or hierarchical subgoals help.
Second, on $22$-DoF bimanual DrawerCleanup the Rank--Control Paradox still holds: higher effective rank and linear-probe $R^2$ do not give stronger control (\cref{tab:multienv_probing}).
Yet multi-arm, multi-object manipulation has more independently actuated degrees of freedom than a single token can easily carry.
Using five visual tokens, SunyaWM reaches $61.3\%$ with an oracle hint (above BPTT planning at $56.7\%$; \cref{tab:multi_env}), yet zero-hint success remains $47.3\%$ (vs.\ $46.7\%$ single-token), so matching latent capacity and zero-hint planning to high-DoF actuation remains an engineering trade-off.
Third, under reduced training budgets, an action-conditioned pretrained encoder converges faster than an encoder trained from scratch (\cref{tab:paradox_causal}).
This suggests combining action-conditioned pretraining with end-to-end fine-tuning under the flow loss to improve sample efficiency.

\paragraph{Limitation (1): Long Horizons.}
The shared grid has a fixed length, so longer tasks rely on replanning, and multi-stage plans in one pass remain limited.
Performance still degrades on very long horizons (\cref{tab:ood_horizons,tab:scaling_model_data}).
Important extensions are variable-length planning grids and hierarchical or subgoal-generating policies that compose short joint completions into multi-stage long-horizon tasks.

\paragraph{Limitation (2): Latent Capacity and Compression.}
One token limits control with many degrees of freedom, and the capacity a task needs is not yet separated from low-rank compression.
The single-token rank of SunyaWM's latent state stays near $10$--$15$ even as the RankMe action-block rank $R_s$ grows from $7.3$ to $49.4$ (\cref{app:action_rank}), contributing to zero-hint shortfalls on $22$-DoF DrawerCleanup ($46.7\%$--$47.3\%$) and Visual AntMaze ($31$--$37\%$; \cref{tab:extended_5envs}).
We attribute this compression to the flow loss (\cref{sec:sigreg}), but whether it is a principled discovery of controllable state factors or compression produced by the architecture or the optimization remains open.
Extending the freeze/unfreeze, state-supervision, and subspace decompositions to diverse architectures and higher-dimensional manipulation tasks, and comparing alternative rank metrics~\citep{garrido2023rankme}, will clarify this trade-off.
This does not contradict the Rank--Control Paradox, which shows that \emph{static}, action-independent rank is misaligned with control, not that one fixed low rank is optimal regardless of actuated DoF.
Future work should characterize and measure \emph{capacity aligned with actuation}, and design multi-token or object-centric latent states whose capacity scales smoothly with high-DoF bimanual control.

\paragraph{Limitation (3): Shared Verification and Inference Cost.}
One model proposes plans and verifies them, so shared errors can pass unnoticed; on long-horizon Cube-Triple, aggressive selection ($S{=}256$) degrades success by $23.3$ pp while unranked sampling stays flat (\cref{app:scaling_laws}).
Combining self-verification with ensembles or calibrated uncertainty estimates could guard against this verifier Goodharting.
The mode \texttt{verify\_min}, which accepts the goal at any slot, is faster than test-time BPTT across all seven settings (\cref{tab:multi_env}).
Real-time physical deployment would benefit from fewer function evaluations through flow distillation, reflow, or adaptive candidate budgets.

\paragraph{Future Work: Adding Conditions to the Shared Grid as Tokens.}
Further conditions can enter the shared grid as tokens, because Masked Rectified Flow treats inference as a general conditional completion $P_\theta(\mathbf{X}_{\mathcal{M}} \mid \mathbf{X}_{\bar{\mathcal{M}}})$ over one token sequence with a per-token flow time $\tau^{\textnormal{eff}}$.
The current grid ($2 \times T$) couples only single-view latent states $\mathbf{W}$ and action blocks $\mathbf{A}$, with image goals.
Candidate modalities are natural-language instructions, proprioceptive states, tactile or force-torque signals, audio, and multi-view RGB-D observations.
Each can enter as visible condition tokens (fixed at $\tau^{\textnormal{eff}}{=}1$ or injected via cross-attention/AdaLN) or as additional masked rows in the same bidirectional Transformer.
Any subset of modalities can serve as condition or prediction target.
This allows graceful handling of missing or asynchronous sensors, goal-bridging conditioned on language, and multimodal self-verification for contact-rich manipulation.

\paragraph{Future Work: Comparing Broader Diffusion-Family Models.}
A systematic study across broader diffusion-family formulations remains important future work.
Our implementation uses linear-path Masked Rectified Flow with Euler integration and compares primarily against DINOv2 Diffuser, DINOv2 UWM, Fu's LeWAM, and Hegde's LeWAM~\citep{hegde2026lewam}.
(i)~Alternative generative objectives, noise schedules, and solvers can be evaluated within the same Transformer: DDPM/DDIM, EDM preconditioning, Diffusion Forcing, consistency or shortcut models~\citep{frans2025shortcut}, and higher-order ODE/SDE samplers.
This would characterize their accuracy--latency trade-offs and their effect on the geometry of the latent state learned end-to-end.
(ii)~Matched-budget comparisons can be extended to more diffusion-based policies and world--action models, such as Diffusion Policy~\citep{chi2023diffusionpolicy}, Decision Diffuser~\citep{ajay2023decisiondiffuser}, PAD~\citep{guo2024pad}, and UVA~\citep{li2025uva}, across diverse architectures (e.g., 1D U-Net, DiT, and multimodal DiT).
This would test how broadly the Rank--Control Paradox and joint completion with self-verification generalize.

\paragraph{Future Work: Real-Robot Deployment.}
All evaluations use simulated environments, offline demonstration datasets, and image goals.
Extending SunyaWM to real-robot control under camera noise, partial observability, language-conditioned goals, and online fine-tuning is left for future work.

\paragraph{Future Work: Scaling across Embodiments.}
Two extensions remain open: a single multi-embodiment generalist model on the shared grid, and pretraining on large-scale action-free video by omitting action targets from the flow loss.
Our primary benchmark checkpoints use a ViT-Tiny encoder trained from scratch and a $6$-layer DiT of width $384$ (\cref{tab:hparams}), trained separately per environment.
\Cref{app:scaling_laws} establishes model, compute, data, architectural decoupling, and test-time compute scaling laws up to $221\text{M}$ parameters on Cube-Triple and DrawerCleanup.